\documentclass[11pt]{article}
\usepackage[margin=1in]{geometry}

\usepackage{amsmath,amsfonts,amsthm}
\usepackage{algorithmic}
\usepackage{algorithm}
\usepackage{array}
\usepackage[caption=false,font=normalsize,labelfont=sf,textfont=sf]{subfig}
\usepackage{textcomp}
\usepackage{stfloats}
\usepackage{url}
\usepackage{verbatim}
\usepackage{graphicx}
\usepackage[table,dvipsnames,svgnames,x11names]{xcolor}

\usepackage{tikz}
\usetikzlibrary{positioning,arrows.meta,fit,calc}
\usepackage{enumitem}

\usepackage[colorlinks=true,
            linkcolor=black,
            citecolor=blue,
            urlcolor=blue]{hyperref}

\definecolor{oursbg}{RGB}{235,244,255} %

\usepackage[most]{tcolorbox}
\newtcolorbox{exbox}{colback=white,colframe=black,boxrule=0.4pt,arc=1pt}

\usepackage[numbers,sort&compress]{natbib}
\usepackage{tikz}

\usepackage{booktabs}
\usepackage{makecell}

\newcommand{\method}{{MILCS}\xspace}

\newtheorem{theorem}{Theorem}
\newtheorem{assumption}{Assumption}
\newtheorem{lemma}{Lemma}
\newtheorem{proposition}{Proposition}

\newtheorem{remark}{Remark}
\newtheorem{definition}{Definition}

\newtheorem{example}{Example}

\usepackage{cleveref}

\crefformat{subfigure}{#2Fig.~#1#3}
\Crefformat{subfigure}{#2Fig.~#1#3}

\crefname{theorem}{Theorem}{Theorems}
\crefname{lemma}{Lemma}{Lemmas}
\crefname{property}{Property}{Properties}
\crefname{assumption}{Assumption}{Assumptions}
\crefname{proposition}{Proposition}{Propositions}
\crefname{property}{Property}{Properties}
\crefname{corollary}{Corollary}{Corollaries}
\crefname{figure}{Fig.}{Figs.}
\crefname{section}{Section}{Sections}
\crefname{definition}{Definition}{Definitions}
\crefname{table}{Table}{Tables}
\crefname{algorithm}{Algorithm}{Algorithms}
\crefname{example}{Example}{Examples}
\crefname{remark}{Remark}{Remarks}
\crefname{appendix}{Appendix}{Appendices}
\crefname{section}{Section}{Sections}

\usepackage{float}
\usepackage{placeins}

\usepackage{titletoc}

\usepackage[dvipsnames]{xcolor}        

\usepackage[textsize=tiny]{todonotes}

\usepackage{adjustbox}

\usepackage{url}
\usepackage{centernot}

\newcommand{\CI}{\mathrel{\perp\mspace{-10mu}\perp}}
\newcommand{\nCI}{\centernot{\CI}}

\usepackage{pifont}
\newcommand{\myitem}{\ding{72}}

\newdimen\arrowsize

\pgfarrowsdeclare{arcsq}{arcsq}
{
	\arrowsize=0.5pt
	\advance\arrowsize by .5\pgflinewidth
	\pgfarrowsleftextend{-10\arrowsize-.10\pgflinewidth}
	\pgfarrowsrightextend{.10\pgflinewidth}
}
{
	\arrowsize=0.5pt
	\advance\arrowsize by .5\pgflinewidth
	\pgfsetdash{}{0pt} 
	\pgfsetroundjoin   
	\pgfsetroundcap    
	\pgfpathmoveto{\pgfpoint{0\arrowsize}{0\arrowsize}}
	\pgfpatharc{-90}{-130}{7\arrowsize}
	\pgfusepathqstroke
	\pgfpathmoveto{\pgfpointorigin}
	\pgfpatharc{90}{130}{7\arrowsize}
	\pgfusepathqstroke
}
\pgfarrowsdeclare{arcsqblue}{arcsqblue}
{
	\arrowsize=0.5pt 
	\advance\arrowsize by .5\pgflinewidth
	\pgfarrowsleftextend{-12\arrowsize-.10\pgflinewidth}
	\pgfarrowsrightextend{.10\pgflinewidth}
}
{
	\arrowsize=0.8pt 
	\advance\arrowsize by .5\pgflinewidth
	\pgfsetdash{}{0pt} 
	\pgfsetroundjoin   
	\pgfsetroundcap    
	\pgfsetcolor{blue} 
	\pgfsetlinewidth{1.5pt} 
	\pgfpathmoveto{\pgfpoint{0\arrowsize}{0\arrowsize}}
	\pgfpatharc{-90}{-130}{6\arrowsize}
	\pgfusepathqstroke
	\pgfpathmoveto{\pgfpointorigin}
	\pgfpatharc{90}{130}{6\arrowsize}
	\pgfusepathqstroke
}

\tikzset{
    every path/.style={line width=0.75pt},
    every node/.style={font=\normalsize,inner sep=0pt,
        text=black,
        text opacity=1},
    selection/.style={
        draw,
        rectangle,
        fill=black!50,
        minimum width=5.5mm,
        minimum height=5.5mm,text=white,
    },
    latent/.style={
        draw,
        circle,
        dash pattern={on 3.0pt off 2.5pt},
        fill=black!50,
        line width=1.0pt, minimum size=5.5mm,text=white,
    },
    obs/.style={
        circle, draw=Gray, fill=Gray!10, line width=0.8pt, minimum size=5.5mm
    },
    geneobs/.style={
        rectangle,
        rounded corners=2pt,
        draw=Gray,
        fill=Gray!10,
        line width=0.8pt,
        minimum width=7.5mm,
        minimum height=5.5mm
    },
   target/.style={
        circle, 
        draw=OrangeRed, 
        fill=OrangeRed!10, 
        line width=1.5pt, 
        minimum size=5.5mm, 
        inner sep=0pt
   },
   genetarget/.style={
        rectangle,
        rounded corners=2pt,
        draw=OrangeRed,
        fill=OrangeRed!10,
        line width=1.5pt,
        minimum width=7.5mm,
        minimum height=5.5mm,
        inner sep=0pt
    },
    mb/.style={
        circle, 
        draw=RoyalBlue, 
        fill=RoyalBlue!10, 
        line width=1pt, 
        minimum size=5.5mm, 
        inner sep=0pt
    }
    }
\usetikzlibrary{arrows.meta,calc,fit}

\makeatletter
\pgfarrowsdeclare{circle}{circle}
{
    \pgfarrowsleftextend{0pt}
    \pgfarrowsrightextend{6\pgflinewidth}
}
{
    \pgfpathcircle{\pgfqpoint{1.5pt}{0pt}}{1.5pt} 
    \pgfusepathqstroke 
}
\makeatother

\usepackage{xspace}
\newcommand{\ie}{i.e.\@\xspace}           

\DeclareMathOperator{\An}{\mathrm{An}}

\DeclareMathOperator{\Pa}{\mathrm{Pa}}

\DeclareMathOperator{\Ch}{\mathrm{Ch}}

\DeclareMathOperator{\MB}{\mathrm{MB}}
\DeclareMathOperator{\MBplus}{\mathrm{MB^{+}}}

\DeclareMathOperator{\MAG}{\mathcal{M}}
\DeclareMathOperator{\PAG}{\mathcal{P}}
\DeclareMathOperator{\DAG}{\mathcal{D}}

\newcommand{\vars}[1][V]{\mathbf{#1}}

\newcommand{\g}[1][G]{\mathcal{#1}}  

\usepackage{xspace}

\DeclareMathOperator{\MAGi}{\mathcal{M}_{\mathit{i}}}
\DeclareMathOperator{\ADMG}{\mathcal{A}}
\DeclareMathOperator{\ADMGi}{\mathcal{A}_{\mathit{i}}}
\DeclareMathOperator{\PAGi}{\mathcal{P}_{\mathit{i}}}

\DeclareMathOperator{\Sep}{\mathrm{Sep}}

\DeclareMathOperator{\Data}{\mathrm{D}}
\DeclareMathOperator{\Datasets}{\mathbb{D}}
\DeclareMathOperator{\Iset}{\mathbf{I}}
\DeclareMathOperator{\Isetset}{\mathbb{I}}

\usepackage{threeparttable}
\usepackage{booktabs}    
\usepackage{multirow}    
\usepackage{xcolor}      
\usepackage{colortbl}    
\usepackage{pifont}      
\usepackage{fontawesome5}
\usepackage{arydshln} 
\usepackage{array}
\newcolumntype{C}[1]{>{\centering\arraybackslash}m{#1}}

\definecolor{lightblue}{RGB}{220,240,244}

\newcommand{\mycommfont}[1]{%
    {\small\ttfamily\textcolor{blue}{#1}}%
}

\newcommand{\algcomment}[1]{%
    \STATE \mycommfont{$\triangleright$~#1}%
}

\newlength{\localfigbodyheight}
\newlength{\seqfigbodyheight}
\usepackage{graphicx}
\graphicspath{{../}}

\usetikzlibrary{arrows.meta}

\definecolor{datasetcolor}{RGB}{45,134,127}
\definecolor{localcolor}{RGB}{50,110,162}
\definecolor{integratecolor}{RGB}{190,91,80}

\providecommand{\PAG}{\mathcal{P}}
\providecommand{\g}{\mathcal{G}}

\begin{document}

\title{Local Causal Discovery from Multiple Interventional Datasets with Latent Variables}

\author{Xingyu Liu,\textsuperscript{1}, Zheng Li\textsuperscript{2}, Feng Xie\textsuperscript{*1}, 
\\ Yan Zeng\textsuperscript{1}, Hao Zhang\textsuperscript{3}, Kun Zhang\textsuperscript{4,5}, and Ruichu Cai\textsuperscript{6,7}%
}

\maketitle

\begingroup
\makeatletter
\insert\footins{%
    \reset@font\footnotesize
    \interlinepenalty\interfootnotelinepenalty
    \splittopskip\footnotesep
    \splitmaxdepth\dp\strutbox
    \floatingpenalty\@MM
    \hsize\columnwidth
    \@parboxrestore
    \noindent
    \textsuperscript{1}Department of Applied Statistics, Beijing Technology and Business University, Beijing, China. 
    \textsuperscript{2}College of Computer Science and Artificial Intelligence, Fudan University, Shanghai, China.
    \textsuperscript{3}Shenzhen Institutes of Advanced Technology, Chinese Academy of Sciences, Shenzhen, China.
    \textsuperscript{4}Department of Philosophy, Carnegie Mellon University, Pittsburgh, USA. 
    \textsuperscript{5}Mohamed bin Zayed University of Artificial Intelligence, Abu Dhabi, United Arab Emirates.
    \textsuperscript{6}School of Computer Science, Guangdong University of Technology, Guangzhou, China. 
    \textsuperscript{7}Peng Cheng Laboratory, Shenzhen, China. 
    \textit{(Xingyu Liu and Zheng Li are co-first authors.)} *\textit{(Corresponding author: Feng Xie (e-mails: fengxie@btbu.edu.cn)}.\par
}

\makeatother
\endgroup

\begin{abstract}
Local causal discovery aims to identify the direct causes and effects of a target variable without reconstructing the entire causal graph. Most existing local methods focus on a single observational dataset, whereas methods for multiple interventional datasets with latent variables primarily seek global graph recovery. We study local causal discovery from multiple hard-intervention datasets with unknown intervention targets and latent variables, allowing interventions on the target itself. We propose Multi-Intervention Local Causal Structure Learning (MILCS), a recursive two-stage method that learns local structures within dataset-specific Markov blankets and integrates them across datasets. By exploiting intervention-induced differences among these structures, MILCS prunes spurious adjacencies and refines endpoint marks to obtain a partially oriented local structure around the target. We establish its correctness under standard causal discovery assumptions and a conservative intervention family. Synthetic experiments demonstrate accurate local discovery with substantially fewer conditional independence tests than global baselines, while applications to protein-signaling and single-cell perturbation data demonstrate its practical effectiveness.
\end{abstract}


\section{Introduction}

Learning causal relationships from data, commonly known as causal discovery, helps us understand the generative mechanisms underlying complex systems~\cite{pearl2009causality}. It has become increasingly important across a wide range of disciplines, including computer science
~\cite{scholkopf2022causality,kong2024causalformer,
yang2021learning}, social science~\cite{spirtes2000causation}, epidemiology~\cite{hernan2010causal}, biology~\cite{glymour2019review}, and neuroscience~\cite{smith2011network,sanchez2019estimating}. 
In many of these applications, the primary interest lies in the direct causes and effects of a target variable.
For example, one may wish to identify the direct causes of lung cancer, the direct effects of smoking, or the direct causes of hypertension.
Local causal discovery addresses such target-specific questions by learning the causal structure around the target variable without reconstructing the entire causal graph~\cite{zheng2026local}.


A substantial body of work has studied local causal discovery from observational data.
Representative methods include PCD-by-PCD~\cite{yin2008partial}, MB-by-MB~\cite{wang2014discovering}, CMB~\cite{gao2015local}, ELCS~\cite{yang2021towards}, and GraN-LCS~\cite{liang2023gradient}, which use conditional independence or related observational information to learn and orient the local causal structure around a target variable.
Most of these methods are designed for a single observational dataset and rely on causal sufficiency, i.e., the absence of latent confounding among observed variables.
Recent local methods have begun to relax the causal sufficiency assumption~\cite{xie2024local,li2025local,ling2025local}.
However, they still focus on a single observational dataset and do not directly address local causal discovery from multiple interventional datasets with latent variables~\cite{sachs2005causal,stimpson2016differential,smith2022stimulating}.


Several studies have investigated causal discovery from multiple interventional datasets in the presence of latent variables.
For example, \citet{triantafillou2015constraint} integrate heterogeneous datasets with known hard-intervention targets and summarize the causal models compatible with all available datasets.
For soft interventions with known targets, \citet{kocaoglu2019characterization} introduce intervention indicator nodes and extend the Fast Causal Inference (FCI) algorithm~\cite{spirtes1995fci}.
Subsequent work considers unknown intervention targets in a single domain~\cite{jaber2020causal} and combines observational and interventional data across multiple domains~\cite{li2023causal}.
\citet{mooij2020joint} propose the Joint Causal Inference (JCI) framework, which enables observational causal discovery algorithms to be applied to data collected from multiple contexts, including interventional regimes.
For hard interventions, \citet{zhou2025characterization} and \citet{cao2024causal} investigate settings with known and unknown intervention targets, respectively.
Despite these advances, existing methods primarily focus on learning the global causal structure, which can be computationally expensive and may be unnecessary when only the local structure around a target variable is of interest.

MMD-LCS~\cite{wang2022local} is closely related to this setting, as it studies local causal discovery from multiple interventional datasets with unknown intervention targets.
However, it assumes causal sufficiency and does not allow interventions on the target variable in any dataset.

These limitations motivate the following research question:
\begin{center}
\begin{minipage}{0.98\linewidth}
\myitem~\textit{Given multiple hard-intervention datasets with unknown intervention targets and latent variables, how can we efficiently and accurately learn the {local causal structure around} a target variable that may itself be intervened upon?}
\end{minipage}
\end{center}

To address this problem, we develop a local causal discovery method with the following contributions:
\begin{itemize}[leftmargin=14pt]

    \item We establish theoretical foundations for local causal structure learning from multiple interventional datasets with unknown intervention targets and latent variables, including consistency properties of locally learned structures and conditions for integrating them across datasets.

    \item We propose \textbf{Multi-Intervention Local Causal Structure Learning (\method)}, a method that learns the local causal structure around a target variable through recursive local learning and cross-dataset integration. Without prior knowledge of the intervention targets, the method allows interventions on the target variable itself. We establish its correctness under standard causal discovery assumptions and a conservative intervention family.

    \item We evaluate \method on synthetic and real-world datasets. On synthetic data, \method achieves competitive structural accuracy with substantially fewer conditional independence (CI) tests than global baselines. Applications to two real-world datasets with substantially different numbers of variables further demonstrate its practical effectiveness.

\end{itemize}

\section{Related Work}
\label{sec:related-work}

We review two lines of work most relevant to our setting: local causal discovery and causal discovery from multiple interventional datasets. For broader surveys on causal discovery, see~\citep{spirtes2016causal,heinze2018causal,glymour2019review,zanga2022survey}.

\textbf{Local Causal Discovery.}
Many local causal discovery methods use conditional independence information to identify the parents and children of a target variable and orient edges in its local neighborhood. For example, \citet{yin2008partial} propose PCD-by-PCD, which incrementally explores the structure around a target variable. Related approaches develop other local search and orientation strategies~\citep{wang2014discovering,gao2015local,yang2021towards,ling2022psl}. Beyond conditional independence-based methods, \citet{liang2023gradient} propose GraN-LCS, which uses gradient-based optimization to identify local neighbors and orient edges. Other studies explore hybrid strategies and different modeling assumptions~\citep{ling2025hybrid,dai2024local,zheng2026local}. In the presence of latent variables, \citet{xie2024local} use properties of local and global structures to identify potential parents and children of a target variable. Related studies investigate local causal relationships and other target-specific causal tasks~\citep{li2025local,ling2025local}. A complementary line of work uses graphical patterns involving small sets of variables to infer causal relationships, including the configurations considered in LCD~\citep{cooper1997simple,silverstein2000scalable} and Y-structure-based approaches~\citep{mani2004causal,mani2006theoretical,versteeg2022local}. Overall, most of these methods are designed for observational data and do not directly exploit information from multiple interventional datasets.

\textbf{Causal Discovery from Multiple Interventional Datasets.}
Interventional datasets can provide additional information for causal discovery beyond that available from observational data alone. Under causal sufficiency and known intervention targets, \citet{hauser2012characterization} propose GIES to learn causal structures from interventional data. Other methods, such as IGSP, also use known intervention targets to refine causal structure learning~\citep{wang2017permutation,yang2018characterizing}. When intervention targets are unknown, \citet{squires2020permutation} develop a permutation-based approach that jointly estimates causal structure and intervention targets. Related methods also consider causal discovery with unknown targets~\citep{he2016causal,brouillard2020differentiable,wang2022efficient,hagele2023bacadi}. In the presence of latent variables, several methods combine constraints across datasets or use augmented graphical representations with known intervention targets~\citep{triantafillou2015constraint,kocaoglu2019characterization,zhou2025characterization}. \citet{jaber2020causal} study causal discovery from observational and soft-interventional data with unknown targets and latent confounding, while other work combines information across multiple domains~\citep{li2023causal}. The Joint Causal Inference framework represents context information explicitly to support causal discovery from heterogeneous data~\citep{mooij2020joint}, and other work considers unknown interventions across partially overlapping variable sets~\citep{cao2024causal}. 
Despite these advances, many of these methods focus on learning global causal structures, rather than directly identifying the local structure around a target variable.

MMD-LCS~\citep{wang2022local} is closely related to our setting because it learns local structure from multiple interventional datasets with unknown targets. It identifies candidate parents and children across datasets and uses intervention information and V-structures to orient local edges. However, it assumes causal sufficiency and that the target variable is not intervened upon. Our work considers local structure learning in the presence of latent variables and allows interventions on the target variable.

\section{Preliminaries}
\label{sec:preliminaries}

\subsection{Notations and Definitions}
\label{sec:notations}

We adopt standard terminology from causal graphical models with latent variables~\cite{pearl2009causality,richardson2002ancestral,zhang2008causal}.
Individual variables, or vertices, are denoted by uppercase letters, e.g., $V$, while sets of variables are denoted by bold uppercase letters, e.g., $\mathbf{V}$.
Graphs are denoted by calligraphic letters, e.g., $\g$.
See~\cref{table:list-symbols} for the main notation and Section~A of the Supplementary Material for additional definitions.
\begin{table}[htp]
\centering
\small
\caption{The list of main symbols used in this paper}
\renewcommand{\arraystretch}{1.15}
\setlength{\tabcolsep}{4pt}

\begin{tabular}{p{0.30\columnwidth}p{0.62\columnwidth}}
\toprule
\textbf{Symbol} & \textbf{Description}\\ 
\midrule

$\mathbf{V}, \mathbf{O}, \mathbf{L}$
    & Sets of all, observed, and latent variables, respectively \\
$\DAG$            & Directed Acyclic Graph \\
$\ADMG$           & Acyclic Directed Mixed Graph \\
$\MAG$            & Maximal Ancestral Graph \\
$\PAG$            & Partial Ancestral Graph \\
$\Datasets = \{\Data_1, \dots, \Data_m\}$ 
                  & The collection of $m$ datasets\\
$\Isetset = \{\Iset_1, \dots, \Iset_m\}$ 
                  & Unknown intervention-target sets corresponding to $m$ datasets \\
$\ADMGi$ & The post-intervention ADMG for dataset $\Data_i$ \\
$\MAGi$  & The post-intervention MAG for dataset $\Data_i$ \\
$\PAGi$ & The post-intervention PAG for dataset $\Data_i$ \\
$\MB(T, \Data_i)$ 
& The MB of $T$ associated with dataset $\Data_i$ \\
                  
$\MBplus(T, \Data_i)$ 
                  & $\MBplus(T,\Data_i)=\MB(T,\Data_i)\cup\{T\}$\\
$\g[L]_{i}(T)$    
                  & The local structure learned over $\MBplus(T, \Data_i)$\\
$\g[L]_{i}$    
                  & The local structure learned for dataset $\Data_i$ \\
$\mathrm{Sep}_i(X,Y)$
    & A separating set for $X$ and $Y$ identified from dataset $\Data_i$ \\
$\mathbf{SepSets}_i$, $\mathbf{SepSets}$
    & Collections of separating sets for $\Data_i$ and across
      all datasets, respectively \\

\bottomrule
\end{tabular}
\label{table:list-symbols}
\end{table}

\textbf{Mixed Graphs.}
A \emph{\textbf{directed mixed graph}} contains directed edges $(\rightarrow)$ and bi-directed edges $(\leftrightarrow)$.
Each endpoint of an edge has a \emph{\textbf{mark}}, which is either a tail or an arrowhead.
A directed mixed graph is \emph{acyclic} if it contains no directed cycle.
Such a graph is called an \emph{\textbf{acyclic directed mixed graph}} (\emph{\textbf{ADMG}}, denoted by $\ADMG$).
An \emph{\textbf{inducing path}} between $X$ and $Y$ is a path on which every non-endpoint vertex is a collider and an ancestor of $X$ or $Y$.

\textbf{M-separation.}
In a directed mixed graph, a path $\pi$ between vertices $X$ and $Y$ is \emph{\textbf{m-connecting}} given a possibly empty set $\mathbf{Z}$, where $X,Y\notin\mathbf{Z}$, if every non-collider on $\pi$ is outside $\mathbf{Z}$ and every collider on $\pi$ is either in $\mathbf{Z}$ or has a descendant in $\mathbf{Z}$.
Two disjoint sets $\mathbf{X}$ and $\mathbf{Y}$ are \emph{\textbf{m-separated}} by $\mathbf{Z}$ if there is no m-connecting path between any vertex in $\mathbf{X}$ and any vertex in $\mathbf{Y}$ given $\mathbf{Z}$.

\textbf{Ancestral Graphs.}
An ADMG is \emph{ancestral} if it contains no almost directed cycle.
An ancestral graph is a \emph{maximal ancestral graph} (\emph{\textbf{MAG}}, denoted by $\MAG$) if every pair of non-adjacent vertices can be m-separated by a set of vertices.
A MAG reduces to a \emph{directed acyclic graph} (\emph{\textbf{DAG}}, denoted by $\DAG$) when it contains only directed edges.
Two MAGs are \emph{Markov equivalent} if they entail the same m-separations.
A partial ancestral graph (\emph{\textbf{PAG}}, denoted by $\PAG$) represents the equivalence class of a MAG.
In a PAG, a tail `$\--$' or an arrowhead `$>$' indicates that the corresponding mark is the same in every MAG in the equivalence class, whereas a circle `$\circ$' indicates that the mark is not definite.
For convenience, we use an asterisk `$\ast$' to denote any possible mark, i.e., $\circ$, $>$, or $\--$.

\textbf{DAGs to ADMGs/MAGs.}
Let $\DAG$ be a DAG over observed variables $\mathbf{O}$ and latent variables $\mathbf{L}$.
The induced ADMG over $\mathbf{O}$ is obtained by the latent projection\footnote{The formal definition of latent projection from a DAG to an ADMG is provided in the Section~B of Supplementary Material.} of $\DAG$ onto the observed variables.
In the resulting ADMG, directed edges represent direct causal relations in the observed context, whereas bi-directed edges represent latent confounding between pairs of variables~\cite{pearl1991theory,richardson2023nested}.
The corresponding MAG over $\mathbf{O}$ is obtained by marginalizing out $\mathbf{L}$ from $\DAG$, preserving conditional independence statements and ancestral relations among the observed variables $\mathbf{O}$~\cite{richardson2002ancestral,zhang2008completeness}.

\textbf{Markov Blanket.}
Given a dataset $\Data$ over a set of observed variables $\vars[O]$, the \emph{Markov blanket} (MB) of a variable $X\in\vars[O]$, denoted by $\MB(X,\Data)$, is a minimal subset of $\vars[O]\setminus\{X\}$ such that, under the distribution associated with $\Data$, $X$ is conditionally independent of all remaining variables given this subset.
We write $\MBplus(X,\Data)=\MB(X,\Data)\cup\{X\}$.

\subsection{Problem Setup}
\label{sec:problem-setup}

We consider a causal graphical model represented by an underlying DAG $\DAG$ over $\mathbf{V}=\mathbf{O}\cup\mathbf{L}$, where $\mathbf{O}$ and $\mathbf{L}$ denote the sets of observed and latent variables, respectively.
We assume no selection bias throughout.
We are given multiple datasets $\Datasets=\{\Data_1,\ldots,\Data_m\}$, each generated from $\DAG$ under a possibly empty hard intervention\footnote{A hard intervention replaces the causal mechanism of an intervened variable with an intervention assignment that does not depend on its original parents. Graphically, this corresponds to removing all incoming edges into the intervened variable in the underlying DAG~\citep{triantafillou2015constraint}.} on an unknown subset of observed variables.
The intervention-target set for dataset $\Data_i$ is denoted by $\Iset_i\subseteq\mathbf{O}$, and the intervention family is denoted by $\Isetset=\{\Iset_1,\ldots,\Iset_m\}$.
Let $\DAG_i$ denote the post-intervention DAG obtained by removing all incoming edges into the variables in $\Iset_i$ from $\DAG$.
The corresponding post-intervention ADMG $\ADMG_i$ is obtained by projecting $\DAG_i$ onto $\mathbf{O}$, and the corresponding post-intervention MAG $\MAG_i$ is obtained by marginalizing out $\mathbf{L}$ from $\DAG_i$. Let $\PAGi$ denote the PAG representing the Markov equivalence class $[\MAG_i]$ of $\MAG_i$.

For each dataset $\Data_i$, the observed interventional distribution is obtained by marginalizing out the latent variables $\mathbf{L}$:
\begin{equation}
P_i(\mathbf{O})
=
\sum_{\mathbf{L}}
\prod_{V\notin\Iset_i} P\bigl(V\mid\Pa(V,\DAG)\bigr)
\prod_{V\in\Iset_i} P_i(V),
\end{equation}
where $\Pa(V,\DAG)$ denotes the parents of $V$ in $\DAG$, and $P_i(V)$ denotes the intervention distribution of $V$.
For continuous latent variables, the summation is replaced by integration.

To learn causal structure from these datasets with unknown intervention targets, we adopt the following commonly used assumption on the intervention family~\citep{hauser2012characterization,he2016causal,yang2018characterizing,wang2022efficient,wang2022local,cao2024causal}.

\begin{assumption}[\textbf{Conservative}]
\label{assumption:conservative}
    A family of interventions $\Isetset = \{\Iset_1, \Iset_2, \dots, \Iset_m\}$ is said to be \emph{conservative} if for each vertex $X \in \bigcup_{i=1}^{m}\Iset_i$, there is some $\Iset_j \in \Isetset$ such that $X\notin \Iset_j$.
\end{assumption}

\textbf{Goal.}
Under the standard causal Markov and faithfulness assumptions and~\cref{assumption:conservative}, our goal is to learn the local causal structure around a target variable $T\in\mathbf{O}$ with respect to the underlying ADMG $\ADMG$ from the interventional distributions $\{P_1(\mathbf{O}),\ldots,P_m(\mathbf{O})\}$, without prior knowledge of the intervention-target sets $\Isetset$.

\begin{remark}
Note that MMD-LCS~\citep{wang2022local} is closely related to our work, as it also studies local causal discovery from multiple interventional datasets with unknown intervention targets.
However, it assumes causal sufficiency and requires the target variable not to be intervened upon in any dataset.
In contrast, our setting allows latent variables and interventions on the target variable, subject to the conservative assumption.
We further examine the effect of violating this assumption in~\cref{sec:synthetic-Data}.
\end{remark}

\begin{figure*}[t]
\centering
\begingroup
\definecolor{milcsData}{RGB}{69,112,157}
\definecolor{milcsLocal}{RGB}{76,139,108}
\definecolor{milcsIntegrated}{RGB}{162,114,55}

\resizebox{0.92\textwidth}{!}{%
\begin{tikzpicture}[
    every node/.style={font=\small,inner sep=0pt},
    obs/.style={
        circle,draw=black,fill=white,
        line width=0.7pt,minimum size=4.5mm
    },
    target/.style={
        obs,fill=red!20,line width=0.9pt
    },
    edge/.style={
        black,line width=0.7pt
    },
    outerbox/.style={
        rounded corners=3mm,line width=0.8pt
    },
    localbox/.style={
        rounded corners=2mm,line width=0.7pt,
        draw=milcsLocal,fill=milcsLocal!5
    },
    dataset/.style={
        rounded corners=2mm,line width=0.8pt,
        draw=milcsData,fill=milcsData!5,
        minimum width=24mm,minimum height=9mm,
        font=\large
    },
    flowline/.style={
        black,line width=2.5pt
    },
    flow/.style={
        flowline,-{Triangle[length=2.6mm,width=2.8mm]}
    },
    heading/.style={
        font=\small\bfseries,align=center
    },
    phaselabel/.style={
        font=\normalsize\bfseries,align=center
    },
    graphlabel/.style={
        font=\normalsize
    }
]

\draw[outerbox,draw=milcsData]
    (0,-0.95) rectangle (4.2,7.2);

\draw[outerbox,draw=milcsLocal]
    (6.0,-0.95) rectangle (13.8,7.2);

\draw[outerbox,draw=milcsIntegrated]
    (17.0,1.2) rectangle (24.0,5.9);

\node[heading] at (2.1,6.75)
    {Interventional datasets};

\node[heading] at (9.9,6.75)
    {Local structures};

\node[heading] at (20.5,5.45)
    {Structure integration};

\foreach \i/\y/\sx/\sy in {1/5.3/9.25/0, 2/2.95/9.40/0, 3/0.35/10.15/-0.18}{
    \def\idx{\ifnum\i=3 m\else\i\fi}

    \node[dataset] at (2.1,\y)
        {$\Data_{\idx}$};

    \draw[localbox]
        (6.35,\y-1.15) rectangle (13.45,\y+0.95);

    \draw[flow]
        (3.3,\y) -- (6.25,\y);

    \begin{scope}[shift={(\sx,{\y+\sy})}]
        \node[obs]    (F) at (-1.65, 0.58) {$F$};
        \node[obs]    (E) at (-1.65,-0.42) {$E$};
        \node[target] (T) at (-0.15, 0.15) {$T$};

        \draw[edge,circle-arcsq] (F) -- (T);
        \draw[edge,circle-arcsq] (E) -- (T);

        \ifnum\i<3
            \node[obs] (A) at ( 1.35, 0.15) {$A$};
            \node[obs] (D) at (-0.15,-0.78) {$D$};
            \draw[edge,-arcsq] (T) -- (A);

            \ifnum\i=1
                \node[obs] (C) at ( 1.60,-0.78) {$C$};
                \draw[edge,-arcsq]       (T) -- (D);
                \draw[edge,circle-arcsq] (C) -- (D);
            \else
                \draw[edge,arcsq-arcsq]  (A) -- (D);
            \fi
        \fi
    \end{scope}

    \node[graphlabel] at (12.2,\y-0.05)
        {$\g[L]_{\idx}$};
}

\foreach \x in {2.1,9.9}{
    \foreach \dy in {-0.12,0,0.12}{
        \fill (\x,{1.55+\dy}) circle[radius=0.5pt];
    }
}

\draw[flowline] (13.45,5.3)  -- (15.2,5.3);
\draw[flowline] (13.45,2.95) -- (15.2,2.95);
\draw[flowline] (13.45,0.35) -- (15.2,0.35);
\draw[flowline] (15.2,0.35)  -- (15.2,5.3);
\draw[flow]     (15.2,2.95)  -- (17.35,2.95);

\draw[
    rounded corners=2mm,
    line width=0.7pt,
    draw=milcsIntegrated,
    fill=milcsIntegrated!10
]
    (17.45,1.65) rectangle (23.55,4.9);

\begin{scope}[shift={(20.3,3.2)}]
    \node[obs]    (F) at (-1.60, 0.85) {$F$};
    \node[obs]    (E) at (-1.60,-0.40) {$E$};
    \node[target] (T) at (-0.20, 0.25) {$T$};
    \node[obs]    (A) at ( 1.25, 0.25) {$A$};
    \node[obs]    (D) at (-0.20,-0.90) {$D$};
    \node[obs]    (C) at ( 1.70,-1.10) {$C$};

    \draw[edge,circle-arcsq] (F) -- (T);
    \draw[edge,circle-arcsq] (E) -- (T);
    \draw[edge,-arcsq]       (T) -- (A);
    \draw[edge,arcsq-arcsq]  (A) -- (D);
    \draw[edge,circle-arcsq] (C) -- (D);
\end{scope}

\node[graphlabel] at (20.5,0.65)
    {Integrated graph $\g$};

\node[phaselabel] at (6.9,-1.65)
    {Phase I: Local Learning from a Single Dataset};

\node[phaselabel] at (20.5,-1.65)
    {Phase II: Multi-Local-Structures Integration};

\end{tikzpicture}%
}
\endgroup

\caption{
Overview of the two-phase procedure in \method{}.
Phase I learns a local structure $\g[L]_{i}$ from each interventional dataset $\Data_i$.
Phase II integrates these structures to obtain the graph $\g$.
The target variable $T$ is highlighted in red.
}
\label{fig:causal-structure-integration}
\end{figure*}
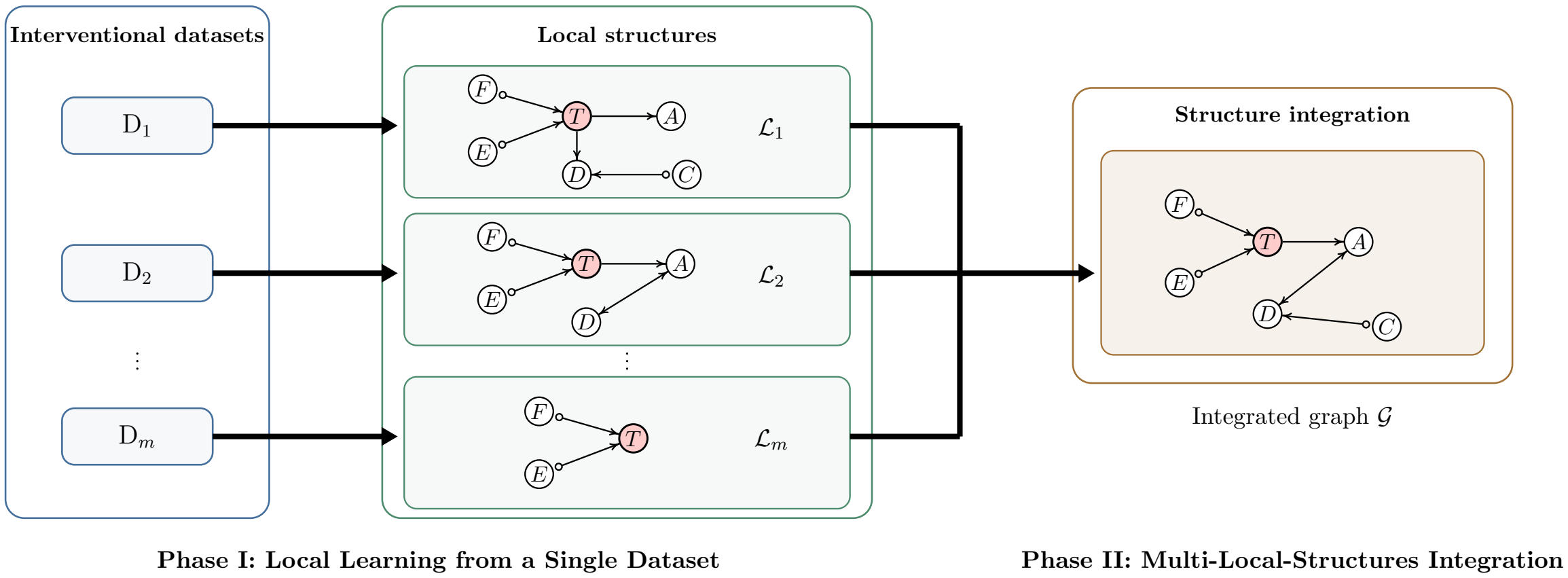
\section{Algorithm and Theoretical Guarantees}
\label{sec:theoretical-results}

This section presents \textbf{\method} for learning the local causal structure around a target variable $T$ from multiple hard-intervention datasets with unknown intervention targets in the presence of latent variables. Specifically, we first provide an overview of \method{} in~\cref{sec:overview-alg} and then present the technical details of each phase, together with the corresponding theoretical guarantees, in~\cref{sec:single-dataset,sec:multi-integration}. Finally, \cref{sec:milcs-alg} summarizes the complete algorithm and establishes its overall correctness guarantee.

\subsection{Algorithm Overview}
\label{sec:overview-alg}

We begin with a property of the Markov blankets learned from multiple interventional datasets. \footnote{MB-based local learning has also been used in observational settings, e.g.,~\citet{xie2024local}. Our analysis differs by establishing local identification properties under interventional distributions and considering multiple datasets with unknown intervention targets.}
We use this property to select candidate variables when searching for the parents and children of $T$ in the underlying ADMG.

\begin{theorem}
\label{theorem:mutli-mb-pc}
Let $\MB(T,\Data_i)$ denote the Markov blanket of $T$ associated with dataset $\Data_i$, and let $\Pa(T,\ADMG)$ and $\Ch(T,\ADMG)$ denote the parents and children of $T$ in the underlying ADMG $\ADMG$.
Under~\cref{assumption:conservative}, we have
\[
\Pa(T,\ADMG)\cup\Ch(T,\ADMG)
\subseteq
\bigcup_{i=1}^{m}\MB(T,\Data_i).
\]
\end{theorem}

\Cref{theorem:mutli-mb-pc} shows that the union of the Markov blankets of $T$ across datasets contains its parents and children in the underlying ADMG.
However, this union may also contain other variables and does not distinguish parents from children.
Building on this result, \method{} first learns a local structure over $\MBplus(T,\Data_i)$ from each dataset $\Data_i$ and then integrates the resulting structures across datasets.
As illustrated in~\cref{fig:causal-structure-integration}, this procedure consists of the following two phases:

\begin{itemize}[leftmargin=10pt]
    \item \textbf{(Phase I) Local Learning from a Single Dataset.} 
    For each dataset $\Data_i\in\Datasets$, \method{} identifies the Markov blanket of $T$ and uses conditional independence information to learn a local graph $\g[L]_i(T)$ over
    $\MBplus(T,\Data_i)$.

    \item \textbf{(Phase II) Multi-Local-Structures Integration.} 
    \method{} combines edges and definite endpoint marks from
    $\{\g[L]_i\}_{i=1}^{m}$ to construct the integrated graph $\g$.
    It uses differences across datasets to remove adjacencies that
    can be ruled out in the underlying ADMG $\ADMG$. 
\end{itemize}

These two phases are applied within a recursive search procedure that starts from $T$ and extends to other relevant variables to obtain additional structural information around $T$.
At each iteration, \method{} updates $\g$
with the local structural information learned around the variable
being processed.
The procedure terminates when the local structure around $T$ has been determined or when all relevant variables have been processed.

\subsection{Phase I: Local Learning from a Single Dataset}
\label{sec:single-dataset}
In this phase, \method{} learns a local graph $\g[L]_i(T)$ from each
interventional dataset $\Data_i$ using conditional independence
information over $\MBplus(T,\Data_i)$. To understand what this local
graph captures about the structure around $T$, we need to address the
following question:

\begin{center}
\begin{minipage}{0.98\linewidth}
\myitem~\textit{Which adjacencies incident to $T$ and which
V-structures involving $T$ in the post-intervention PAG $\PAGi$
over all observed variables can be identified from $\g[L]_i(T)$?}
\end{minipage}
\end{center}


To determine whether $T$ and another variable are adjacent in $\PAGi$,
we check whether any set of observed variables m-separates them.
The following result shows that this search can be restricted to
the Markov blanket of $T$.

\begin{theorem}
\label{theorem:intervention-m-separated}
Let $\PAGi$ be the post-intervention PAG over $\mathbf{O}$ associated with the $i$-th dataset $\Data_i$, and let $T\in\mathbf{O}$ be a target variable.
For any variable $V\in\MB(T,\Data_i)$, we have
\[
\begin{aligned}
&\exists\,\mathbf{Z}\subseteq \mathbf{O}\setminus\{T,V\}
\text{ m-separates } T \text{ and } V \text{ in } \PAGi \\
&\Longleftrightarrow
\exists\,\mathbf{Z}'\subseteq \MB(T,\Data_i)\setminus\{V\}
\text{ m-separates } T \text{ and } V \text{ in } \PAGi.
\end{aligned}
\]
Consequently, $T$ and $V$ are adjacent in $\g[L]_i(T)$ if and only if they are adjacent in $\PAGi$.
\end{theorem}

\cref{theorem:intervention-m-separated} implies that, for every
$V\in\MB(T,\Data_i)$, $T$ and $V$ are adjacent in $\g[L]_i(T)$
if and only if they are adjacent in $\PAGi$.
Since $\MB(T,\Data_i)$ separates $T$ from every variable outside
$\MBplus(T,\Data_i)$, all adjacencies incident to $T$ in $\PAGi$
can be identified using CI information within $\MBplus(T,\Data_i)$.

We next compare the V-structures involving $T$ in $\g[L]_i(T)$
and $\PAGi$. A V-structure is a collider triple whose two outer
vertices are nonadjacent.

\begin{theorem}
\label{theorem:local-colliders}
Let $\g[L]_i(T)$ denote the local structure learned over $\MBplus(T,\Data_i)$, and let $X,Y\in\MB(T,\Data_i)$. Then the following statements hold:
\begin{itemize}[leftmargin=15pt,itemsep=1pt,topsep=0pt,parsep=0pt]
    \item \textbf{V1.} If a V-structure $X *\!\!\rightarrow T \leftarrow\!\!* Y$ exists in $\g[L]_i(T)$, then it also exists in $\PAGi$.
    \item \textbf{V2.} A V-structure $T *\!\!\rightarrow X \leftarrow\!\!* Y$ exists in $\g[L]_i(T)$ if and only if it exists in $\PAGi$.
\end{itemize}
\end{theorem}

\Cref{theorem:local-colliders} shows that the V-structures involving
$T$ identified in $\g[L]_i(T)$ also appear in $\PAGi$.
For integration across datasets, \method{} retains the edges
forming these V-structures together with the edges incident to
$T$ in $\g[L]_i(T)$, yielding the locally learned consistent structure $\g[L]_i$ relative to each $\Data_i$.

\subsection{Phase II: Multi-Local-Structures Integration}
\label{sec:multi-integration}

\begin{figure*}[hpt!]
\centering
\begin{tikzpicture}[
    scale=0.6,
    every node/.style={font=\small},
    obs/.style={circle, draw=black, fill=white, line width=0.8pt, minimum size=4.5mm, inner sep=0pt},
    target/.style={circle, draw=black, fill=red!20, line width=0.9pt, minimum size=4.5mm, inner sep=0pt},
    edge/.style={black, line width=0.75pt},
    edgehighlight/.style={red!75!black, line width=1.2pt},
    sep/.style={dashed, gray!70, line width=0.8pt},
    subtitle/.style={font=\small},
    legendtext/.style={font=\scriptsize, align=left}
]

\begin{scope}[shift={(-4,0)}]
    \node[obs]    (F) at (-1.0, 2.6) {$F$};
    \node[obs]    (E) at (-1.0, 1.0) {$E$};
    \node[target] (T) at ( 0.5, 1.8) {$T$};
    \node[obs]    (A) at ( 2.0, 1.8) {$A$};
    \node[obs]    (B) at ( 2.0, 0.3) {$B$};
    \node[obs]    (C) at ( 2.0,-1.2) {$C$};
    \node[obs]    (D) at ( 0.5,-0.5) {$D$};

    \draw[edge, -arcsq]       (F) -- (T);
    \draw[edge, -arcsq]       (E) -- (T);
    \draw[edge, -arcsq]       (T) -- (A);
    \draw[edge, -arcsq]       (A) -- (B);
    \draw[edge, arcsq-arcsq]  (A) -- (D);
    \draw[edge, -arcsq]       (B) -- (C);
    \draw[edge, -arcsq]       (C) -- (D);

    \node[subtitle] at (0.55,-2.05) {\textbf{(a)} $\ADMG$};
\end{scope}

\draw[sep] (-0.3,-2.0) -- (-0.3,3.3);
\begin{scope}[shift={(1.9,0)}]
    \node[obs]    (F) at (-1.0, 2.6) {$F$};
    \node[obs]    (E) at (-1.0, 1.0) {$E$};
    \node[target] (T) at ( 0.5, 1.8) {$T$};
    \node[obs]    (A) at ( 2.0, 1.8) {$A$};
    \node[obs]    (C) at ( 2.0,-0.8) {$C$};
    \node[obs]    (D) at ( 0.5, 0.0) {$D$};

    \draw[edge, circle-arcsq] (E) -- (T);
    \draw[edge, circle-arcsq] (F) -- (T);
    \draw[edge, -arcsq]       (T) -- (D);
    \draw[edge, -arcsq]       (T) -- (A);
    \draw[edge, circle-arcsq] (C) -- (D);

    \node[subtitle] at (0.55,-2.05) {\textbf{(b)} $\g[L]_{1}$, $\Iset_1=\emptyset$};
\end{scope}
\begin{scope}[shift={(7.7,0)}]
    \node[obs]    (F) at (-1.0, 2.6) {$F$};
    \node[obs]    (E) at (-1.0, 1.0) {$E$};
    \node[target] (T) at ( 0.5, 1.8) {$T$};
    \node[obs]    (A) at ( 2.0, 1.8) {$A$};
    \node[obs]    (D) at ( 0.5, 0.0) {$D$};

    \draw[edge, circle-arcsq] (E) -- (T);
    \draw[edge, circle-arcsq] (F) -- (T);
    \draw[edge, -arcsq]       (T) -- (A);
    \draw[edge, arcsq-arcsq]  (A) -- (D);

    \node[subtitle] at (0.55,-2.05) {\textbf{(c)} $\g[L]_{2}$, $\Iset_2=\{B\}$};
\end{scope}
\draw[sep] (11,-2.0) -- (11,3.3);
\begin{scope}[shift={(13.3,0)}]
    \node[obs]    (F) at (-1.0, 2.6) {$F$};
    \node[obs]    (E) at (-1.0, 1.0) {$E$};
    \node[target] (T) at ( 0.5, 1.8) {$T$};
    \node[obs]    (A) at ( 2.0, 1.8) {$A$};
    \node[obs]    (C) at ( 2.0,-0.8) {$C$};
    \node[obs]    (D) at ( 0.5, 0.0) {$D$};

    \draw[edge, circle-arcsq] (E) -- (T);
    \draw[edge, circle-arcsq] (F) -- (T);
    \draw[edge, -arcsq]       (T) -- (A);
    \draw[edge, arcsq-arcsq]  (A) -- (D);
    \draw[edgehighlight, -arcsq] (T) -- (D);
    \draw[edge, circle-arcsq] (C) -- (D);

    \node[subtitle] at (0.55,-2.05) {\textbf{(d)} Integrated $\g$};
\end{scope}
\begin{scope}[shift={(19.0,0)}]
    \node[obs]    (F) at (-1.0, 2.6) {$F$};
    \node[obs]    (E) at (-1.0, 1.0) {$E$};
    \node[target] (T) at ( 0.5, 1.8) {$T$};
    \node[obs]    (A) at ( 2.0, 1.8) {$A$};
    \node[obs]    (C) at ( 2.0,-0.8) {$C$};
    \node[obs]    (D) at ( 0.5, 0.0) {$D$};

    \draw[edge, circle-arcsq] (E) -- (T);
    \draw[edge, circle-arcsq] (F) -- (T);
    \draw[edge, -arcsq]       (T) -- (A);
    \draw[edge, arcsq-arcsq]  (A) -- (D);
    \draw[edge, circle-arcsq] (C) -- (D);

    \node[subtitle] at (0.9,-2.05) {\textbf{(e)} $\g$ after edge removal};
\end{scope}

\end{tikzpicture}

\caption{
Illustration of the structure integration procedure in~\cref{def:integration}.
\textbf{(a)} The underlying ADMG $\ADMG$.
\textbf{(b)--(c)} The local subgraphs $\g[L]_1$ and $\g[L]_2$
extracted in Phase~I.
\textbf{(d)} The preliminary graph after edge merging and mark merging.
\textbf{(e)} The integrated graph $\g$ after removing the highlighted
edge $T-D$ using~\cref{lemma:definite-non-adjacent}.
The target variable $T$ is highlighted in red.
}
\label{fig:integration-example}
\end{figure*}
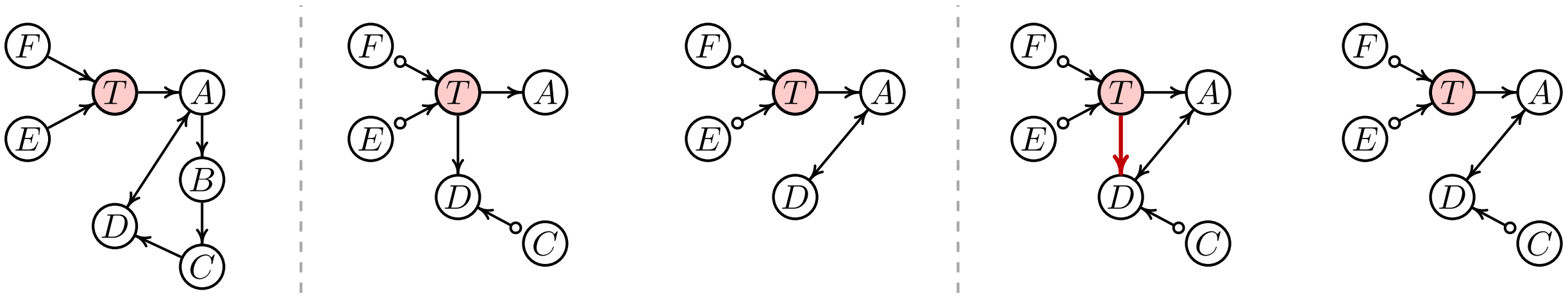

In this phase, \method{} integrates the local structures
$\{\g[L]_i\}_{i=1}^{m}$ obtained in Phase I into a single graph $\g$.
To see how to interpret this graph, we first consider the following
question:

\begin{center}
\begin{minipage}{0.98\linewidth}
\myitem~\textit{Does merging these local structures necessarily yield a PAG?}
\end{minipage}
\end{center}

In fact, this is not necessarily the case. Hard interventions can
change ancestral relations across datasets, so combining definite
endpoint marks from different datasets can violate the ancestral
constraints of a PAG. The following example illustrates how this
can happen.

\begin{example}
\label{example:almost-cycle}
Consider the underlying ADMG $\ADMG$ with $A\to T\leftarrow B$,
$T\to C\to D$, $E\to C$, and $T\leftrightarrow D$.
Suppose we have two datasets $\Data_1$ and $\Data_2$, with
$\Iset_1=\emptyset$ and $\Iset_2=\{C\}$, respectively.
The PAG for $\Data_1$ contains the directed path $T\to C\to D$,
while the PAG for $\Data_2$ contains the bi-directed edge
$T\leftrightarrow D$. Taken together, these edges form an almost
directed cycle, which violates the ancestral constraints of a PAG.
\end{example}

The edges forming this cycle coexist in the underlying ADMG $\ADMG$.
In what follows, we use $\ADMG$ as the reference for interpreting
the edges and endpoint marks of the integrated graph $\g$.
This leads to a second question:

\begin{center}
\begin{minipage}{0.98\linewidth}
\myitem~\textit{How can we use differences across datasets to
integrate the local structures when the intervention targets
are unknown?}
\end{minipage}
\end{center}

We begin by taking the union of the edges in the local structures
and combining their definite endpoint marks. 
Note that the resulting graph may contain adjacencies between variables that are nonadjacent in the underlying ADMG $\ADMG$. Such adjacencies arise from inducing paths in $\ADMG$ that persist in some post-intervention ADMGs. Interestingly, information from multiple datasets with unknown intervention targets allows us to remove some of these adjacencies. The key observation is that two variables are nonadjacent in $\ADMG$ whenever a separating set is found in a dataset where neither variable was intervened upon. This is because interventions on other variables preserve any existing edge between them. And we can verify
this condition when the local structure from that same dataset
has an arrowhead at each variable. The following lemma formalizes
this criterion for edge removal.


\begin{lemma}
\label{lemma:definite-non-adjacent}
Suppose $X$ and $Y$ are adjacent in $\g[L]_i$ and a separating set
for $X$ and $Y$ is identified during local learning from $\Data_j$.
If $\g[L]_j$ has an arrowhead at $X$ and an arrowhead at $Y$,
then $X$ and $Y$ are nonadjacent in the underlying ADMG $\ADMG$.
\end{lemma}

Intuitively, the two arrowheads indicate that neither $X$ nor $Y$ was intervened
upon in $\Data_j$. Any edge between them in $\ADMG$ would therefore
persist in $\ADMG_j$. The separating set rules out such an edge
in $\ADMG_j$ and hence in $\ADMG$.

We now summarize the complete structure integration procedure.

\begin{definition}[\textbf{Structure Integration}]
\label{def:integration}
Given the local structures $\{\g[L]_i\}_{i=1}^{m}$, construct
the integrated graph $\g$ over $\mathbf{O}$ as follows.
\begin{enumerate}[leftmargin=25pt,itemsep=1pt,topsep=0pt,parsep=0pt,
label=\textbf{(\roman*)}]
    \item \textbf{Edge merging.}
    For each pair $X,Y\in\mathbf{O}$ that is adjacent in at least
    one local structure, add the edge $X\circ\!\!-\!\!\circ Y$
    to $\g$.

    \item \textbf{Mark merging.}
    For each endpoint of each added edge $X-Y$, transfer the
    definite mark (\ie, an arrowhead $>$ or a tail $\--$) from
    the corresponding endpoint of $X-Y$ in a local structure
    whenever such a mark is available.\footnote{If two local
    structures assign a tail and an arrowhead to the same
    endpoint of an edge, we omit that edge from $\g$.
    Under oracle CI tests and the Phase~I orientation rules,
    such an edge corresponds to an inducing path between
    nonadjacent vertices in the underlying ADMG $\ADMG$. See Section~C of the Supplementary Material for more details.}

    \item \textbf{Edge removal.}
    Remove an edge $X-Y$ from $\g$ if
    \cref{lemma:definite-non-adjacent} establishes that $X$ and $Y$
    are nonadjacent in $\ADMG$.
\end{enumerate}
\end{definition}

\begin{example}
Consider the underlying ADMG $\ADMG$ in
\cref{fig:integration-example}(a) and two datasets with intervention
targets $\Iset_1=\emptyset$ and $\Iset_2=\{B\}$.
\Cref{fig:integration-example}(b) and (c) show the local subgraphs
$\g[L]_1$ and $\g[L]_2$ extracted in Phase I.
The initial merge yields the graph in \cref{fig:integration-example}(d),
which includes the edge $T\to D$ from $\g[L]_1$.

Local learning from $\Data_2$ identifies a separating set for $T$
and $D$. In $\g[L]_2$, the edges $F-T$ and $A-D$ have arrowheads
at $T$ and $D$, respectively. By~\cref{lemma:definite-non-adjacent},
$T$ and $D$ are nonadjacent in $\ADMG$. The edge $T-D$ is therefore
removed, yielding the refined graph in \cref{fig:integration-example}(e).
\end{example}
The following theorem characterizes the retained edges and their
definite endpoint marks with respect to the underlying ADMG $\ADMG$.

\begin{theorem}
\label{lemma:global-consistency}
Let $\g$ be the integrated graph obtained by
applying~\cref{def:integration} to $\{\g[L]_i\}_{i=1}^{m}$.
For every retained edge $X-Y$ in $\g$, one of the following holds.
\begin{itemize}[leftmargin=15pt,itemsep=0pt,topsep=0pt,parsep=0pt]
    \item $X$ and $Y$ are adjacent in the underlying ADMG $\ADMG$.
    The definite endpoint marks on $X-Y$ in $\g$ agree with the
    corresponding marks of an edge between $X$ and $Y$ in $\ADMG$.

    \item $X$ and $Y$ are nonadjacent in $\ADMG$ and are connected
    by an inducing path in $\ADMG$. The definite endpoint marks on
    $X-Y$ in $\g$ agree with the corresponding endpoint marks of
    that path.
\end{itemize}
\end{theorem}

By~\cref{lemma:global-consistency}, if $X$ and $Y$ are adjacent
in $\g$, no subset of the remaining observed variables m-separates
them in $\ADMG$. This holds whether the adjacency in $\g$
corresponds to an edge or to an inducing path in $\ADMG$.

\subsection{The Complete \method{} Algorithm}
\label{sec:milcs-alg}

In this subsection, we describe the complete \method{} algorithm in detail, with pseudocode provided in~\cref{alg:milcs}.
The candidate list initially contains only the target variable $T$. At each iteration, \method{} selects the first variable $X$ on the list and performs the following steps.
\begin{itemize}[leftmargin=12pt,itemsep=2pt,topsep=2pt,parsep=0pt]
    \item \textbf{Local learning} (lines~5--10).
For each dataset $\Data_i$, \textsc{MBLearn} returns
$\MBplus(X,\Data_i)$, which consists of $X$ and its Markov blanket.
Using CI information over this set, \textsc{LocalLearn} constructs
the local graph $\g[L]_i(X)$ and records the separating sets.
In practice, \textsc{LocalLearn} can be implemented using a
constraint-based learner that allows for latent confounding, such as
FCI~\citep{spirtes1995fci}, L-MARVEL~\citep{akbari2021recursive},
or ICD~\citep{rohekar2021iterative}.\footnote{In Phase~I, we first
orient unshielded colliders (R0) and then use only FCI rules R1--R3
to propagate orientations. Section~F of the Supplementary Material
explains this restriction.}
From $\g[L]_i(X)$, \method{} extracts the edges incident to $X$ and
the edges of V-structures involving $X$ to form $\g[L]_i$.

    \item \textbf{Structure integration and orientation} (lines~12--13).
\method{} updates $\g$ by integrating the local structures
$\{\g[L]_i\}_{i=1}^{m}$ according to~\cref{def:integration}.
To resolve some of the remaining circle marks, \textsc{Orient$\g$}
applies only a variant of FCI rule R1 that uses the separating sets
recorded in Phase~I.
Because endpoint marks in $\g$ can come from different interventional
datasets, applying other FCI rules directly to $\g$ can produce
orientations that conflict with the underlying ADMG $\ADMG$.
Section~G of the Supplementary Material explains this restriction
and provides a counterexample.

    \item \textbf{Candidate list update} (lines~14--15).
    \method{} marks $X$ as processed and removes it from the
    candidate list. It then adds any unprocessed variables in
    $\bigcup_{i=1}^{m}\MB(X,\Data_i)$ that are not already
    on the list.
\end{itemize}

The search terminates when the local structure around $T$ has been
determined or when the candidate list is empty.
We would like to highlight the following point about early stopping in \method{}.

\begin{remark}
Note that \method{} does not use the $\mathcal{R}3$ stopping rule of
MMB-by-MMB~\citep[Theorem~3]{xie2024local}.\footnote{Consider paths that begin at $T$ with an unoriented edge
and reach a variable $Y$ on the waitlist through already processed
vertices. Under $\mathcal{R}3$, the search may stop if every such path ends in $X*\!\to Y$.}
If the search stops when either the local graph $\g[L]_i(T)$ or the integrated graph $\g$ satisfies $\mathcal{R}3$, it may miss causal information that could be revealed by further exploration.
Section~H of the Supplementary Material gives a counterexample
for each case.
\end{remark}
\begin{algorithm}[hpt!]
\caption{\method: \textbf{M}ulti-\textbf{I}ntervention \textbf{L}ocal \textbf{C}ausal \textbf{S}tructure Learning}
\label{alg:milcs}
\begin{algorithmic}[1]
\REQUIRE Observed datasets $\Datasets=\{\Data_1,\dots,\Data_m\}$; target variable $T$

\STATE Initialize: $\g \leftarrow \emptyset$;
$\{\g[L]_{1},\dots,\g[L]_{m}\}\leftarrow\emptyset$;
$\mathbf{Waitlist}\leftarrow\{T\}$;
$\mathbf{Donelist}\leftarrow\emptyset$;
$\mathbf{SepSets}_i\leftarrow\emptyset$ for all $i$; $\mathbf{SepSets}\leftarrow\emptyset$

\REPEAT

    \STATE $X \leftarrow$ the head node of $\mathbf{Waitlist}$

    \algcomment{Phase I: Local Learning from a Single Dataset}

    \FOR{$i=1$ to $m$}
        \STATE $\MBplus(X,\Data_i)\leftarrow
        \textsc{MBLearn}(X,\Data_i)$
        \STATE $(\g[L]_i(X),\mathbf{SepSets}_i)
        \leftarrow \textsc{LocalLearn} (\MBplus(X,\Data_i),\mathbf{SepSets}_i)$
        
        \STATE $\mathbf{SepSets}\leftarrow \mathbf{SepSets}\cup\mathbf{SepSets}_{i}$

        \STATE $\g[L]_{i}\leftarrow$ edges connected to $X$
        and V-structures containing $X$ in $\g[L]_i(X)$
    \ENDFOR

    \algcomment{Phase II: Multi-Local-Structures Integration}

    \STATE Update $\g$ by applying \textbf{Structure Integration}
    to $\{\g[L]_i\}_{i=1}^{m}$

    \STATE $\g \leftarrow \textsc{Orient$\g$}(\g,\mathbf{SepSets})$

    \STATE $\mathbf{Donelist}\leftarrow
    \mathbf{Donelist}\cup\{X\}$

    \STATE $\mathbf{Waitlist}\leftarrow
    \left(\mathbf{Waitlist}\cup
    \bigcup_{i=1}^{m}\MB(X,\Data_i)\right)
    \setminus\mathbf{Donelist}$

\UNTIL{
$\mathbf{Waitlist}=\emptyset$
\OR the local structure around $T$ has been determined
}

\ENSURE The local structure $\g$ around $T$
\end{algorithmic}
\end{algorithm}

\begin{algorithm}[hpt!]
\caption{: $\textsc{MBLearn}$}
\label{alg:mb_alg}
\begin{algorithmic}[1]
\REQUIRE Observed dataset $\Data_i$; target variable $X$.

\STATE Initialize: $\MB(X, \Data_i) \leftarrow \emptyset$

\FOR{each $Y \in \mathbf{O} \setminus \{X\}$}
    \IF{$X \nCI Y \mid \mathbf{O} \setminus \{X,Y\}$}
        \STATE $\MB(X, \Data_i) \leftarrow \MB(X, \Data_i) \cup \{Y\}$
    \ENDIF
\ENDFOR

\STATE $\MBplus(X, \Data_i)\leftarrow \{X\} \cup \MB(X, \Data_i)$

\ENSURE $\MBplus(X, \Data_i)$
\end{algorithmic}
\end{algorithm}

The following theorem gives the correctness guarantee for the local
structure returned by \method{}.

\begin{theorem}[Correctness]
\label{theorem:correctness}
Suppose that the intervention family is conservative
(\cref{assumption:conservative}) and that \method{} has access
to a conditional independence oracle.
Let $\g$ be the local graph around $T$ returned by \method{}.
Each edge $X-Y$ in $\g$ corresponds to an edge between $X$ and $Y$
in the underlying ADMG $\ADMG$ or, if $X$ and $Y$ are nonadjacent
in $\ADMG$, to an inducing path between them.
Whenever $\g$ assigns a tail or an arrowhead to an endpoint of
$X-Y$, the corresponding edge or inducing path in $\ADMG$ has
the same mark at that endpoint.
\end{theorem}



\textbf{Complexity of \method.}
Let $p=|\vars[O]|$ denote the number of observed variables.
The computational cost of \method mainly consists of two parts: identifying local search spaces via MB learning, and learning local causal structures within these search spaces.
For the first part, if an MB discovery algorithm such as TC~\cite{pellet2008using} is used, learning the MB of one variable across $m$ datasets costs $\mathcal{O}(mp)$.
For the second part, if a constraint-based learner~\cite{spirtes1995fci,akbari2021recursive,rohekar2021iterative} is used for local structure learning, the worst-case cost over the $m$ MB subproblems is bounded by
$
\mathcal{O}\!\left(mL(|\MB|)\right),
$
where $|\MB|$ denotes the maximum Markov blanket size encountered during the procedure, and $L(\cdot)$ denotes the time complexity of the local learner as a function of the size of the subproblem.
If the recursive search takes at most $k$ iterations, the overall complexity of \method is bounded by
$
\mathcal{O}\!\left(km\left(p+L(|\MB|)\right)\right).
$
Since small MBs are common in many real-world
applications and have long motivated local causal
discovery~\citep{margaritis1999bayesian,tsamardinos2003time,aliferis2003hiton,aliferis2010local,pena2007towards}, \ie, $|\MB|\ll p$, \method can substantially reduce the computational burden compared with applying a global structure learner over all observed variables.

\section{Experiments on Synthetic Data}
\label{sec:synthetic-Data}
In this section, we first describe the experimental setup.
We then examine the effects of sample size, the number of interventional datasets, and the latent-variable ratio.
Next, we compare \method{} with the baselines under four settings determined by whether the target variable is intervened upon and whether latent variables are present.
Finally, we evaluate the performance of \method{} when the conservative intervention-family assumption is violated.

\subsection{Experimental Setup}
\label{sec:experimental-setup}

\textbf{Baseline Methods.}
We compare \method{} with five baselines for causal discovery from multiple interventional datasets with unknown intervention targets.
The global methods include HE-GENG~\citep{he2016causal}, FCI-JCI~\citep{mooij2020joint}, and CDUIOV~\citep{cao2024causal}.
FCI-JCI and CDUIOV allow latent variables, whereas HE-GENG assumes causal sufficiency.
The local methods include PCD-MMDPC~\citep{yin2008partial,wang2022local} and MMD-LCS~\citep{wang2022local}, both developed under causal sufficiency.
PCD-MMDPC combines the PCD-by-PCD strategy with the MMD-PC procedure and orients edges by recursively identifying invariant V-structures.
MMD-LCS additionally exploits intervention-induced changes to orient some edges around the target variable, assuming that the target is not intervened upon in any dataset.
We use the MATLAB implementations provided by the authors for CDUIOV, PCD-MMDPC, and MMD-LCS, and reimplement HE-GENG in Python.
For FCI-JCI, we instantiate the JCI framework with FCI~\citep{spirtes1995fci} using the publicly available implementation.\footnote{\url{https://github.com/caus-am/jci}}

\textbf{Evaluation Metrics.}
We evaluate structural accuracy using mark-level precision (\textbf{MarkP}), recall (\textbf{MarkR}), and F1-score (\textbf{MarkF1}) with respect to the ground-truth local structure around the target variable in the underlying ADMG.
MarkP is the proportion of correctly recovered endpoint marks among all predicted endpoint marks, while MarkR is the proportion of correctly recovered endpoint marks among all endpoint marks in the ground-truth local structure.
MarkF1 is the harmonic mean of MarkP and MarkR.
Note that the underlying ADMG may not be fully identifiable from the available interventional data.
Consequently, achieving a value of one for all three mark-level metrics is not guaranteed, even with accurate CI information.
We also report the number of conditional independence tests (\textbf{CI tests}) as a measure of computational cost.

\textbf{Data Generation.}
We generate synthetic data using three Bayesian network structures of different sizes from the Bayesian Network Repository\footnote{\url{https://www.bnlearn.com/bnrepository/}}: ALARM, ANDES, and LINK, with 37, 223, and 724 nodes, respectively.
These networks span tens to several hundred variables, allowing us to evaluate structural accuracy and computational cost across different network sizes.
Following~\citet{mooij2020joint}, we instantiate each structure as a linear Gaussian SCM, with edge coefficients sampled uniformly from $[-1,-0.5]\cup[0.5,1]$ and independent standard Gaussian noise.
Unless otherwise specified, we randomly select 4, 12, and 30 variables with at least two children as latent variables in ALARM, ANDES, and LINK, respectively, while the remaining variables are observed.
For each dataset, we randomly select 2, 5, and 10 observed variables as intervention targets in the three networks, respectively.
Intervened variables are assigned values drawn from a standard Gaussian distribution.
The target variable $T$ is selected from observed variables with relatively large neighborhoods.
Additional experiments on discrete data are reported in Section~D of the Supplementary Material.

\textbf{Implementation Details.}
All experiments are conducted on a machine equipped with 64 CPU cores and 64\,GB of RAM.
For Markov blanket discovery in \method{}, we use the Total Conditioning (TC) algorithm~\citep{pellet2008using} implemented in the \textit{rcd} package~\citep{mokhtarian2025recursive}, as described in~\cref{alg:mb_alg}.
For conditional independence testing, all methods use the Fisher Z-test~\citep{fisher1915frequency} with a significance level of $\alpha=0.01$.
To control the computational cost of local search, we limit the number of iterations for PCD-MMDPC, MMD-LCS, and \method{} to 20\% and 10\% of the total number of nodes in ANDES and LINK, respectively.
Each result is averaged over 50 simulations.
The best result for each metric is highlighted in bold, and ``--'' denotes a two-hour timeout.
Our source code is available at~\url{https://github.com/lxydpgid-alt/MILCS}.

\begin{table*}[h]
\centering
\captionsetup{font=small}
\caption{Performance under Varying Sample Sizes on ALARM.Net, ANDES.Net, and LINK.Net}
\label{tab:sample_size_alarm_andes_link}

\setlength{\tabcolsep}{3pt}
\resizebox{1\textwidth}{!}{
\begin{tabular}{clcccc|cccc|cccc}
\toprule
\multirow{2}{*}{\textbf{Sample size}}
& \multirow{2}{*}{\textbf{Algorithm}}
& \multicolumn{4}{c|}{\textbf{ALARM.Net}}
& \multicolumn{4}{c|}{\textbf{ANDES.Net}}
& \multicolumn{4}{c}{\textbf{LINK.Net}} \\
\cmidrule(lr){3-6}\cmidrule(lr){7-10}\cmidrule(lr){11-14}
&
& \textbf{Mark P$\uparrow$}
& \textbf{Mark R$\uparrow$}
& \textbf{Mark F1$\uparrow$}
& \textbf{CI tests$\downarrow$}
& \textbf{Mark P$\uparrow$}
& \textbf{Mark R$\uparrow$}
& \textbf{Mark F1$\uparrow$}
& \textbf{CI tests$\downarrow$}
& \textbf{Mark P$\uparrow$}
& \textbf{Mark R$\uparrow$}
& \textbf{Mark F1$\uparrow$}
& \textbf{CI tests$\downarrow$} \\
\midrule

\multirow{6}{*}{$1000$}
& HE-GENG
& 0.56 $\pm$ 0.29 & 0.70 $\pm$ 0.27 & 0.60 $\pm$ 0.26 & 5794.35
& 0.35 $\pm$ 0.36 & 0.43 $\pm$ 0.39 & 0.39 $\pm$ 0.36 & 203802.06
& -- & -- & -- & -- \\

& FCI-JCI
& 0.53 $\pm$ 0.29 & 0.64 $\pm$ 0.28 & 0.56 $\pm$ 0.27 & 6074.39
& 0.54 $\pm$ 0.42 & 0.57 $\pm$ 0.43 & 0.55 $\pm$ 0.42 & 385629.98
& -- & -- & -- & -- \\

& CDUIOV
& 0.38 $\pm$ 0.15 & 0.44 $\pm$ 0.15 & 0.40 $\pm$ 0.14 & 5040.13
& -- & -- & -- & --
& -- & -- & -- & -- \\

& PCD-MMDPC
& 0.58 $\pm$ 0.33 & 0.67 $\pm$ 0.33 & 0.61 $\pm$ 0.32 & 4832.89
& 0.23 $\pm$ 0.41 & 0.24 $\pm$ 0.42 & 0.23 $\pm$ 0.41 & 16491.76
& 0.44 $\pm$ 0.32 & 0.32 $\pm$ 0.29 & 0.35 $\pm$ 0.29 & 61622.87 \\

& MMD-LCS
& 0.56 $\pm$ 0.33 & 0.69 $\pm$ 0.33 & 0.60 $\pm$ 0.32 & 3224.42
& 0.30 $\pm$ 0.43 & 0.33 $\pm$ 0.46 & 0.31 $\pm$ 0.44 & \textbf{6303.22}
& 0.26 $\pm$ 0.26 & 0.21 $\pm$ 0.23 & 0.23 $\pm$ 0.23 & 22354.19 \\

\rowcolor{oursbg}
& MILCS (Ours)
& \textbf{0.67 $\pm$ 0.26} & \textbf{0.74 $\pm$ 0.22} & \textbf{0.69 $\pm$ 0.24} & \textbf{1749.82}
& \textbf{0.58 $\pm$ 0.35} & \textbf{0.61 $\pm$ 0.36} & \textbf{0.59 $\pm$ 0.35} & 8785.76
& \textbf{0.54 $\pm$ 0.18} & \textbf{0.59 $\pm$ 0.16} & \textbf{0.57 $\pm$ 0.16} & \textbf{21642.62} \\

\midrule

\multirow{6}{*}{$3000$}
& HE-GENG
& 0.57 $\pm$ 0.29 & 0.73 $\pm$ 0.26 & 0.62 $\pm$ 0.25 & 9133.50
& 0.45 $\pm$ 0.36 & 0.56 $\pm$ 0.40 & 0.50 $\pm$ 0.36 & 271209.48
& -- & -- & -- & -- \\

& FCI-JCI
& 0.55 $\pm$ 0.28 & 0.66 $\pm$ 0.26 & 0.58 $\pm$ 0.26 & 10285.31
& 0.55 $\pm$ 0.40 & 0.58 $\pm$ 0.41 & 0.56 $\pm$ 0.40 & 475302.84
& -- & -- & -- & -- \\

& CDUIOV
& 0.39 $\pm$ 0.15 & 0.46 $\pm$ 0.14 & 0.41 $\pm$ 0.14 & 5468.22
& -- & -- & -- & --
& -- & -- & -- & -- \\

& PCD-MMDPC
& 0.60 $\pm$ 0.33 & 0.69 $\pm$ 0.32 & 0.63 $\pm$ 0.31 & 6260.06
& 0.27 $\pm$ 0.43 & 0.28 $\pm$ 0.45 & 0.27 $\pm$ 0.44 & 17222.88
& 0.44 $\pm$ 0.36 & 0.31 $\pm$ 0.33 & 0.35 $\pm$ 0.33 & 66966.35 \\

& MMD-LCS
& 0.58 $\pm$ 0.33 & 0.71 $\pm$ 0.32 & 0.62 $\pm$ 0.31 & 3234.10
& 0.29 $\pm$ 0.42 & 0.33 $\pm$ 0.47 & 0.31 $\pm$ 0.44 & \textbf{7040.89}
& 0.26 $\pm$ 0.26 & 0.22 $\pm$ 0.22 & 0.22 $\pm$ 0.22 & \textbf{23261.81} \\

\rowcolor{oursbg}
& MILCS (Ours)
& \textbf{0.68 $\pm$ 0.25} & \textbf{0.75 $\pm$ 0.21} & \textbf{0.71 $\pm$ 0.23} & \textbf{3200.68}
& \textbf{0.58 $\pm$ 0.34} & \textbf{0.62 $\pm$ 0.35} & \textbf{0.60 $\pm$ 0.35} & 12268.80
& \textbf{0.55 $\pm$ 0.19} & \textbf{0.61 $\pm$ 0.19} & \textbf{0.58 $\pm$ 0.17} & 27187.81 \\

\midrule

\multirow{6}{*}{$5000$}
& HE-GENG
& 0.58 $\pm$ 0.28 & 0.75 $\pm$ 0.24 & 0.64 $\pm$ 0.24 & 10751.14
& 0.55 $\pm$ 0.33 & 0.61 $\pm$ 0.36 & 0.58 $\pm$ 0.33 & 312057.48
& -- & -- & -- & -- \\

& FCI-JCI
& 0.56 $\pm$ 0.27 & 0.69 $\pm$ 0.25 & 0.60 $\pm$ 0.25 & 12334.12
& 0.61 $\pm$ 0.39 & 0.65 $\pm$ 0.40 & 0.63 $\pm$ 0.39 & 528336.50
& -- & -- & -- & -- \\

& CDUIOV
& 0.40 $\pm$ 0.14 & 0.47 $\pm$ 0.14 & 0.42 $\pm$ 0.13 & 6618.06
& -- & -- & -- & --
& -- & -- & -- & -- \\

& PCD-MMDPC
& 0.61 $\pm$ 0.32 & 0.71 $\pm$ 0.31 & 0.65 $\pm$ 0.30 & 7029.94
& 0.27 $\pm$ 0.44 & 0.29 $\pm$ 0.46 & 0.28 $\pm$ 0.44 & 24847.28
& 0.35 $\pm$ 0.36 & 0.24 $\pm$ 0.32 & 0.28 $\pm$ 0.33 & 76305.81 \\

& MMD-LCS
& 0.59 $\pm$ 0.32 & 0.73 $\pm$ 0.31 & 0.63 $\pm$ 0.30 & \textbf{3707.42}
& 0.29 $\pm$ 0.42 & 0.33 $\pm$ 0.46 & 0.31 $\pm$ 0.43 & \textbf{12383.74}
& 0.26 $\pm$ 0.28 & 0.20 $\pm$ 0.23 & 0.21 $\pm$ 0.23 & \textbf{22237.58} \\

\rowcolor{oursbg}
& MILCS (Ours)
& \textbf{0.70 $\pm$ 0.24} & \textbf{0.78 $\pm$ 0.20} & \textbf{0.73 $\pm$ 0.22} & 4373.24
& \textbf{0.63 $\pm$ 0.36} & \textbf{0.67 $\pm$ 0.37} & \textbf{0.65 $\pm$ 0.36} & 18998.90
& \textbf{0.60 $\pm$ 0.19} & \textbf{0.63 $\pm$ 0.16} & \textbf{0.61 $\pm$ 0.19} & 28130.65 \\

\bottomrule
\end{tabular}
}

\par\vspace{1mm}
\noindent
\begin{minipage}{0.98\textwidth}
\footnotesize
Note: $\uparrow$ indicates that a higher value is better, while $\downarrow$ indicates that a lower value is better. The best result in each group is highlighted in bold.
\end{minipage}
\end{table*}

\begin{table*}[h]
\centering
\captionsetup{font=small}
\caption{Performance Comparison under Varying Numbers of Datasets on ALARM.Net, ANDES.Net, and LINK.Net}
\label{tab:num_datasets_alarm_andes_link}

\setlength{\tabcolsep}{3pt}
\resizebox{1\textwidth}{!}{
\begin{tabular}{clcccc|cccc|cccc}
\toprule
\multirow{2}{*}{\textbf{Number}}
& \multirow{2}{*}{\textbf{Algorithm}}
& \multicolumn{4}{c|}{\textbf{ALARM.Net}}
& \multicolumn{4}{c|}{\textbf{ANDES.Net}}
& \multicolumn{4}{c}{\textbf{LINK.Net}} \\
\cmidrule(lr){3-6}
\cmidrule(lr){7-10}
\cmidrule(lr){11-14}
&
& \textbf{Mark P$\uparrow$}
& \textbf{Mark R$\uparrow$}
& \textbf{Mark F1$\uparrow$}
& \textbf{CI tests$\downarrow$}
& \textbf{Mark P$\uparrow$}
& \textbf{Mark R$\uparrow$}
& \textbf{Mark F1$\uparrow$}
& \textbf{CI tests$\downarrow$}
& \textbf{Mark P$\uparrow$}
& \textbf{Mark R$\uparrow$}
& \textbf{Mark F1$\uparrow$}
& \textbf{CI tests$\downarrow$} \\
\midrule

\multirow{6}{*}{$m=2$}
& HE-GENG
& 0.63 $\pm$ 0.25
& 0.70 $\pm$ 0.22
& 0.66 $\pm$ 0.24
& 4024.14
& 0.58 $\pm$ 0.40
& 0.51 $\pm$ 0.35
& 0.52 $\pm$ 0.34
& 237631.91
& --
& --
& --
& -- \\

& FCI-JCI
& 0.45 $\pm$ 0.24
& 0.57 $\pm$ 0.25
& 0.49 $\pm$ 0.24
& 5282.32
& 0.69 $\pm$ 0.35
& 0.61 $\pm$ 0.32
& 0.65 $\pm$ 0.32
& 514849.68
& --
& --
& --
& -- \\

& CDUIOV
& 0.38 $\pm$ 0.19
& 0.43 $\pm$ 0.18
& 0.40 $\pm$ 0.18
& 3628.82
& --
& --
& --
& --
& --
& --
& --
& -- \\

& PCD-MMDPC
& 0.52 $\pm$ 0.40
& 0.60 $\pm$ 0.41
& 0.54 $\pm$ 0.40
& 3291.58
& 0.37 $\pm$ 0.37
& 0.30 $\pm$ 0.28
& 0.33 $\pm$ 0.29
& 9927.35
& 0.24 $\pm$ 0.26
& 0.14 $\pm$ 0.15
& 0.17 $\pm$ 0.17
& 46393.80 \\

& MMD-LCS
& 0.46 $\pm$ 0.39
& 0.56 $\pm$ 0.42
& 0.50 $\pm$ 0.39
& 1985.16
& 0.47 $\pm$ 0.46
& 0.32 $\pm$ 0.35
& 0.37 $\pm$ 0.38
& \textbf{6880.00}
& 0.31 $\pm$ 0.39
& 0.24 $\pm$ 0.31
& 0.25 $\pm$ 0.32
& \textbf{14713.23} \\

\rowcolor{oursbg} & MILCS (Ours)
& \textbf{0.64 $\pm$ 0.31}
& \textbf{0.74 $\pm$ 0.32}
& \textbf{0.69 $\pm$ 0.31}
& \textbf{1530.98}
& \textbf{0.74 $\pm$ 0.26}
& \textbf{0.63 $\pm$ 0.24}
& \textbf{0.67 $\pm$ 0.24}
& 9316.47
& \textbf{0.56 $\pm$ 0.23}
& \textbf{0.57 $\pm$ 0.23}
& \textbf{0.56 $\pm$ 0.23}
& 26478.25 \\

\midrule

\multirow{6}{*}{$m=4$}
& HE-GENG
& 0.64 $\pm$ 0.26
& 0.70 $\pm$ 0.23
& 0.67 $\pm$ 0.24
& 6089.20
& 0.50 $\pm$ 0.41
& 0.46 $\pm$ 0.38
& 0.47 $\pm$ 0.38
& 357593.91
& --
& --
& --
& -- \\

& FCI-JCI
& 0.57 $\pm$ 0.23
& 0.66 $\pm$ 0.22
& 0.60 $\pm$ 0.22
& 7533.48
& 0.64 $\pm$ 0.37
& 0.63 $\pm$ 0.37
& 0.62 $\pm$ 0.35
& 589010.59
& --
& --
& --
& -- \\

& CDUIOV
& 0.40 $\pm$ 0.18
& 0.46 $\pm$ 0.16
& 0.42 $\pm$ 0.17
& 7317.86
& --
& --
& --
& --
& --
& --
& --
& -- \\

& PCD-MMDPC
& 0.63 $\pm$ 0.35
& 0.71 $\pm$ 0.35
& 0.65 $\pm$ 0.34
& 6439.90
& 0.36 $\pm$ 0.29
& 0.39 $\pm$ 0.20
& 0.37 $\pm$ 0.23
& 14108.32
& 0.20 $\pm$ 0.21
& 0.12 $\pm$ 0.12
& 0.15 $\pm$ 0.15
& 68089.65 \\

& MMD-LCS
& 0.56 $\pm$ 0.35
& 0.70 $\pm$ 0.37
& 0.60 $\pm$ 0.35
& 3418.10
& 0.48 $\pm$ 0.47
& 0.31 $\pm$ 0.32
& 0.37 $\pm$ 0.37
& \textbf{10219.59}
& 0.44 $\pm$ 0.27
& 0.49 $\pm$ 0.20
& 0.46 $\pm$ 0.19
& \textbf{16185.97} \\

\rowcolor{oursbg} & MILCS (Ours)
& \textbf{0.65 $\pm$ 0.34}
& \textbf{0.76 $\pm$ 0.32}
& \textbf{0.70 $\pm$ 0.33}
& \textbf{2741.66}
& \textbf{0.76 $\pm$ 0.27}
& \textbf{0.64 $\pm$ 0.26}
& \textbf{0.68 $\pm$ 0.26}
& 16620.50
& \textbf{0.57 $\pm$ 0.23}
& \textbf{0.58 $\pm$ 0.22}
& \textbf{0.58 $\pm$ 0.23}
& 42526.25 \\

\midrule

\multirow{6}{*}{$m=6$}
& HE-GENG
& 0.64 $\pm$ 0.24
& 0.70 $\pm$ 0.22
& 0.67 $\pm$ 0.23
& 10085.44
& 0.49 $\pm$ 0.41
& 0.48 $\pm$ 0.39
& 0.47 $\pm$ 0.39
& 420214.08
& --
& --
& --
& -- \\

& FCI-JCI
& 0.46 $\pm$ 0.23
& 0.61 $\pm$ 0.24
& 0.51 $\pm$ 0.23
& 9308.48
& 0.66 $\pm$ 0.37
& 0.64 $\pm$ 0.37
& 0.63 $\pm$ 0.35
& 638110.58
& --
& --
& --
& -- \\

& CDUIOV
& 0.41 $\pm$ 0.18
& 0.44 $\pm$ 0.18
& 0.42 $\pm$ 0.18
& 10947.56
& --
& --
& --
& --
& --
& --
& --
& -- \\

& PCD-MMDPC
& 0.50 $\pm$ 0.39
& 0.58 $\pm$ 0.42
& 0.52 $\pm$ 0.39
& 8156.82
& 0.43 $\pm$ 0.28
& 0.44 $\pm$ 0.20
& 0.43 $\pm$ 0.22
& 19383.74
& 0.27 $\pm$ 0.23
& 0.19 $\pm$ 0.13
& 0.22 $\pm$ 0.16
& 81899.65 \\

& MMD-LCS
& 0.39 $\pm$ 0.33
& 0.49 $\pm$ 0.39
& 0.42 $\pm$ 0.34
& 3898.80
& 0.37 $\pm$ 0.46
& 0.23 $\pm$ 0.31
& 0.28 $\pm$ 0.35
& \textbf{15341.85}
& 0.44 $\pm$ 0.31
& 0.48 $\pm$ 0.21
& 0.46 $\pm$ 0.23
& \textbf{24840.01} \\

\rowcolor{oursbg} & MILCS (Ours)
& \textbf{0.67 $\pm$ 0.34}
& \textbf{0.77 $\pm$ 0.27}
& \textbf{0.72 $\pm$ 0.30}
& \textbf{3865.38}
& \textbf{0.77 $\pm$ 0.29}
& \textbf{0.66 $\pm$ 0.29}
& \textbf{0.70 $\pm$ 0.28}
& 20952.50
& \textbf{0.59 $\pm$ 0.21}
& \textbf{0.59 $\pm$ 0.21}
& \textbf{0.59 $\pm$ 0.21}
& 62593.66 \\

\bottomrule
\end{tabular}
}

\par\vspace{1mm}
\noindent
\begin{minipage}{0.98\textwidth}
\footnotesize
Note: $\uparrow$ indicates that a higher value is better, while $\downarrow$ indicates that a lower value is better.
The best result in each group is highlighted in bold.
\end{minipage}
\end{table*}

\begin{table*}[t]
\centering
\caption{Performance Comparison under varying latent-variable ratios on ALARM.Net, ANDES.Net, and LINK.Net}
\label{tab:rho_results}
\setlength{\tabcolsep}{3pt}
\resizebox{\textwidth}{!}{%
\begin{tabular}{clcccc|cccc|cccc}
\toprule
\multirow{2}{*}{$\rho_L$}
& \multirow{2}{*}{\textbf{Algorithm}}
& \multicolumn{4}{c|}{\textbf{ALARM.Net}}
& \multicolumn{4}{c|}{\textbf{ANDES.Net}}
& \multicolumn{4}{c}{\textbf{LINK.Net}} \\
\cmidrule(lr){3-6}
\cmidrule(lr){7-10}
\cmidrule(lr){11-14}
&
& \textbf{Mark P$\uparrow$}
& \textbf{Mark R$\uparrow$}
& \textbf{Mark F1$\uparrow$}
& \textbf{CI tests$\downarrow$}
& \textbf{Mark P$\uparrow$}
& \textbf{Mark R$\uparrow$}
& \textbf{Mark F1$\uparrow$}
& \textbf{CI tests$\downarrow$}
& \textbf{Mark P$\uparrow$}
& \textbf{Mark R$\uparrow$}
& \textbf{Mark F1$\uparrow$}
& \textbf{CI tests$\downarrow$} \\
\midrule

\multirow{6}{*}{0.05}
& HE-GENG
& 0.71 $\pm$ 0.31
& 0.70 $\pm$ 0.22
& 0.70 $\pm$ 0.20
& 7224.38
& 0.50 $\pm$ 0.40
& 0.46 $\pm$ 0.36
& 0.47 $\pm$ 0.36
& 514018.07
& -- & -- & -- & -- \\

& FCI-JCI
& 0.49 $\pm$ 0.28
& 0.50 $\pm$ 0.25
& 0.49 $\pm$ 0.26
& 8767.22
& 0.61 $\pm$ 0.36
& 0.52 $\pm$ 0.35
& 0.55 $\pm$ 0.34
& 547983.71
& -- & -- & -- & -- \\

& CDUIOV
& 0.41 $\pm$ 0.22
& 0.43 $\pm$ 0.23
& 0.42 $\pm$ 0.22
& 6822.86
& -- & -- & -- & --
& -- & -- & -- & -- \\

& PCD-MMDPC
& 0.33 $\pm$ 0.22
& 0.33 $\pm$ 0.23
& 0.33 $\pm$ 0.22
& 3399.58
& 0.33 $\pm$ 0.27
& 0.33 $\pm$ 0.15
& 0.33 $\pm$ 0.18
& 15521.88
& 0.32 $\pm$ 0.24
& 0.28 $\pm$ 0.19
& 0.29 $\pm$ 0.20
& 63472.50 \\

& MMD-LCS
& 0.46 $\pm$ 0.40
& 0.57 $\pm$ 0.44
& 0.49 $\pm$ 0.40
& 3180.82
& 0.49 $\pm$ 0.43
& 0.39 $\pm$ 0.30
& 0.45 $\pm$ 0.34
& \textbf{6462.00}
& 0.24 $\pm$ 0.26
& 0.21 $\pm$ 0.22
& 0.22 $\pm$ 0.23
& 35867.05 \\

\rowcolor{oursbg} & MILCS (Ours)
& \textbf{0.76 $\pm$ 0.19}
& \textbf{0.78 $\pm$ 0.29}
& \textbf{0.77 $\pm$ 0.30}
& \textbf{2426.02}
& \textbf{0.70 $\pm$ 0.29}
& \textbf{0.62 $\pm$ 0.27}
& \textbf{0.66 $\pm$ 0.27}
& 12331.70
& \textbf{0.58 $\pm$ 0.18}
& \textbf{0.46 $\pm$ 0.20}
& \textbf{0.50 $\pm$ 0.19}
& \textbf{31387.33} \\

\midrule

\multirow{6}{*}{0.10}
& HE-GENG
& 0.69 $\pm$ 0.32
& 0.69 $\pm$ 0.21
& 0.69 $\pm$ 0.30
& 6535.58
& 0.48 $\pm$ 0.42
& 0.41 $\pm$ 0.35
& 0.43 $\pm$ 0.37
& 482683.56
& -- & -- & -- & -- \\

& FCI-JCI
& 0.48 $\pm$ 0.23
& 0.50 $\pm$ 0.22
& 0.49 $\pm$ 0.22
& 9638.73
& 0.69 $\pm$ 0.33
& 0.58 $\pm$ 0.33
& 0.63 $\pm$ 0.31
& 516267.34
& -- & -- & -- & -- \\

& CDUIOV
& 0.41 $\pm$ 0.25
& 0.43 $\pm$ 0.25
& 0.42 $\pm$ 0.25
& 5866.66
& -- & -- & -- & --
& -- & -- & -- & -- \\

& PCD-MMDPC
& 0.30 $\pm$ 0.17
& 0.30 $\pm$ 0.21
& 0.30 $\pm$ 0.18
& 3036.24
& 0.27 $\pm$ 0.22
& 0.20 $\pm$ 0.15
& 0.22 $\pm$ 0.17
& 11856.21
& 0.27 $\pm$ 0.16
& 0.24 $\pm$ 0.09
& 0.25 $\pm$ 0.10
& 55484.20 \\

& MMD-LCS
& 0.44 $\pm$ 0.43
& 0.50 $\pm$ 0.46
& 0.46 $\pm$ 0.43
& 3013.30
& 0.42 $\pm$ 0.44
& 0.32 $\pm$ 0.36
& 0.34 $\pm$ 0.37
& \textbf{7601.66}
& 0.23 $\pm$ 0.22
& 0.19 $\pm$ 0.14
& 0.20 $\pm$ 0.15
& \textbf{22352.14} \\

\rowcolor{oursbg} & MILCS (Ours)
& \textbf{0.76 $\pm$ 0.14}
& \textbf{0.76 $\pm$ 0.30}
& \textbf{0.76 $\pm$ 0.19}
& \textbf{2457.36}
& \textbf{0.70 $\pm$ 0.28}
& \textbf{0.59 $\pm$ 0.29}
& \textbf{0.65 $\pm$ 0.27}
& 10566.25
& \textbf{0.57 $\pm$ 0.21}
& \textbf{0.44 $\pm$ 0.21}
& \textbf{0.48 $\pm$ 0.21}
& 33923.73 \\

\midrule

\multirow{6}{*}{0.15}
& HE-GENG
& 0.70 $\pm$ 0.30
& 0.67 $\pm$ 0.20
& 0.68 $\pm$ 0.17
& 5985.86
& 0.31 $\pm$ 0.32
& 0.35 $\pm$ 0.34
& 0.32 $\pm$ 0.32
& 626404.48
& -- & -- & -- & -- \\

& FCI-JCI
& 0.45 $\pm$ 0.22
& 0.48 $\pm$ 0.22
& 0.46 $\pm$ 0.22
& 9003.53
& 0.64 $\pm$ 0.38
& 0.51 $\pm$ 0.37
& 0.54 $\pm$ 0.35
& 506238.81
& -- & -- & -- & -- \\

& CDUIOV
& 0.46 $\pm$ 0.25
& 0.46 $\pm$ 0.25
& 0.46 $\pm$ 0.25
& 5191.82
& -- & -- & -- & --
& -- & -- & -- & -- \\

& PCD-MMDPC
& 0.30 $\pm$ 0.21
& 0.31 $\pm$ 0.22
& 0.30 $\pm$ 0.21
& 3059.38
& 0.27 $\pm$ 0.22
& 0.20 $\pm$ 0.14
& 0.22 $\pm$ 0.16
& 14986.02
& 0.26 $\pm$ 0.15
& 0.22 $\pm$ 0.07
& 0.23 $\pm$ 0.09
& 52079.88 \\

& MMD-LCS
& 0.46 $\pm$ 0.42
& 0.55 $\pm$ 0.46
& 0.49 $\pm$ 0.42
& 2675.96
& 0.40 $\pm$ 0.43
& 0.25 $\pm$ 0.30
& 0.30 $\pm$ 0.34
& \textbf{7097.00}
& 0.20 $\pm$ 0.19
& 0.15 $\pm$ 0.09
& 0.16 $\pm$ 0.11
& \textbf{23779.22} \\

\rowcolor{oursbg} & MILCS (Ours)
& \textbf{0.75 $\pm$ 0.15}
& \textbf{0.77 $\pm$ 0.28}
& \textbf{0.76 $\pm$ 0.28}
& \textbf{2194.32}
& \textbf{0.69 $\pm$ 0.30}
& \textbf{0.55 $\pm$ 0.30}
& \textbf{0.61 $\pm$ 0.28}
& 11969.95
& \textbf{0.57 $\pm$ 0.18}
& \textbf{0.43 $\pm$ 0.18}
& \textbf{0.48 $\pm$ 0.18}
& 30585.50 \\

\midrule

\multirow{6}{*}{0.20}
& HE-GENG
& 0.67 $\pm$ 0.33
& 0.69 $\pm$ 0.18
& 0.68 $\pm$ 0.32
& 5579.94
& 0.36 $\pm$ 0.39
& 0.40 $\pm$ 0.42
& 0.37 $\pm$ 0.39
& 520356.52
& -- & -- & -- & -- \\

& FCI-JCI
& 0.48 $\pm$ 0.24
& 0.49 $\pm$ 0.23
& 0.48 $\pm$ 0.23
& 9115.50
& 0.56 $\pm$ 0.45
& 0.49 $\pm$ 0.45
& 0.52 $\pm$ 0.43
& 406636.36
& -- & -- & -- & -- \\

& CDUIOV
& 0.42 $\pm$ 0.27
& 0.43 $\pm$ 0.27
& 0.42 $\pm$ 0.27
& 4784.66
& -- & -- & -- & --
& -- & -- & -- & -- \\

& PCD-MMDPC
& 0.32 $\pm$ 0.18
& 0.33 $\pm$ 0.20
& 0.32 $\pm$ 0.19
& 2981.04
& 0.29 $\pm$ 0.27
& 0.14 $\pm$ 0.14
& 0.18 $\pm$ 0.17
& 12716.32
& 0.22 $\pm$ 0.09
& 0.21 $\pm$ 0.03
& 0.21 $\pm$ 0.04
& 49851.11 \\

& MMD-LCS
& 0.47 $\pm$ 0.39
& 0.54 $\pm$ 0.42
& 0.49 $\pm$ 0.40
& 2998.72
& 0.35 $\pm$ 0.45
& 0.21 $\pm$ 0.28
& 0.25 $\pm$ 0.33
& \textbf{7717.02}
& 0.18 $\pm$ 0.22
& 0.14 $\pm$ 0.08
& 0.15 $\pm$ 0.09
& \textbf{21901.77} \\

\rowcolor{oursbg} & MILCS (Ours)
& \textbf{0.75 $\pm$ 0.17}
& \textbf{0.76 $\pm$ 0.33}
& \textbf{0.75 $\pm$ 0.19}
& \textbf{2319.38}
& \textbf{0.68 $\pm$ 0.37}
& \textbf{0.53 $\pm$ 0.33}
& \textbf{0.60 $\pm$ 0.33}
& 9286.66
& \textbf{0.53 $\pm$ 0.18}
& \textbf{0.40 $\pm$ 0.17}
& \textbf{0.44 $\pm$ 0.17}
& 29473.42 \\

\bottomrule
\end{tabular}%
}

\vspace{2pt}
\begin{minipage}{\textwidth}
\footnotesize
Note: $\uparrow$ indicates that a higher value is better, while $\downarrow$ indicates that a lower value is better.
The best result in each group is highlighted in bold.
\end{minipage}
\end{table*}

\begin{table*}[!t]
\centering
\caption{Performance Comparison under different intervention and latent-variable settings on ALARM.Net, ANDES.Net, and LINK.Net}
\label{tab:combined_results}
\setlength{\tabcolsep}{3pt}

\resizebox{\textwidth}{!}{%
\begin{tabular}{cclcccc|cccc|cccc}
\toprule
\multirow{2}{*}{\makecell{\textbf{Target}\\\textbf{Intervention}}}
& \multirow{2}{*}{\makecell{\textbf{Latent}\\\textbf{Variables}}}
& \multirow{2}{*}{\textbf{Algorithm}}
& \multicolumn{4}{c|}{\textbf{ALARM.Net}}
& \multicolumn{4}{c|}{\textbf{ANDES.Net}}
& \multicolumn{4}{c}{\textbf{LINK.Net}} \\
\cmidrule(lr){4-7}
\cmidrule(lr){8-11}
\cmidrule(lr){12-15}
&
&
& \textbf{Mark P$\uparrow$}
& \textbf{Mark R$\uparrow$}
& \textbf{Mark F1$\uparrow$}
& \textbf{CI tests$\downarrow$}
& \textbf{Mark P$\uparrow$}
& \textbf{Mark R$\uparrow$}
& \textbf{Mark F1$\uparrow$}
& \textbf{CI tests$\downarrow$}
& \textbf{Mark P$\uparrow$}
& \textbf{Mark R$\uparrow$}
& \textbf{Mark F1$\uparrow$}
& \textbf{CI tests$\downarrow$} \\
\midrule

\multirow{6}{*}{No}
& \multirow{6}{*}{No}
& HE-GENG
& 0.72 $\pm$ 0.16
& 0.77 $\pm$ 0.14
& 0.74 $\pm$ 0.15
& 29847.20
& 0.67 $\pm$ 0.38
& 0.66 $\pm$ 0.38
& 0.66 $\pm$ 0.37
& 401535.27
& -- & -- & -- & -- \\

&& FCI-JCI
& 0.73 $\pm$ 0.21
& 0.78 $\pm$ 0.18
& 0.75 $\pm$ 0.18
& 18849.70
& 0.68 $\pm$ 0.33
& 0.63 $\pm$ 0.26
& 0.64 $\pm$ 0.27
& 517944.75
& -- & -- & -- & -- \\

&& CDUIOV
& 0.42 $\pm$ 0.12
& 0.46 $\pm$ 0.10
& 0.43 $\pm$ 0.11
& 36431.38
& -- & -- & -- & --
& -- & -- & -- & -- \\

&& PCD-MMDPC
& 0.20 $\pm$ 0.21
& 0.22 $\pm$ 0.21
& 0.21 $\pm$ 0.21
& 6909.91
& 0.55 $\pm$ 0.20
& 0.50 $\pm$ 0.14
& 0.52 $\pm$ 0.15
& 10145.85
& 0.52 $\pm$ 0.28
& 0.44 $\pm$ 0.25
& 0.46 $\pm$ 0.24
& 52536.94 \\

&& MMD-LCS
& \textbf{0.77 $\pm$ 0.26}
& \textbf{0.85 $\pm$ 0.23}
& \textbf{0.80 $\pm$ 0.24}
& \textbf{4750.34}
& \textbf{0.75 $\pm$ 0.47}
& \textbf{0.68 $\pm$ 0.34}
& \textbf{0.72 $\pm$ 0.38}
& \textbf{6976.94}
& \textbf{0.62 $\pm$ 0.27}
& \textbf{0.54 $\pm$ 0.25}
& \textbf{0.57 $\pm$ 0.24}
& \textbf{15345.85} \\

\rowcolor{oursbg} & & MILCS (Ours)
& 0.75 $\pm$ 0.28
& 0.84 $\pm$ 0.25
& 0.79 $\pm$ 0.26
& 9693.18
& 0.65 $\pm$ 0.30
& 0.67 $\pm$ 0.29
& 0.66 $\pm$ 0.29
& 10208.38
& 0.59 $\pm$ 0.23
& 0.47 $\pm$ 0.20
& 0.51 $\pm$ 0.21
& 36537.29 \\

\midrule

\multirow{6}{*}{No}
& \multirow{6}{*}{Yes}
& HE-GENG
& 0.65 $\pm$ 0.23
& 0.69 $\pm$ 0.21
& 0.66 $\pm$ 0.22
& 30681.93
& 0.54 $\pm$ 0.34
& 0.47 $\pm$ 0.39
& 0.50 $\pm$ 0.34
& 392123.47
& -- & -- & -- & -- \\

&& FCI-JCI
& 0.70 $\pm$ 0.31
& 0.71 $\pm$ 0.31
& 0.70 $\pm$ 0.31
& 17776.70
& 0.57 $\pm$ 0.31
& 0.55 $\pm$ 0.27
& 0.55 $\pm$ 0.26
& 503891.24
& -- & -- & -- & -- \\

&& CDUIOV
& 0.46 $\pm$ 0.17
& 0.49 $\pm$ 0.17
& 0.47 $\pm$ 0.17
& 36756.51
& -- & -- & -- & --
& -- & -- & -- & -- \\

&& PCD-MMDPC
& 0.23 $\pm$ 0.21
& 0.24 $\pm$ 0.21
& 0.24 $\pm$ 0.21
& 7567.04
& 0.26 $\pm$ 0.20
& 0.20 $\pm$ 0.13
& 0.22 $\pm$ 0.14
& 13023.01
& 0.36 $\pm$ 0.27
& 0.33 $\pm$ 0.25
& 0.34 $\pm$ 0.24
& 63094.06 \\

&& MMD-LCS
& 0.71 $\pm$ 0.29
& 0.65 $\pm$ 0.28
& 0.69 $\pm$ 0.28
& \textbf{5678.56}
& 0.40 $\pm$ 0.47
& 0.26 $\pm$ 0.33
& 0.31 $\pm$ 0.37
& \textbf{7766.94}
& 0.22 $\pm$ 0.27
& 0.14 $\pm$ 0.23
& 0.16 $\pm$ 0.22
& \textbf{15505.62} \\

\rowcolor{oursbg} & & MILCS (Ours)
& \textbf{0.78 $\pm$ 0.15}
& \textbf{0.72 $\pm$ 0.24}
& \textbf{0.75 $\pm$ 0.21}
& 10074.44
& \textbf{0.66 $\pm$ 0.32}
& \textbf{0.65 $\pm$ 0.30}
& \textbf{0.65 $\pm$ 0.30}
& 12311.94
& \textbf{0.55 $\pm$ 0.20}
& \textbf{0.43 $\pm$ 0.17}
& \textbf{0.47 $\pm$ 0.18}
& 30779.24 \\

\midrule

\multirow{6}{*}{Yes}
& \multirow{6}{*}{No}
& HE-GENG
& 0.70 $\pm$ 0.16
& 0.72 $\pm$ 0.14
& 0.71 $\pm$ 0.15
& 27366.22
& 0.61 $\pm$ 0.31
& 0.56 $\pm$ 0.38
& 0.58 $\pm$ 0.31
& 663720.05
& -- & -- & -- & -- \\

&& FCI-JCI
& 0.69 $\pm$ 0.28
& 0.60 $\pm$ 0.18
& 0.64 $\pm$ 0.23
& 18979.13
& 0.59 $\pm$ 0.25
& 0.57 $\pm$ 0.22
& 0.57 $\pm$ 0.22
& 578321.58
& -- & -- & -- & -- \\

&& CDUIOV
& 0.48 $\pm$ 0.18
& 0.50 $\pm$ 0.17
& 0.49 $\pm$ 0.17
& 31623.24
& -- & -- & -- & --
& -- & -- & -- & -- \\

&& PCD-MMDPC
& 0.22 $\pm$ 0.24
& 0.23 $\pm$ 0.24
& 0.22 $\pm$ 0.24
& 6366.78
& 0.20 $\pm$ 0.32
& 0.10 $\pm$ 0.15
& 0.12 $\pm$ 0.18
& 9696.76
& 0.32 $\pm$ 0.33
& 0.31 $\pm$ 0.20
& 0.31 $\pm$ 0.23
& 56773.03 \\

&& MMD-LCS
& 0.16 $\pm$ 0.19
& 0.22 $\pm$ 0.26
& 0.17 $\pm$ 0.20
& \textbf{2183.56}
& 0.27 $\pm$ 0.20
& 0.24 $\pm$ 0.09
& 0.25 $\pm$ 0.11
& \textbf{6558.59}
& 0.16 $\pm$ 0.29
& 0.12 $\pm$ 0.21
& 0.13 $\pm$ 0.22
& \textbf{15143.53} \\

\rowcolor{oursbg} & & MILCS (Ours)
& \textbf{0.75 $\pm$ 0.11}
& \textbf{0.74 $\pm$ 0.15}
& \textbf{0.74 $\pm$ 0.12}
& 6776.06
& \textbf{0.64 $\pm$ 0.31}
& \textbf{0.61 $\pm$ 0.30}
& \textbf{0.62 $\pm$ 0.30}
& 8614.74
& \textbf{0.54 $\pm$ 0.19}
& \textbf{0.45 $\pm$ 0.20}
& \textbf{0.48 $\pm$ 0.20}
& 33953.03 \\

\midrule

\multirow{6}{*}{Yes}
& \multirow{6}{*}{Yes}
& HE-GENG
& 0.59 $\pm$ 0.23
& 0.54 $\pm$ 0.21
& 0.56 $\pm$ 0.22
& 27713.33
& 0.39 $\pm$ 0.28
& 0.36 $\pm$ 0.40
& 0.37 $\pm$ 0.31
& 533483.78
& -- & -- & -- & -- \\

&& FCI-JCI
& 0.55 $\pm$ 0.28
& 0.72 $\pm$ 0.28
& 0.61 $\pm$ 0.27
& 18281.20
& 0.54 $\pm$ 0.21
& 0.55 $\pm$ 0.22
& 0.54 $\pm$ 0.20
& 551357.31
& -- & -- & -- & -- \\

&& CDUIOV
& 0.54 $\pm$ 0.18
& 0.55 $\pm$ 0.18
& 0.55 $\pm$ 0.18
& 30990.40
& -- & -- & -- & --
& -- & -- & -- & -- \\

&& PCD-MMDPC
& 0.21 $\pm$ 0.22
& 0.23 $\pm$ 0.24
& 0.22 $\pm$ 0.22
& 6545.13
& 0.16 $\pm$ 0.26
& 0.08 $\pm$ 0.15
& 0.10 $\pm$ 0.17
& 7640.82
& 0.21 $\pm$ 0.33
& 0.11 $\pm$ 0.20
& 0.14 $\pm$ 0.23
& 55668.26 \\

&& MMD-LCS
& 0.20 $\pm$ 0.21
& 0.24 $\pm$ 0.25
& 0.21 $\pm$ 0.22
& \textbf{2318.16}
& 0.18 $\pm$ 0.21
& 0.15 $\pm$ 0.12
& 0.16 $\pm$ 0.14
& \textbf{6999.53}
& 0.09 $\pm$ 0.25
& 0.06 $\pm$ 0.19
& 0.06 $\pm$ 0.20
& \textbf{13467.97} \\

\rowcolor{oursbg} & & MILCS (Ours)
& \textbf{0.75 $\pm$ 0.22}
& \textbf{0.84 $\pm$ 0.21}
& \textbf{0.79 $\pm$ 0.20}
& 8842.02
& \textbf{0.63 $\pm$ 0.30}
& \textbf{0.58 $\pm$ 0.27}
& \textbf{0.60 $\pm$ 0.27}
& 9175.71
& \textbf{0.57 $\pm$ 0.23}
& \textbf{0.47 $\pm$ 0.19}
& \textbf{0.51 $\pm$ 0.20}
& 37105.76 \\

\bottomrule
\end{tabular}%
}

\vspace{1mm}
\begin{minipage}{\textwidth}
\footnotesize
Note: $\uparrow$ indicates that a higher value is better, while $\downarrow$ indicates that a lower value is better.
The best result in each setting is highlighted in bold.
\end{minipage}

\end{table*}

\subsection{Effect of Sample Size}
\label{sec:varying-sample-size}

We first examine the effect of sample size on structural accuracy and computational cost.
Specifically, we vary the sample size over $n\in\{1000,3000,5000\}$ while fixing the number of datasets at $m=3$ and using a conservative intervention family.

\textbf{Results.}
As shown in~\cref{tab:sample_size_alarm_andes_link}, \method{} achieves the highest mean MarkP, MarkR, and MarkF1 across all three networks and sample sizes.
Its structural accuracy improves with increasing sample size.
From $n=1000$ to $n=5000$, MarkF1 increases from 0.69 to 0.73 on ALARM, from 0.59 to 0.65 on ANDES, and from 0.57 to 0.61 on LINK.
In terms of computational cost, \method{} requires fewer CI tests than the global methods that complete on ALARM and ANDES.
On LINK, all three global methods exceed the two-hour time limit, whereas \method{} completes all tested settings.

\subsection{Effect of the Number of Datasets}
\label{sec:varying-num-datasets}

We next examine the effect of increasing the number of interventional datasets.
Specifically, we vary $m$ over $\{2,4,6\}$ while fixing the sample size at $n=5000$ and using a conservative intervention family.

\textbf{Results.}
As shown in~\cref{tab:num_datasets_alarm_andes_link}, \method{} achieves the highest mean MarkP, MarkR, and MarkF1 across all three networks and dataset counts.
Its accuracy improves with increasing $m$, consistent with the additional information provided by more interventional datasets.
Although its CI test count also increases with $m$, it remains lower than that of the global methods on ALARM and ANDES.
On LINK, all three global methods exceed the two-hour time limit, whereas \method{} completes all tested settings.

\subsection{Effect of the Latent-Variable Ratio}
\label{sec:latent-ratio}

We next examine the effect of the latent-variable ratio by varying $\rho_L$ over $\{0.05,0.10,0.15,0.20\}$.
We fix the sample size at $n=5000$ and the number of datasets at $m=3$.
For each setting, latent variables are randomly selected from variables with at least two children, while all other experimental settings are kept fixed.

\textbf{Results.}
As shown in~\cref{tab:rho_results}, \method{} achieves the highest mean MarkP, MarkR, and MarkF1 across all tested latent-variable ratios and networks.
As $\rho_L$ increases, its recall generally declines, while its precision remains comparatively stable.
This decline may partly arise because marginalizing out more variables can limit the information available for identifying definite endpoint marks.
It also requires substantially fewer CI tests than the global methods that complete within the time limit, particularly on ANDES.

\begin{table*}[hpt!]
\centering
\caption{Performance under Varying Non-Conservative Intervention Degrees on ALARM.Net, ANDES.Net, and LINK.Net}
\label{tab:intersection_alarm_andes_link}

\setlength{\tabcolsep}{3pt}

\resizebox{\textwidth}{!}{%
\begin{tabular}{llcccc|cccc|cccc}
\toprule
\multirow{2}{*}{\textbf{Degree}}
& \multirow{2}{*}{\textbf{Algorithm}}
& \multicolumn{4}{c|}{\textbf{ALARM.Net}}
& \multicolumn{4}{c|}{\textbf{ANDES.Net}}
& \multicolumn{4}{c}{\textbf{LINK.Net}} \\
\cmidrule(lr){3-6}
\cmidrule(lr){7-10}
\cmidrule(lr){11-14}

&
& \textbf{Mark P$\uparrow$}
& \textbf{Mark R$\uparrow$}
& \textbf{Mark F1$\uparrow$}
& \textbf{CI tests$\downarrow$}
& \textbf{Mark P$\uparrow$}
& \textbf{Mark R$\uparrow$}
& \textbf{Mark F1$\uparrow$}
& \textbf{CI tests$\downarrow$}
& \textbf{Mark P$\uparrow$}
& \textbf{Mark R$\uparrow$}
& \textbf{Mark F1$\uparrow$}
& \textbf{CI tests$\downarrow$} \\
\midrule

\multirow{6}{*}{$|\bigcap_{i=1}^{m}\Iset_i|=1$}
& HE-GENG
& 0.52 $\pm$ 0.35
& 0.60 $\pm$ 0.36
& 0.55 $\pm$ 0.35
& 4935.52
& 0.38 $\pm$ 0.24
& 0.35 $\pm$ 0.38
& 0.36 $\pm$ 0.27
& 629513.34
& -- & -- & -- & -- \\

& FCI-JCI
& 0.47 $\pm$ 0.27
& 0.57 $\pm$ 0.26
& 0.51 $\pm$ 0.26
& 5942.66
& 0.46 $\pm$ 0.27
& 0.41 $\pm$ 0.27
& 0.43 $\pm$ 0.27
& 535588.55
& -- & -- & -- & -- \\

& CDUIOV
& 0.40 $\pm$ 0.19
& 0.45 $\pm$ 0.18
& 0.42 $\pm$ 0.18
& 4543.72
& -- & -- & -- & --
& -- & -- & -- & -- \\

& PCD-MMDPC
& 0.54 $\pm$ 0.37
& 0.64 $\pm$ 0.40
& 0.57 $\pm$ 0.37
& 3403.62
& 0.46 $\pm$ 0.41
& 0.47 $\pm$ 0.43
& 0.46 $\pm$ 0.41
& 18857.10
& 0.43 $\pm$ 0.37
& 0.41 $\pm$ 0.30
& 0.42 $\pm$ 0.31
& 69625.57 \\

& MMD-LCS
& 0.49 $\pm$ 0.29
& 0.56 $\pm$ 0.30
& 0.51 $\pm$ 0.29
& \textbf{1442.42}
& 0.36 $\pm$ 0.41
& 0.37 $\pm$ 0.43
& 0.36 $\pm$ 0.41
& \textbf{10346.90}
& 0.31 $\pm$ 0.29
& 0.29 $\pm$ 0.20
& 0.30 $\pm$ 0.22
& \textbf{19707.57} \\

\rowcolor{oursbg} & MILCS (Ours)
& \textbf{0.72 $\pm$ 0.30}
& \textbf{0.82 $\pm$ 0.25}
& \textbf{0.75 $\pm$ 0.27}
& 2083.38
& \textbf{0.64 $\pm$ 0.30}
& \textbf{0.57 $\pm$ 0.26}
& \textbf{0.60 $\pm$ 0.27}
& 12799.81
& \textbf{0.59 $\pm$ 0.27}
& \textbf{0.54 $\pm$ 0.25}
& \textbf{0.55 $\pm$ 0.25}
& 38095.67 \\

\midrule

\multirow{6}{*}{$|\bigcap_{i=1}^{m}\Iset_i|=2$}
& HE-GENG
& 0.52 $\pm$ 0.27
& 0.57 $\pm$ 0.26
& 0.54 $\pm$ 0.26
& 4940.54
& 0.38 $\pm$ 0.30
& 0.36 $\pm$ 0.40
& 0.36 $\pm$ 0.32
& 603915.90
& -- & -- & -- & -- \\

& FCI-JCI
& 0.49 $\pm$ 0.27
& 0.60 $\pm$ 0.27
& 0.52 $\pm$ 0.26
& 4739.94
& 0.49 $\pm$ 0.34
& 0.45 $\pm$ 0.28
& 0.46 $\pm$ 0.28
& 519316.27
& -- & -- & -- & -- \\

& CDUIOV
& 0.42 $\pm$ 0.18
& 0.47 $\pm$ 0.16
& 0.44 $\pm$ 0.17
& 4598.22
& -- & -- & -- & --
& -- & -- & -- & -- \\

& PCD-MMDPC
& 0.58 $\pm$ 0.41
& 0.65 $\pm$ 0.42
& 0.60 $\pm$ 0.41
& 3086.20
& 0.40 $\pm$ 0.31
& 0.37 $\pm$ 0.33
& 0.38 $\pm$ 0.31
& 17692.81
& 0.31 $\pm$ 0.37
& 0.20 $\pm$ 0.30
& 0.24 $\pm$ 0.32
& 84507.00 \\

& MMD-LCS
& 0.51 $\pm$ 0.39
& 0.57 $\pm$ 0.42
& 0.53 $\pm$ 0.40
& \textbf{1825.18}
& 0.33 $\pm$ 0.46
& 0.33 $\pm$ 0.45
& 0.32 $\pm$ 0.44
& \textbf{9347.10}
& 0.22 $\pm$ 0.30
& 0.15 $\pm$ 0.20
& 0.17 $\pm$ 0.23
& \textbf{12364.38} \\

\rowcolor{oursbg} & MILCS (Ours)
& \textbf{0.69 $\pm$ 0.32}
& \textbf{0.80 $\pm$ 0.30}
& \textbf{0.73 $\pm$ 0.31}
& 2092.28
& \textbf{0.62 $\pm$ 0.29}
& \textbf{0.55 $\pm$ 0.26}
& \textbf{0.58 $\pm$ 0.27}
& 10569.48
& \textbf{0.59 $\pm$ 0.25}
& \textbf{0.53 $\pm$ 0.24}
& \textbf{0.54 $\pm$ 0.24}
& 30537.71 \\

\midrule

\multirow{6}{*}{$|\bigcap_{i=1}^{m}\Iset_i|=3$}
& HE-GENG
& 0.63 $\pm$ 0.34
& 0.76 $\pm$ 0.35
& 0.67 $\pm$ 0.34
& 4770.24
& 0.21 $\pm$ 0.26
& 0.27 $\pm$ 0.37
& 0.22 $\pm$ 0.28
& 509989.91
& -- & -- & -- & -- \\

& FCI-JCI
& 0.55 $\pm$ 0.26
& 0.62 $\pm$ 0.25
& 0.58 $\pm$ 0.25
& 3439.78
& 0.43 $\pm$ 0.35
& 0.39 $\pm$ 0.31
& 0.40 $\pm$ 0.32
& 527022.38
& -- & -- & -- & -- \\

& CDUIOV
& 0.42 $\pm$ 0.19
& 0.47 $\pm$ 0.18
& 0.43 $\pm$ 0.18
& 4451.32
& -- & -- & -- & --
& -- & -- & -- & -- \\

& PCD-MMDPC
& 0.48 $\pm$ 0.30
& 0.55 $\pm$ 0.30
& 0.51 $\pm$ 0.29
& 3467.62
& 0.26 $\pm$ 0.41
& 0.29 $\pm$ 0.44
& 0.27 $\pm$ 0.41
& 15582.67
& 0.33 $\pm$ 0.33
& 0.24 $\pm$ 0.30
& 0.27 $\pm$ 0.30
& 78398.86 \\

& MMD-LCS
& 0.62 $\pm$ 0.40
& 0.70 $\pm$ 0.42
& 0.64 $\pm$ 0.40
& \textbf{1994.84}
& 0.24 $\pm$ 0.37
& 0.29 $\pm$ 0.44
& 0.25 $\pm$ 0.39
& \textbf{9554.43}
& 0.26 $\pm$ 0.31
& 0.22 $\pm$ 0.24
& 0.23 $\pm$ 0.26
& \textbf{11349.76} \\

\rowcolor{oursbg} & MILCS (Ours)
& \textbf{0.68 $\pm$ 0.31}
& \textbf{0.77 $\pm$ 0.31}
& \textbf{0.72 $\pm$ 0.30}
& 2201.32
& \textbf{0.62 $\pm$ 0.27}
& \textbf{0.54 $\pm$ 0.24}
& \textbf{0.56 $\pm$ 0.25}
& 9849.48
& \textbf{0.57 $\pm$ 0.28}
& \textbf{0.54 $\pm$ 0.25}
& \textbf{0.55 $\pm$ 0.25}
& 28807.90 \\

\midrule

\multirow{6}{*}{$|\bigcap_{i=1}^{m}\Iset_i|=4$}
& HE-GENG
& 0.57 $\pm$ 0.40
& 0.63 $\pm$ 0.41
& 0.59 $\pm$ 0.40
& 4724.70
& 0.21 $\pm$ 0.26
& 0.27 $\pm$ 0.37
& 0.23 $\pm$ 0.28
& 517555.25
& -- & -- & -- & -- \\

& FCI-JCI
& 0.54 $\pm$ 0.32
& 0.60 $\pm$ 0.31
& 0.56 $\pm$ 0.31
& 2913.42
& 0.42 $\pm$ 0.33
& 0.38 $\pm$ 0.31
& 0.39 $\pm$ 0.30
& 501595.21
& -- & -- & -- & -- \\

& CDUIOV
& 0.36 $\pm$ 0.22
& 0.38 $\pm$ 0.22
& 0.36 $\pm$ 0.22
& 4482.68
& -- & -- & -- & --
& -- & -- & -- & -- \\

& PCD-MMDPC
& 0.53 $\pm$ 0.43
& 0.59 $\pm$ 0.45
& 0.56 $\pm$ 0.43
& 3553.54
& 0.27 $\pm$ 0.40
& 0.28 $\pm$ 0.43
& 0.27 $\pm$ 0.41
& 14689.90
& 0.33 $\pm$ 0.37
& 0.23 $\pm$ 0.31
& 0.26 $\pm$ 0.32
& 69910.67 \\

& MMD-LCS
& 0.45 $\pm$ 0.31
& 0.49 $\pm$ 0.31
& 0.46 $\pm$ 0.31
& \textbf{2220.46}
& 0.26 $\pm$ 0.41
& 0.27 $\pm$ 0.43
& 0.26 $\pm$ 0.41
& \textbf{9508.19}
& 0.26 $\pm$ 0.32
& 0.19 $\pm$ 0.24
& 0.21 $\pm$ 0.26
& \textbf{12280.48} \\

\rowcolor{oursbg} & MILCS (Ours)
& \textbf{0.66 $\pm$ 0.33}
& \textbf{0.75 $\pm$ 0.38}
& \textbf{0.70 $\pm$ 0.34}
& 2248.64
& \textbf{0.61 $\pm$ 0.29}
& \textbf{0.50 $\pm$ 0.26}
& \textbf{0.54 $\pm$ 0.26}
& 9777.14
& \textbf{0.56 $\pm$ 0.27}
& \textbf{0.48 $\pm$ 0.24}
& \textbf{0.50 $\pm$ 0.25}
& 29790.52 \\

\bottomrule
\end{tabular}%
}

\vspace{1mm}

\begin{minipage}{0.98\textwidth}
\footnotesize
Note: $\uparrow$ indicates that a higher value is better, while $\downarrow$ indicates that a lower value is better.
The best result in each group is highlighted in bold.
\end{minipage}

\end{table*}

\subsection{Ablation Study on Target Interventions and Latent Variables}
\label{sec:ablation}

We further examine the effects of target interventions and latent variables under four combinations of these two factors, with the sample size fixed at $n=5000$ and the number of datasets at $m=3$.
In~\cref{tab:combined_results}, ``Target Intervention'' indicates whether $T$ is intervened upon in at least one dataset, while ``Latent Variables'' indicates whether latent variables are present.

\textbf{Results.}
As shown in~\cref{tab:combined_results}, \method{} achieves the highest mean MarkP, MarkR, and MarkF1 across all three networks in the three settings involving target interventions, latent variables, or both.
When the target is never intervened upon and no latent variables are present, \method{} yields lower mean scores than MMD-LCS.
This difference may partly reflect MMD-LCS's use of the additional assumption that the target is never intervened upon to orient edges, whereas \method{} does not rely on this prior restriction.

\subsection{Effect of Violating the Conservative Assumption}
\label{sec:non-conservative-interventions}

We finally examine how violations of~\cref{assumption:conservative} affect \method{}.
We fix the sample size at $n=5000$ and the number of datasets at $m=3$.
For ALARM, we set the number of intervention targets per dataset to four.
We vary the intersection size $|\bigcap_{i=1}^{m}\Iset_i|$ over $\{1,2,3,4\}$.
This quantity denotes the number of variables intervened upon in every dataset.

\textbf{Results.}
As shown in~\cref{tab:intersection_alarm_andes_link}, \method{} achieves the highest mean MarkP, MarkR, and MarkF1 across all tested intersection sizes and networks.
Its MarkF1 generally decreases as the intersection size increases, but remains higher than the corresponding baseline scores.
This decline may occur because variables intervened upon in every dataset are never observed under their original causal mechanisms, limiting the information available for local structure learning.
\method{} requires fewer CI tests than the global methods, with substantial reductions on ANDES.

\section{Real-world Data}
\label{sec:Real-world Data}

\subsection{Application to Sachs Data}

\begin{figure*}[htp!]
\centering
\resizebox{0.95\textwidth}{!}{%
\begin{tikzpicture}[xscale=1.0,yscale=0.85,scale=0.72,
  every node/.style={font=\tiny},
  obs/.style={circle,draw=black,fill=white,line width=.7pt,minimum size=3.0mm,inner sep=.4pt},
  target/.style={circle,draw=black,fill=red!20,line width=.8pt,minimum size=4.0mm,inner sep=.4pt},
  edge/.style={black,line width=.7pt},
 tail-tail/.style={},
  sep/.style={dashed,gray!70,line width=.5pt}]

\draw[sep] (-2.2,-2.6) -- (22.0,-2.6);
\draw[sep] (-2.2,-7.8) -- (22.0,-7.8);

\node[font=\bfseries\small,rotate=90] at (-3.0,0.0) {m = 2};

\begin{scope}[shift={(0.0,0.0)}]
  \node[target] (c01tv3) at (1.0, 1.0) {PIP2};

  \node[obs] (c01n0_v3) at (-1.0,1.42) {Plcg};
  \draw[edge, tail-tail] (c01n0_v3) -- (c01tv3);

  \node[obs] (c01n1_v3) at (-1.0,0.58) {PIP3};
  \draw[edge, tail-tail]  (c01n1_v3) -- (c01tv3);

  \node[target] (c01tv0) at (1.0, -0.6) {Raf};

  \node[obs] (c01n0_v0) at (-1.0,-0.6) {Mek};
  \draw[edge, tail-tail] (c01n0_v0) -- (c01tv0);

  \node[font=\bfseries\scriptsize] at (0,-2.0) {HE-GENG};
\end{scope}

\begin{scope}[shift={(4.0,0.0)}]
  \node[target] (c02tv3) at (1.0, 1.0) {PIP2};

  \node[target] (c02tv0) at (1.0, -0.6) {Raf};

  \node[font=\bfseries\scriptsize] at (0,-2.0) {FCI-JCI};
\end{scope}

\begin{scope}[shift={(8.0,0.0)}]
  \node[target] (c00tv3) at (1.0, 1.0) {PIP2};
  \node[obs] (c00n0_v3) at (-1.0,1.42) {Plcg};
  \draw[edge, circle-circle] (c00n0_v3) -- (c00tv3);
  \node[obs] (c00n1_v3) at (-1.0,0.58) {PIP3};
  \draw[edge, -arcsq] (c00n1_v3) -- (c00tv3);

  \node[target] (c00tv0) at (1.0, -0.6) {Raf};
  \node[obs] (c00n0_v0) at (-1.0,-0.6) {Mek};
  \draw[edge, circle-circle] (c00n0_v0) -- (c00tv0);

  \node[font=\bfseries\scriptsize] at (0,-2.0) {CDUIOV};
\end{scope}

\begin{scope}[shift={(12.0,0.0)}]
  \node[target] (c03tv3) at (1.0, 1.0) {PIP2};

  \node[obs] (c03n0_v3) at (-1.0,1.80) {Plcg};
  \draw[edge, tail-tail]  (c03n0_v3) -- (c03tv3);

  \node[obs] (c03n1_v3) at (-1.0,1.00) {PIP3};
  \draw[edge, tail-tail]  (c03n1_v3) -- (c03tv3);

  \node[obs] (c03n2_v3) at (-1.0,0.20) {PKC};
  \draw[edge,tail-tail]  (c03n2_v3) -- (c03tv3);

  \node[target] (c03tv0) at (1.0, -0.6) {Raf};

  \node[obs] (c03n0_v0) at (-1.0,-0.6) {Mek};
  \draw[edge, tail-tail]  (c03n0_v0) -- (c03tv0);

  \node[font=\bfseries\scriptsize] at (0,-2.0) {PCD-MMDPC};
\end{scope}

\begin{scope}[shift={(16.0,0.0)}]
  \node[target] (c04tv3) at (1.0, 1.0) {PIP2};

  \node[obs] (c04n0_v3) at (-1.0,1.80) {Plcg};
  \draw[edge, tail-tail]  (c04n0_v3) -- (c04tv3);

  \node[obs] (c04n1_v3) at (-1.0,1.00) {PIP3};
  \draw[edge, tail-tail]  (c04n1_v3) -- (c04tv3);

  \node[obs] (c04n2_v3) at (-1.0,0.20) {PKC};
  \draw[edge, arcsq-] (c04n2_v3) -- (c04tv3);

  \node[target] (c04tv0) at (1.0, -0.6) {Raf};

  \node[obs] (c04n0_v0) at (-1.0,-0.6) {Mek};
  \draw[edge, tail-tail]  (c04n0_v0) -- (c04tv0);

  \node[font=\bfseries\scriptsize] at (0,-2.0) {MMD-LCS};
\end{scope}

\begin{scope}[shift={(20.0,0.0)}]
  \node[target] (c05tv3) at (1.0, 1.0) {PIP2};

  \node[obs] (c05n0_v3) at (-1.0,1.80) {Plcg};
  \draw[edge, -arcsq] (c05n0_v3) -- (c05tv3);

  \node[obs] (c05n1_v3) at (-1.0,1.00) {PIP3};
  \draw[edge, circle-arcsq] (c05n1_v3) -- (c05tv3);

  \node[obs] (c05n2_v3) at (-1.0,0.20) {P38};
  \draw[edge, circle-arcsq] (c05n2_v3) -- (c05tv3);

  \node[target] (c05tv0) at (1.0, -0.6) {Raf};

  \node[obs] (c05n0_v0) at (-1.0,-0.6) {Mek};
  \draw[edge, circle-circle] (c05n0_v0) -- (c05tv0);

  \node[font=\bfseries\scriptsize] at (0,-2.0) {MILCS (Ours)};
\end{scope}

\node[font=\bfseries\small,rotate=90] at (-3.0,-5.2) {m = 4};

\begin{scope}[shift={(0.0,-5.2)}]
  \node[target] (c11tv3) at (1.0, 1.0) {PIP2};

  \node[obs] (c11n0_v3) at (-1.0,1.42) {Plcg};
  \draw[edge, tail-tail]  (c11n0_v3) -- (c11tv3);

  \node[obs] (c11n1_v3) at (-1.0,0.58) {PIP3};
  \draw[edge,tail-tail]  (c11n1_v3) -- (c11tv3);

  \node[target] (c11tv0) at (1.0, -0.6) {Raf};

  \node[obs] (c11n0_v0) at (-1.0,-0.6) {Mek};
  \draw[edge, tail-tail]  (c11n0_v0) -- (c11tv0);

  \node[font=\bfseries\scriptsize] at (0,-2.0) {HE-GENG};
\end{scope}

\begin{scope}[shift={(4.0,-5.2)}]
  \node[target] (c12tv3) at (1.0, 1.0) {PIP2};

  \node[target] (c12tv0) at (1.0, -0.6) {Raf};

  \node[obs] (c12n0_v0) at (-1.0,-0.6) {Mek};
  \draw[edge, arcsq-] (c12n0_v0) -- (c12tv0);

  \node[font=\bfseries\scriptsize] at (0,-2.0) {FCI-JCI};
\end{scope}

\begin{scope}[shift={(8.0,-5.2)}]
  \node[target] (c10tv3) at (1.0, 1.0) {PIP2};

  \node[obs] (c10n0_v3) at (-1.0,1.42) {Plcg};
  \draw[edge, circle-circle] (c10n0_v3) -- (c10tv3);

  \node[obs] (c10n1_v3) at (-1.0,0.58) {PIP3};
  \draw[edge, circle-circle] (c10n1_v3) -- (c10tv3);

  \node[target] (c10tv0) at (1.0, -0.6) {Raf};

  \node[obs] (c10n0_v0) at (-1.0,-0.6) {Mek};
  \draw[edge, circle-circle] (c10n0_v0) -- (c10tv0);

  \node[font=\bfseries\scriptsize] at (0,-2.0) {CDUIOV};
\end{scope}

\begin{scope}[shift={(12.0,-5.2)}]
  \node[target] (c13tv3) at (1.0, 1.0) {PIP2};

  \node[obs] (c13n0_v3) at (-1.0,1.80) {Plcg};
  \draw[edge, tail-tail]  (c13n0_v3) -- (c13tv3);

  \node[obs] (c13n1_v3) at (-1.0,1.00) {PIP3};
  \draw[edge, tail-tail]  (c13n1_v3) -- (c13tv3);

  \node[obs] (c13n2_v3) at (-1.0,0.20) {PKC};
  \draw[edge, tail-tail]  (c13n2_v3) -- (c13tv3);

  \node[target] (c13tv0) at (1.0, -0.6) {Raf};

  \node[obs] (c13n0_v0) at (-1.0,-0.6) {Mek};
  \draw[edge, tail-tail]  (c13n0_v0) -- (c13tv0);

  \node[font=\bfseries\scriptsize] at (0,-2.0) {PCD-MMDPC};
\end{scope}

\begin{scope}[shift={(16.0,-5.2)}]
  \node[target] (c14tv3) at (1.0, 1.0) {PIP2};

  \node[obs] (c14n0_v3) at (-1.0,1.80) {Plcg};
  \draw[edge, tail-tail]  (c14n0_v3) -- (c14tv3);

  \node[obs] (c14n1_v3) at (-1.0,1.00) {PIP3};
  \draw[edge, tail-tail] (c14n1_v3) -- (c14tv3);

  \node[obs] (c14n2_v3) at (-1.0,0.20) {PKC};
  \draw[edge, arcsq-] (c14n2_v3) -- (c14tv3);

  \node[target] (c14tv0) at (1.0, -0.6) {Raf};

  \node[obs] (c14n0_v0) at (-1.0,-0.6) {Mek};
  \draw[edge, arcsq-] (c14n0_v0) -- (c14tv0);

  \node[font=\bfseries\scriptsize] at (0,-2.0) {MMD-LCS};
\end{scope}

\begin{scope}[shift={(20.0,-5.2)}]
  \node[target] (c15tv3) at (1.0, 1.0) {PIP2};

  \node[obs] (c15n0_v3) at (-1.0,1.80) {Plcg};
  \draw[edge, -arcsq] (c15n0_v3) -- (c15tv3);

  \node[obs] (c15n1_v3) at (-1.0,1.00) {PIP3};
  \draw[edge, circle-arcsq] (c15n1_v3) -- (c15tv3);

  \node[obs] (c15n2_v3) at (-1.0,0.20) {P38};
  \draw[edge, circle-arcsq] (c15n2_v3) -- (c15tv3);

  \node[target] (c15tv0) at (1.0, -0.6) {Raf};

  \node[obs] (c15n0_v0) at (-1.0,-0.6) {Mek};
  \draw[edge, arcsq-circle] (c15n0_v0) -- (c15tv0);

  \node[font=\bfseries\scriptsize] at (0,-2.0) {MILCS (Ours)};
\end{scope}

\node[font=\bfseries\small,rotate=90] at (-3.0,-10.4) {m = 6};

\begin{scope}[shift={(0.0,-10.4)}]
  \node[target] (c21tv3) at (1.0, 1.0) {PIP2};

  \node[obs] (c21n0_v3) at (-1.0,1.42) {Plcg};
  \draw[edge, tail-tail]  (c21n0_v3) -- (c21tv3);

  \node[obs] (c21n1_v3) at (-1.0,0.58) {PIP3};
  \draw[edge, tail-tail] (c21n1_v3) -- (c21tv3);

  \node[target] (c21tv0) at (1.0, -0.6) {Raf};

  \node[obs] (c21n0_v0) at (-1.0,-0.6) {Mek};
  \draw[edge, tail-tail]  (c21n0_v0) -- (c21tv0);

  \node[font=\bfseries\scriptsize] at (0,-2.0) {HE-GENG};
\end{scope}

\begin{scope}[shift={(4.0,-10.4)}]
  \node[target] (c22tv3) at (1.0, 1.0) {PIP2};

  \node[target] (c22tv0) at (1.0, -0.6) {Raf};

  \node[obs] (c22n0_v0) at (-1.0,-0.6) {Mek};
  \draw[edge, arcsq-arcsq] (c22n0_v0) -- (c22tv0);

  \node[font=\bfseries\scriptsize] at (0,-2.0) {FCI-JCI};
\end{scope}

\begin{scope}[shift={(8.0,-10.4)}]
  \node[target] (c20tv3) at (1.0, 1.0) {PIP2};

  \node[obs] (c20n0_v3) at (-1.0,1.42) {Plcg};
  \draw[edge, arcsq-circle] (c20n0_v3) -- (c20tv3);

  \node[obs] (c20n1_v3) at (-1.0,0.58) {PIP3};
  \draw[edge, -arcsq] (c20n1_v3) -- (c20tv3);

  \node[target] (c20tv0) at (1.0, -0.6) {Raf};

  \node[obs] (c20n0_v0) at (-1.0,-0.6) {Mek};
  \draw[edge, circle-circle] (c20n0_v0) -- (c20tv0);

  \node[font=\bfseries\scriptsize] at (0,-2.0) {CDUIOV};
\end{scope}

\begin{scope}[shift={(12.0,-10.4)}]
  \node[target] (c23tv3) at (1.0, 1.0) {PIP2};

  \node[obs] (c23n0_v3) at (-1.0,1.80) {Plcg};
  \draw[edge, arcsq-] (c23n0_v3) -- (c23tv3);

  \node[obs] (c23n1_v3) at (-1.0,1.00) {PIP3};
  \draw[edge, arcsq-] (c23n1_v3) -- (c23tv3);

  \node[obs] (c23n2_v3) at (-1.0,0.20) {PKC};
  \draw[edge, arcsq-] (c23n2_v3) -- (c23tv3);

  \node[target] (c23tv0) at (1.0, -0.6) {Raf};

  \node[obs] (c23n0_v0) at (-1.0,-0.6) {Mek};
  \draw[edge, tail-tail]  (c23n0_v0) -- (c23tv0);

  \node[font=\bfseries\scriptsize] at (0,-2.0) {PCD-MMDPC};
\end{scope}

\begin{scope}[shift={(16.0,-10.4)}]
  \node[target] (c24tv3) at (1.0, 1.0) {PIP2};

  \node[obs] (c24n0_v3) at (-1.0,1.80) {Plcg};
  \draw[edge, arcsq-] (c24n0_v3) -- (c24tv3);

  \node[obs] (c24n1_v3) at (-1.0,1.00) {PIP3};
  \draw[edge, tail-tail]  (c24n1_v3) -- (c24tv3);

  \node[obs] (c24n2_v3) at (-1.0,0.20) {PKC};
  \draw[edge, arcsq-] (c24n2_v3) -- (c24tv3);

  \node[target] (c24tv0) at (1.0, -0.6) {Raf};

  \node[obs] (c24n0_v0) at (-1.0,-0.6) {Mek};
  \draw[edge, arcsq-] (c24n0_v0) -- (c24tv0);

  \node[font=\bfseries\scriptsize] at (0,-2.0) {MMD-LCS};
\end{scope}

\begin{scope}[shift={(20.0,-10.4)}]
  \node[target] (c25tv3) at (1.0, 1.0) {PIP2};

  \node[obs] (c25n0_v3) at (-1.0,1.80) {Plcg};
  \draw[edge, -arcsq] (c25n0_v3) -- (c25tv3);

  \node[obs] (c25n1_v3) at (-1.0,1.00) {PIP3};
  \draw[edge, circle-arcsq] (c25n1_v3) -- (c25tv3);

  \node[obs] (c25n2_v3) at (-1.0,0.20) {P38};
  \draw[edge, circle-arcsq] (c25n2_v3) -- (c25tv3);

  \node[target] (c25tv0) at (1.0, -0.6) {Raf};

  \node[obs] (c25n0_v0) at (-1.0,-0.6) {Mek};
  \draw[edge, arcsq-circle] (c25n0_v0) -- (c25tv0);

  \node[font=\bfseries\scriptsize] at (0,-2.0) {MILCS (Ours)};
\end{scope}

\end{tikzpicture}%
}
\caption{Local causal structures learned by the six algorithms for PIP2 (upper structure) and Raf (lower structure) under 2-data, 4-data, and 6-data settings. Pink nodes indicate the target variables.}
\label{fig:sachs-pip2-raf-local-pags}
\end{figure*}
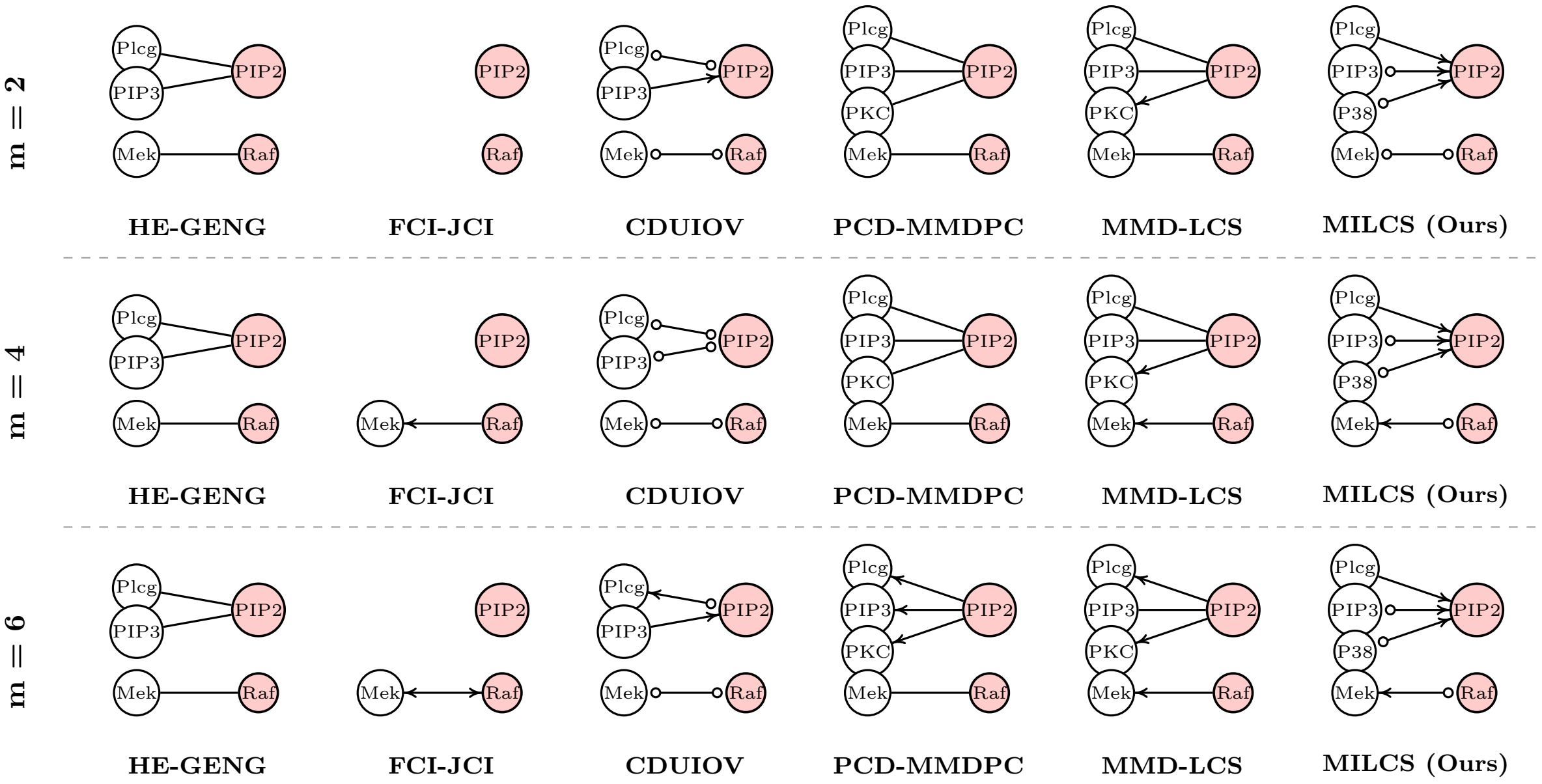

We first evaluate \method{} on a smaller-scale real-world dataset: the protein-signaling data of Sachs et al.~\citep{sachs2005causal}, a widely used benchmark containing measurements of 11 phosphorylated proteins and phospholipids under different experimental conditions.
We use the reference network from the Bayesian Network Repository
as the ground-truth causal structure.
We analyze two target variables: PIP2, which has two parents (Plcg and PIP3), and Raf, which has two parents (PKC and PKA) and one child (Mek).
For each target variable, we vary the number of datasets over $m\in\{2,4,6\}$ and evaluate the recovered local structures against the corresponding ground truth.
Since the data are discrete, all methods use the $G^2$ test with a significance level of $\alpha = 0.01$ for conditional independence testing.
The learned local structures are shown in~\cref{fig:sachs-pip2-raf-local-pags}.

\textbf{Results.}
For PIP2, \method{} consistently recovers both true parents with correctly oriented arrowheads into PIP2 across different numbers of datasets.
In the 4-data and 6-data settings, which include an experimental intervention targeting PIP2, several competing methods recover incorrect edges, whereas the local structure recovered by \method{} remains stable.
For Raf, which is not an intervention target in the considered datasets, \method{} also maintains a stable local structure as the number of datasets increases.
Moreover, with more datasets, \method{} correctly identifies additional marks for Raf while preserving the recovered local structures.
Overall, these results show that \method{} provides stable and efficient local causal discovery across different numbers of datasets, including settings where the target variable is intervened upon.

\subsection{Application to Papalexi Single-Cell Perturbation Data}

We further evaluate \method{} on the ECCITE-seq single-cell perturbation data of \citet{papalexi2021characterizing}, which contain gene-expression measurements of THP-1 cells under different CRISPR perturbations.
We treat cells under different perturbation conditions as separate interventional datasets and model the perturbations as hard interventions on the targeted genes.
We consider four target variables: IRF1, SPI1, NFKBIA, and TYMP.
IRF1 and SPI1 are transcription factors involved in interferon responses and myeloid-cell regulation, respectively.
NFKBIA encodes an inhibitor of NF-$\kappa$B signaling, while TYMP is involved in thymidine metabolism.
For each target variable, we use a fixed set of six interventional datasets, giving preference to datasets with larger sample sizes.
IRF1 and SPI1 are intervened upon in their respective experiments, whereas NFKBIA and TYMP are not intervention targets.
We retain genes with nonzero expression in more than $60\%$ of cells within each dataset and take the intersection of the retained genes across the six datasets.
We then discretize expression into three states: zero expression, positive expression at or below the gene-specific median, and positive expression above that median.
All methods use the $G^2$ test with a significance level of $\alpha = 0.01$ for conditional independence testing.
The resulting inputs contain 3,776 cells and 1,118 genes for IRF1, 3,578 cells and 1,079 genes for SPI1, 4,007 cells and 1,210 genes for NFKBIA, and 4,472 cells and 1,226 genes for TYMP.
On these inputs, each containing more than 1,000 variables, none of the global methods completed within the two-hour time limit.
We therefore report results only for the three local methods: \method{}, MMD-LCS, and PCD-MMDPC.

Since no ground-truth causal structure is available for these data, we evaluate the learned local structures through perturbation-based validation.
Specifically, we use two-sided Mann--Whitney $U$ tests \citep{mann1947test,nachar2008mann,chevalley2025large} to assess whether the predicted definite edge marks are consistent with perturbation-induced changes in gene expression.
We quantify this agreement using the Interventional Validation Rate (IVR), defined as the fraction of evaluable definite edge marks supported by the perturbation data.

\begin{table}[htp!]
\centering
\caption{IVR comparison on the Papalexi ECCITE-seq data.}
\label{tab:papalexi-real}
\small
\setlength{\tabcolsep}{9pt}
\renewcommand{\arraystretch}{1.15}

\begin{tabular}{lcccc}
\toprule
\textbf{Algorithm} 
& \textbf{SPI1} 
& \textbf{IRF1}
& \textbf{NFKBIA}
& \textbf{TYMP} \\
\midrule

PCD-MMDPC
& 0.75
& 0.42
& \textbf{1.00}
& 0.00 \\

MMD-LCS
& 0.40
& 0.45
& \textbf{1.00}
& \textbf{1.00} \\

\rowcolor{oursbg}  MILCS (Ours)
& \textbf{0.91}
& \textbf{0.56}
& \textbf{1.00}
& \textbf{1.00} \\

\bottomrule
\end{tabular}

\vspace{1mm}
\begin{minipage}{0.96\columnwidth}
\footnotesize
Note: The best IVR for each target is highlighted in bold.
\end{minipage}
\end{table}

\textbf{Results.}
As shown in~\cref{tab:papalexi-real}, \method{} achieves the highest or joint-highest IVR across all four targets.
For SPI1 and IRF1, which are directly intervened upon, \method{} obtains IVRs of $0.91$ and $0.56$, respectively, exceeding those of both baselines.
For NFKBIA and TYMP, which are not intervention targets, \method{} achieves an IVR of $1.00$, matching MMD-LCS on both targets.
These results support the practical applicability of \method{} to local causal discovery in settings where the target variable may itself be intervened upon.

\section{Conclusion and Future Work}
\label{sec:conclusions}

We studied local causal discovery from multiple hard-intervention datasets with unknown intervention targets and latent variables.
We proposed \method{}, which combines recursive local learning and cross-dataset integration to learn the local causal structure around a target variable that may itself be intervened upon.
We established its correctness under standard causal discovery assumptions and a conservative intervention family.
Synthetic experiments demonstrate competitive structural accuracy with fewer conditional independence tests than global baselines, while applications to real-world data illustrate its practical effectiveness.
Future work includes incorporating prior structural knowledge into local causal discovery~\citep{wang2025large,ban2025llm}.
We also plan to extend \method{} to soft interventions with unknown targets and investigate local identifiability beyond conservative intervention families.

\bibliographystyle{IEEEtranN}
\bibliography{reference_ieee.bib}

\clearpage
\appendix

\setcounter{proposition}{0}
\setcounter{corollary}{1}
\setcounter{theorem}{5}
\setcounter{remark}{0}
\setcounter{example}{3}
\crefalias{section}{appendix}
\crefalias{subsection}{appendix}
\crefalias{subsubsection}{appendix}

\section*{Appendix Contents}
\addcontentsline{toc}{section}{Appendix Contents}
\startcontents[appendix]
\printcontents[appendix]{}{1}{}

\clearpage




\section{More Details of Notations and Definitions}
\label{Appendix:definitions}

\textbf{Edges.} 
A graph $\g=(\mathbf{V}, \mathbf{E})$ consists of a set of vertices $\mathbf{V} = \{V_1, \ldots, V_n\}$ and a set of edges $\mathbf{E}$. 
An edge can be either directed ($\rightarrow$), bi-directed ($\leftrightarrow$), partially directed ($\circ\!\!\rightarrow$), or non-directed ($\circ\!\!\--\!\!\circ$). The two ends of an edge are called \emph{\textbf{marks}}, which can be a tail (`$\--$'), an arrowhead (`$>$'), or a circle (`$\circ$').
For convenience, we use an asterisk (`$*$') to denote any allowed edge mark.
An edge is \emph{\textbf{into}} (\emph{\textbf{out of}}) $V_i$ if it has an arrowhead (tail) at $V_i$.
For two vertices $X$ and $Y$ in $\g$, $X$ and $Y$ are adjacent if there is an edge between them.
If $X\rightarrow Y$/$X\leftarrow Y$/$X\leftrightarrow Y$ in $\g$, then $X$ is a \emph{\textbf{parent/child/spouse}} of $Y$. 

\textbf{Paths.} 
A \textbf{\emph{path}} $\pi$ from $X$ to $Y$ in $\g$ is a sequence of distinct variables $\pi=\langle X=V_0, \ldots, Y=V_n\rangle$ such that for $0 \le i \le n-1$, $V_i$ and $V_{i+1}$ are adjacent in $\g$. \textit{The length of a path} equals the number of edges on the path.
A \emph{\textbf{directed path}} from $X$ to $Y$ is a path composed of directed edges pointing towards $Y$, \ie, $X\rightarrow \ldots \rightarrow Y$. 
A non-endpoint vertex $V$ on a path is a \emph{\textbf{collider}} if the edges preceding and succeeding $V$ on the path both have arrowheads into $V$ (\ie, $ *\!\!\rightarrow V \leftarrow\!\!*$); otherwise, it is a \emph{\textbf{non-collider}}.
A path is a \emph{\textbf{collider path}} if every non-endpoint vertex on it is a collider along the path. 
If there exists a directed path from $X$ to $Y$, $X$ is an \emph{\textbf{ancestor}} of $Y$ and $Y$ is a \emph{\textbf{descendant}} of $X$. An \emph{\textbf{almost directed cycle}} happens when $X$ is both a spouse and an ancestor of $Y$.
A \emph{\textbf{directed cycle}} occurs when $X$ is both a child and an ancestor of $Y$. 

\textbf{Post-Intervention Graph}. In the context of a causal DAG, hard interventions are modeled via the so-called graph surgery, which removes all incoming edges into the intervened variables. 
The resulting graph is referred to as the \emph{\textbf {post-intervention DAG}}. 
In the corresponding probability distribution, the conditional probability parameters associated with the intervention variables are replaced by parameters specified by the intervention mechanism, while all other parameters remain unchanged.

\begin{definition}[\textbf{Causal Markov Condition}~\cite{spirtes2000causation}]
\label{def:markov-condition}
    Let $\g$ be a causal graph with vertex set $\mathbf{V}$, and let $P(\mathbf{V})$ denote a probability distribution over $\mathbf{V}$ generated by the causal structure represented by $\g$. 
    We say that $P(\mathbf{V})$ satisfies the \emph{Causal Markov Condition} with respect to $\g$ if, for any triplet of disjoint subsets $\mathbf{X}, \mathbf{Y}, \mathbf{Z} \subseteq \mathbf{V}$, 
    whenever $\mathbf{X}$ and $\mathbf{Y}$ are m-separated by $\mathbf{Z}$ in $\g$, then $\mathbf{X}$ and $\mathbf{Y}$ are conditionally independent given $\mathbf{Z}$ in $P(\mathbf{V})$. 
\end{definition}

\begin{definition}[\textbf{Causal Faithfulness Condition}~\cite{spirtes2000causation}]
\label{def:faithfulness-condition}
    Let $\g$ be a causal graph with vertex set $\mathbf{V}$, and let $P(\mathbf{V})$ denote a probability distribution over $\mathbf{V}$ generated by the causal structure represented by $\g$. 
    We say that $P(\mathbf{V})$ satisfies the \emph{Causal Faithfulness Condition} with respect to $\g$ if, for any triplet of disjoint subsets $\mathbf{X}, \mathbf{Y}, \mathbf{Z} \subseteq \mathbf{V}$, 
    whenever $\mathbf{X}$ and $\mathbf{Y}$ are conditionally independent given $\mathbf{Z}$ in $P(\mathbf{V})$, then $\mathbf{X}$ and $\mathbf{Y}$ are m-separated by $\mathbf{Z}$ in $\g$. 
\end{definition}

Under these two conditions, the conditional independence relations among the observed variables correspond exactly to m-separation relations in the causal graph.


\section{Latent Projection from DAGs to ADMGs}
\label{Appendix:latent-projection}

Given a DAG defined over both observed and latent variables, we can associate with it an ADMG over the observed variables via latent projection; see \cite{pearl1991theory,richardson2023nested}. The operation is defined as follows.

\begin{definition}[Latent Projection]
\label{def:latent-projection-dag-admg}
Let $\DAG=(\mathbf{O}\cup\mathbf{L},\mathbf{E})$ be a DAG, where $\mathbf{O}$ and $\mathbf{L}$ denote the observed and latent variables, respectively. The latent projection of $\DAG$ onto $\mathbf{O}$ is an ADMG, denoted by $\ADMG(\mathbf{O})$, with vertex set $\mathbf{O}$. For every pair of distinct vertices $A,B\in\mathbf{O}$:

\begin{enumerate}[label=(\roman*)]
    \item $\ADMG(\mathbf{O})$ contains a directed edge $A\rightarrow B$ if there exists a directed path
    \[
        A \rightarrow \cdots \rightarrow B
    \]
    in $\DAG$ such that every non-endpoint vertex on the path belongs to $\mathbf{L}$.

    \item $\ADMG(\mathbf{O})$ contains a bi-directed edge $A\leftrightarrow B$ if there exists a path between $A$ and $B$ in $\DAG$ such that every non-endpoint vertex is a non-collider in $\mathbf{L}$, and the edges adjacent to $A$ and $B$ both have arrowheads at $A$ and $B$, respectively. Equivalently, this path induces latent confounding between $A$ and $B$; for example,
    \[
        A \leftarrow \cdots \rightarrow B,
    \]
    where all non-endpoint vertices are latent.
\end{enumerate}
\end{definition}

\section{Analysis of Endpoint Marks in \textbf{Structure Integration}}
\label{app:conflicting-marks}

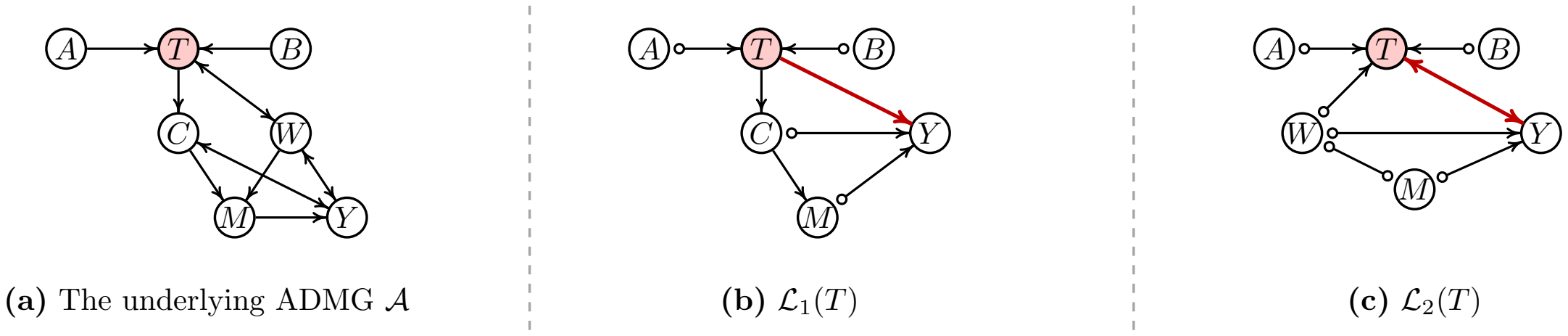
\begin{figure*}[h]
\centering
\resizebox{0.88\textwidth}{!}{
\begin{tikzpicture}[
    scale=0.8,
    every node/.style={font=\small},
    obs/.style={
        circle, draw=black, fill=white,
        line width=0.8pt,
        minimum size=4.5mm,
        inner sep=0pt
    },
    target/.style={
        circle, draw=black, fill=red!20,
        line width=0.9pt,
        minimum size=4.5mm,
        inner sep=0pt
    },
    edge/.style={black, line width=0.75pt},
    edgehighlight/.style={red!75!black, line width=1.2pt},
    sep/.style={dashed, gray!70, line width=0.8pt},
    subtitle/.style={font=\small}
]

\begin{scope}[shift={(-3.3,0)}]

\node[obs]    (aA) at (0.0,2.0) {$A$};
\node[target] (aT) at (1.6,2.0) {$T$};
\node[obs]    (aB) at (3.2,2.0) {$B$};

\node[obs]    (aC) at (1.6,0.8) {$C$};
\node[obs]    (aW) at (3.2,0.8) {$W$};

\node[obs]    (aM) at (2.4,-0.4) {$M$};
\node[obs]    (aY) at (4.0,-0.4) {$Y$};

\draw[edge,-arcsq] (aA)--(aT);
\draw[edge,-arcsq] (aB)--(aT);
\draw[edge,-arcsq] (aT)--(aC);
\draw[edge,-arcsq] (aC)--(aM);
\draw[edge,-arcsq] (aW)--(aM);
\draw[edge,-arcsq] (aM)--(aY);

\draw[edge,arcsq-arcsq] (aC)--(aY);
\draw[edge,arcsq-arcsq] (aT)--(aW);
\draw[edge,arcsq-arcsq] (aW)--(aY);

\node[subtitle] at (2.0,-1.6)
{\textbf{(a)} The underlying ADMG $\ADMG$};

\end{scope}

\draw[sep] (3.3,-2.0)--(3.3,2.7);

\begin{scope}[shift={(5,0)}]

\node[obs]    (bA) at (0.0,2.0) {$A$};
\node[target] (bT) at (1.6,2.0) {$T$};
\node[obs]    (bB) at (3.2,2.0) {$B$};

\node[obs]    (bC) at (1.6,0.8) {$C$};
\node[obs]    (bM) at (2.4,-0.4) {$M$};
\node[obs]    (bY) at (4.0,0.8) {$Y$};

\draw[edge,circle-arcsq] (bA)--(bT);   
\draw[edge,circle-arcsq] (bB)--(bT);   
\draw[edge,-arcsq]       (bT)--(bC);   
\draw[edgehighlight,-arcsq]       (bT)--(bY);   
\draw[edge,-arcsq]       (bC)--(bM);   
\draw[edge,circle-arcsq] (bC)--(bY);   
\draw[edge,circle-arcsq] (bM)--(bY);   

\node[subtitle] at (2.0,-1.6)
{\textbf{(b)} $\g[L]_1(T)$};

\end{scope}
\draw[sep] (11.9,-2.0)--(11.9,2.7);

\begin{scope}[shift={(13.9,0)}]

\node[obs]    (cA) at (0.0,2.0) {$A$};
\node[target] (cT) at (1.6,2.0) {$T$};
\node[obs]    (cB) at (3.2,2.0) {$B$};

\node[obs]    (cW) at (0.4,0.8) {$W$};
\node[obs]    (cM) at (2.0,0.0) {$M$};
\node[obs]    (cY) at (3.8,0.8) {$Y$};

\draw[edge,circle-arcsq] (cA)--(cT);      
\draw[edge,circle-arcsq] (cB)--(cT);      
\draw[edge,circle-arcsq] (cW)--(cT);      
\draw[edgehighlight,arcsq-arcsq]  (cT)--(cY);      
\draw[edge,circle-arcsq] (cM)--(cY);      
\draw[edge,circle-circle](cM)--(cW);      
\draw[edge,circle-arcsq] (cW)--(cY);      

\node[subtitle] at (2.0,-1.6)
{\textbf{(c)} $\g[L]_2(T)$};

\end{scope}

\end{tikzpicture}
}
\caption{
Illustration of local structures learned from two datasets under different intervention targets.
\textbf{(a)} The underlying ADMG $\ADMG$.
\textbf{(b)} The local structure $\g[L]_1(T)$ learned from $\Data_1$ with intervention target $\Iset_1=\{W\}$.
\textbf{(c)} The local structure $\g[L]_2(T)$ learned from $\Data_2$ with intervention target $\Iset_2=\{C\}$.
The two local structures exhibit different endpoint marks on the edge between $T$ and $Y$.
}

\label{fig:local-counterexample-two-datasets}
\end{figure*}

In the \textbf{mark merging} of Definition~1 (\textbf{Structure Integration}), MILCS transfers definite endpoint marks from the local structures $\{\g[L]_i\}_{i=1}^m$ to the integrated graph $\g$.
Because different datasets involve different interventions, the same edge may receive a tail from one local structure and an arrowhead from another.
In this case, we omit the edge from $\g$ (see Footnote~4 in the main text).
This section explains when such conflicts arise and why omitting the edge is justified.
We illustrate with the example in Fig.~\ref{fig:local-counterexample-two-datasets}, where $T$ and $Y$ are non-adjacent in the underlying ADMG $\ADMG$ but receive conflicting marks at $T$ from two datasets.

Fig.~\ref{fig:local-counterexample-two-datasets} shows how interventions can lead to
conflicting endpoint marks when multiple inducing paths
exist between two variables.
Specifically, an intervention
may eliminate an inducing path together with the directed
ancestral path associated with it, while leaving another
inducing path intact. As a result, the adjacency between
the two variables is preserved, but their ancestral
relationship changes across environments.

Under the intervention on $W$ in $\Data_1$, the inducing
path $T\rightarrow C\leftrightarrow Y$ remains in
$\ADMG_1$, where $C$ is a collider and an ancestor of $Y$
through $C\rightarrow M\rightarrow Y$. Moreover, the
directed path $T\rightarrow C\rightarrow M\rightarrow Y$
remains. Consequently, $\g[L]_1(T)$ contains
$T\rightarrow Y$.

In contrast, under the intervention on $C$ in $\Data_2$,
this inducing path and the directed ancestral path from
$T$ to $Y$ are eliminated, while the inducing path
$T\leftrightarrow W\leftrightarrow Y$ remains in
$\ADMG_2$. Here, $W$ is a collider and an ancestor of $Y$
through $W\rightarrow M\rightarrow Y$. Since no directed
path from $T$ to $Y$ remains, $\g[L]_2(T)$ contains
$T\leftrightarrow Y$.

Thus, although $T$ and $Y$ remain adjacent in both local
structures, their endpoint marks at $T$ differ, yielding
a tail in $\g[L]_1(T)$ and an arrowhead in $\g[L]_2(T)$. Such conflicts arise only from inducing paths between variables that are non-adjacent in the underlying ADMG $\ADMG$.
Hence, an edge whose endpoints receive conflicting marks from different local structures does not correspond to a direct adjacency in $\ADMG$, and such edges are removed during structure integration.

\section{Experiments on Discrete Data}
\label{sec:discrete-data}
In this section, we report additional results for \method{} on
discrete interventional data generated using the ALARM, ANDES, and
LINK network structures.
All variables are binary. Following the sigmoid belief network
formulation \cite{neal1992connectionist}, we model the probability
that a nonintervened variable takes the value one as a sigmoid
function of its parents' values.
For each network, we fix the number of datasets at $m=3$ and vary
the sample size per dataset over $n\in\{1000,3000,5000\}$.
We use Fast-IAMB~\cite{yaramakala2005speculative} for Markov blanket
discovery in \method{} and the $G^2$ test for conditional independence
testing.

\textbf{Results.}
As shown in~\cref{tab:discrete-data}, \method{} achieves the highest
reported mean MarkP, MarkR, and MarkF1 on all three networks at every
sample size. Its mean MarkF1 increases with sample size on each network.
The largest MarkF1 advantage over the best baseline occurs on ANDES
at $n=1000$, where \method{} achieves 0.69 compared with 0.53 for
PCD-MMDPC.

\begin{table*}[h]
\centering
\caption{Performance on Discrete Data under Varying Sample Sizes on ALARM.Net, ANDES.Net, and LINK.Net}
\label{tab:discrete-data}
\setlength{\tabcolsep}{3pt}

\resizebox{\textwidth}{!}{%
\begin{tabular}{clcccc|cccc|cccc}
\toprule
\multirow{2}{*}{\textbf{Sample size}}
& \multirow{2}{*}{\textbf{Algorithm}}
& \multicolumn{4}{c|}{\textbf{ALARM.Net}}
& \multicolumn{4}{c|}{\textbf{ANDES.Net}}
& \multicolumn{4}{c}{\textbf{LINK.Net}} \\
\cmidrule(lr){3-6}
\cmidrule(lr){7-10}
\cmidrule(lr){11-14}
&
& \textbf{Mark P$\uparrow$}
& \textbf{Mark R$\uparrow$}
& \textbf{Mark F1$\uparrow$}
& \textbf{CI tests$\downarrow$}
& \textbf{Mark P$\uparrow$}
& \textbf{Mark R$\uparrow$}
& \textbf{Mark F1$\uparrow$}
& \textbf{CI tests$\downarrow$}
& \textbf{Mark P$\uparrow$}
& \textbf{Mark R$\uparrow$}
& \textbf{Mark F1$\uparrow$}
& \textbf{CI tests$\downarrow$} \\
\midrule

\multirow{6}{*}{$1000$}
& HE-GENG
& 0.54 $\pm$ 0.41
& 0.55 $\pm$ 0.40
& 0.54 $\pm$ 0.40
& 3204.04
& 0.50 $\pm$ 0.28
& 0.50 $\pm$ 0.28
& 0.50 $\pm$ 0.28
& 186872.15
& -- & -- & -- & -- \\

& FCI-JCI
& 0.45 $\pm$ 0.19
& 0.46 $\pm$ 0.19
& 0.45 $\pm$ 0.18
& 1531.40
& -- & -- & -- & --
& -- & -- & -- & -- \\

& CDUIOV
& 0.16 $\pm$ 0.20
& 0.16 $\pm$ 0.20
& 0.16 $\pm$ 0.20
& 2617.34
& -- & -- & -- & --
& -- & -- & -- & -- \\

& PCD-MMDPC
& 0.25 $\pm$ 0.18
& 0.19 $\pm$ 0.15
& 0.21 $\pm$ 0.16
& 1304.96
& 0.53 $\pm$ 0.29
& 0.54 $\pm$ 0.29
& 0.53 $\pm$ 0.29
& 18631.27
& 0.35 $\pm$ 0.16
& 0.48 $\pm$ 0.14
& 0.38 $\pm$ 0.13
& 125863.06 \\

& MMD-LCS
& 0.57 $\pm$ 0.29
& 0.44 $\pm$ 0.28
& 0.48 $\pm$ 0.28
& \textbf{1239.10}
& 0.51 $\pm$ 0.08
& 0.43 $\pm$ 0.10
& 0.46 $\pm$ 0.08
& \textbf{11218.12}
& 0.45 $\pm$ 0.34
& 0.50 $\pm$ 0.27
& 0.47 $\pm$ 0.30
& \textbf{112376.55} \\

\rowcolor{oursbg} & MILCS (Ours)
& \textbf{0.66 $\pm$ 0.16}
& \textbf{0.61 $\pm$ 0.14}
& \textbf{0.63 $\pm$ 0.13}
& 2835.70
& \textbf{0.68 $\pm$ 0.23}
& \textbf{0.69 $\pm$ 0.22}
& \textbf{0.69 $\pm$ 0.23}
& 13005.63
& \textbf{0.54 $\pm$ 0.25}
& \textbf{0.56 $\pm$ 0.27}
& \textbf{0.55 $\pm$ 0.26}
& 146619.21 \\

\midrule

\multirow{6}{*}{$3000$}
& HE-GENG
& 0.55 $\pm$ 0.33
& 0.61 $\pm$ 0.27
& 0.58 $\pm$ 0.31
& 4182.18
& 0.60 $\pm$ 0.27
& 0.61 $\pm$ 0.28
& 0.60 $\pm$ 0.27
& 216872.72
& -- & -- & -- & -- \\

& FCI-JCI
& 0.54 $\pm$ 0.21
& 0.61 $\pm$ 0.20
& 0.56 $\pm$ 0.19
& 1989.20
& -- & -- & -- & --
& -- & -- & -- & -- \\

& CDUIOV
& 0.44 $\pm$ 0.24
& 0.44 $\pm$ 0.24
& 0.44 $\pm$ 0.24
& 3053.66
& -- & -- & -- & --
& -- & -- & -- & -- \\

& PCD-MMDPC
& 0.28 $\pm$ 0.16
& 0.24 $\pm$ 0.16
& 0.26 $\pm$ 0.16
& 1891.10
& 0.44 $\pm$ 0.28
& 0.45 $\pm$ 0.29
& 0.45 $\pm$ 0.28
& 13293.90
& 0.40 $\pm$ 0.17
& 0.51 $\pm$ 0.14
& 0.43 $\pm$ 0.13
& 131161.84 \\

& MMD-LCS
& 0.59 $\pm$ 0.34
& 0.51 $\pm$ 0.34
& 0.54 $\pm$ 0.33
& \textbf{1267.02}
& 0.50 $\pm$ 0.08
& 0.48 $\pm$ 0.10
& 0.49 $\pm$ 0.09
& \textbf{11152.63}
& 0.50 $\pm$ 0.27
& 0.54 $\pm$ 0.29
& 0.52 $\pm$ 0.28
& \textbf{96391.22} \\

\rowcolor{oursbg} & MILCS (Ours)
& \textbf{0.67 $\pm$ 0.17}
& \textbf{0.63 $\pm$ 0.17}
& \textbf{0.64 $\pm$ 0.16}
& 2375.54
& \textbf{0.70 $\pm$ 0.20}
& \textbf{0.73 $\pm$ 0.21}
& \textbf{0.71 $\pm$ 0.20}
& 13831.50
& \textbf{0.56 $\pm$ 0.28}
& \textbf{0.58 $\pm$ 0.30}
& \textbf{0.57 $\pm$ 0.28}
& 147677.72 \\

\midrule

\multirow{6}{*}{$5000$}
& HE-GENG
& 0.62 $\pm$ 0.27
& 0.59 $\pm$ 0.17
& 0.60 $\pm$ 0.23
& 4702.14
& 0.66 $\pm$ 0.22
& 0.68 $\pm$ 0.23
& 0.67 $\pm$ 0.22
& 350235.81
& -- & -- & -- & -- \\

& FCI-JCI
& 0.55 $\pm$ 0.21
& 0.62 $\pm$ 0.15
& 0.57 $\pm$ 0.19
& 2281.03
& -- & -- & -- & --
& -- & -- & -- & -- \\

& CDUIOV
& 0.44 $\pm$ 0.16
& 0.45 $\pm$ 0.16
& 0.44 $\pm$ 0.16
& 3253.25
& -- & -- & -- & --
& -- & -- & -- & -- \\

& PCD-MMDPC
& 0.30 $\pm$ 0.19
& 0.28 $\pm$ 0.20
& 0.29 $\pm$ 0.19
& 2068.86
& 0.40 $\pm$ 0.27
& 0.41 $\pm$ 0.27
& 0.41 $\pm$ 0.27
& 13878.24
& 0.41 $\pm$ 0.16
& 0.50 $\pm$ 0.20
& 0.43 $\pm$ 0.15
& 129964.74 \\

& MMD-LCS
& 0.56 $\pm$ 0.30
& 0.60 $\pm$ 0.32
& 0.58 $\pm$ 0.31
& \textbf{1030.83}
& 0.54 $\pm$ 0.13
& 0.52 $\pm$ 0.13
& 0.53 $\pm$ 0.13
& \textbf{12656.77}
& 0.57 $\pm$ 0.23
& 0.62 $\pm$ 0.25
& 0.59 $\pm$ 0.24
& \textbf{123361.72} \\

\rowcolor{oursbg} & MILCS (Ours)
& \textbf{0.69 $\pm$ 0.15}
& \textbf{0.64 $\pm$ 0.15}
& \textbf{0.66 $\pm$ 0.14}
& 2300.81
& \textbf{0.74 $\pm$ 0.20}
& \textbf{0.75 $\pm$ 0.20}
& \textbf{0.75 $\pm$ 0.20}
& 16715.50
& \textbf{0.61 $\pm$ 0.27}
& \textbf{0.63 $\pm$ 0.27}
& \textbf{0.62 $\pm$ 0.27}
& 153806.98 \\

\bottomrule
\end{tabular}%
}

\vspace{1mm}
\begin{minipage}{\textwidth}
\footnotesize
Note: $\uparrow$ indicates that a higher value is better, while $\downarrow$ indicates that a lower value is better.
The best result in each group is highlighted in bold.
\end{minipage}

\end{table*}

\section{Proofs}
\label{Appendix:proof}



In this section, we give detailed proofs of the theoretical results
stated in the main text. We begin by recalling two lemmas on Markov
blankets and m-separation in MAGs.

\begin{lemma}[Markov Blanket in MAGs~\cite{richardson2003markov,pellet2008finding}]
\label{lemma:app-MB-MAG}
Assuming faithfulness, in a MAG $\MAG$, the Markov blanket of a vertex $X$, denoted by $\MB(X, \MAG)$, consists of the parents, children, and parents of the children of $X$, together with the district of $X$ and the districts of the children of $X$, as well as the parents of all vertices in these districts.
Here, the \emph{district} of a vertex $V$ is defined as the set of vertices reachable from $V$ using only bi-directed edges.
\end{lemma}

\begin{lemma}[Theorem 1 in~\cite{xie2024local}]
\label{lemma:m-separated-xie2024local}
Let $\MAG$ be a MAG over the set of observed variables $\mathbf{O}$, and let $X$ be any vertex in $\mathbf{O}$.
For $\forall V \in \MB(X, \MAG)$, 
$X$ and $V$ are m-separated by a subset of $\vars[O]\setminus\{X, V\}$,  
if and only if they are m-separated by a subset of $\MB(X,\MAG)\setminus\{V\}$.
\end{lemma}

\subsection{Proof of Theorem 1}

\begin{proof}
Consider any $X\in\Pa(T,\ADMG)$.
Then $X\to T$ in the underlying ADMG.
By Assumption 1, there exists a dataset $\Data_i$ such that $T\notin\Iset_i$.
Since a hard intervention only removes incoming edges into intervened variables, the edge $X\to T$ is preserved in the post-intervention graph for $\Data_i$.
Hence, $X$ is adjacent to $T$ in $\MAG_i$, and by~\cref{lemma:app-MB-MAG}, $X\in\MB(T,\Data_i)$.

Similarly, for any $X\in\Ch(T,\ADMG)$, we have $T\to X$ in $\ADMG$.
By Assumption 1, there exists a dataset $\Data_j$ such that $X\notin\Iset_j$.
Thus, the edge $T\to X$ is preserved in the corresponding post-intervention graph, so $X$ is adjacent to $T$ in $\MAG_j$.
Again, by~\cref{lemma:app-MB-MAG}, $X\in\MB(T,\Data_j)$.

Therefore, every parent or child of $T$ in $\ADMG$ belongs to $\MB(T,\Data_i)$ for at least one dataset $\Data_i$, which implies
\[
\Pa(T,\ADMG)\cup\Ch(T,\ADMG)
\subseteq
\bigcup_{i=1}^m \MB(T,\Data_i).
\]
This completes the proof.
\end{proof}

\subsection{Proof of Theorem 2}

\begin{proof}
By~\cref{lemma:app-MB-MAG}, the Markov blanket of $T$ in $\Data_i$ coincides with its graphical Markov blanket in $\MAG_i$, i.e.,
\[
\MB(T,\Data_i)=\MB(T,\MAG_i).
\]
Since $\PAGi$ represents the Markov equivalence class of $\MAG_i$, they entail the same m-separation relations. Since $V\in\MB(T,\Data_i)$, applying~\cref{lemma:m-separated-xie2024local} to $\MAG_i$ gives
\[
\exists\,\mathbf{Z}\subseteq \mathbf{O}\setminus\{T,V\}
\text{ m-separates } T \text{ and } V
\Longleftrightarrow
\exists\,\mathbf{Z}'\subseteq \MB(T,\MAG_i)\setminus\{V\}
\text{ m-separates } T \text{ and } V.
\]
Substituting $\MB(T,\MAG_i)=\MB(T,\Data_i)$ proves the first claim.

For the adjacency claim, under the oracle setting, the local learner removes the edge between $T$ and $V$ in $\g[L]_i(T)$ if and only if there exists $\mathbf{Z}'\subseteq\MB(T,\Data_i)\setminus\{V\}$ that m-separates $T$ and $V$. By the first claim, this holds if and only if there exists $\mathbf{Z}\subseteq\mathbf{O}\setminus\{T,V\}$ that m-separates $T$ and $V$, which, by the maximality of $\MAG_i$, holds if and only if $T$ and $V$ are non-adjacent in $\MAG_i$. Since $\PAGi$ has the same adjacencies as $\MAG_i$, $T$ and $V$ are adjacent in $\g[L]_i(T)$ if and only if they are adjacent in $\PAGi$.
\end{proof}

\subsection{Proof of Theorem 3}

\begin{proof}
By Theorem 2, for any $V\in\MB(T,\Data_i)$, whether $T$ and $V$ can be m-separated over $\mathbf{O}\setminus\{T,V\}$ is completely determined by separating sets contained in $\MB(T,\Data_i)\setminus\{V\}$.
Hence, the adjacencies and non-adjacencies involving $T$ that are learned within $\MBplus(T,\Data_i)$ are consistent with those in $\MAG_i$. For any pair of variables $X$ and $Y$, $\Sep_i(X,Y)$ denotes the separating set recorded by the local learning procedure on dataset $\Data_i$. Moreover, $\g[L]_i(T)$ can be viewed as the PAG of the local MAG obtained by treating variables outside $\MBplus(T,\Data_i)$ as latent.
Hence, relative to $\MAG_i$, the local PAG cannot encode contradictory definite marks; in particular, an arrowhead at $X$, written $X\leftarrow\!\!*Y$, indicates that $X$ is not an ancestor of $Y$ in $\MAG_i$.

We first prove \textbf{V1}.
Suppose that $\g[L]_i(T)$ contains a V-structure
\[
X *\!\!\rightarrow T \leftarrow\!\!* Y .
\]
By construction, $X$ and $T$ are adjacent, $Y$ and $T$ are adjacent, and $X$ and $Y$ are non-adjacent in $\g[L]_i(T)$.
Moreover, the recorded separating set $\Sep_i(X,Y)$ satisfies
\[
T\notin \Sep_i(X,Y).
\]
By Theorem 2, the adjacencies $X$--$T$ and $Y$--$T$ are consistent with $\MAG_i$.
Moreover, since the recorded separating set $\Sep_i(X,Y)\subseteq\MBplus(T,\Data_i)$ m-separates $X$ and $Y$ in $\MAG_i$, $X$ and $Y$ are also non-adjacent in $\MAG_i$.
Since $X$ and $Y$ are non-adjacent and $T\notin\Sep_i(X,Y)$, the standard V-structure orientation criterion implies that $T$ is a collider on the unshielded triple $(X,T,Y)$ in $\MAG_i$, and hence in every MAG in the Markov equivalence class of $\MAG_i$.
Therefore, the V-structure
$X *\!\!\rightarrow T \leftarrow\!\!* Y$
appears in $\mathcal{P}_i$.

We next prove \textbf{V2}.
Suppose that $\g[L]_i(T)$ contains a V-structure
\[
T *\!\!\rightarrow X \leftarrow\!\!* Y .
\]
By construction, $T$ and $X$ are adjacent, $X$ and $Y$ are adjacent, while $T$ and $Y$ are non-adjacent in $\g[L]_i(T)$.
In addition, the recorded separating set $\Sep_i(T,Y)$ satisfies
\[
X\notin\Sep_i(T,Y).
\]
Again, by Theorem 2, the adjacency between $T$ and $X$ and the non-adjacency between $T$ and $Y$ are consistent with $\MAG_i$.
Thus, $T$ and $X$ are adjacent in $\MAG_i$, whereas $T$ and $Y$ are not adjacent in $\MAG_i$.

It remains to show that the adjacency between $X$ and $Y$ is also a true adjacency in $\MAG_i$.
Assume, for contradiction, that $X$ and $Y$ are not adjacent in $\MAG_i$.
Since $\MAG_i$ is maximal, there exists a set that m-separates $X$ and $Y$ in $\MAG_i$.
We now show that such a separating set can exist within $\MBplus(T,\Data_i)$.

Let $\operatorname{ArrColl}(X,\MAG_i)$ denote the set of vertices reachable from $X$ through arrow-collider paths~\cite{li2025local} in $\MAG_i$, and define
\[
\mathbf{Z}
=
\bigl\{\operatorname{ArrColl}(X,\MAG_i)
\cap
\An(\{X,Y\}, \MAG_i)\bigr\}\setminus\{X,Y\}.
\]
By the characterization of Markov blankets in MAGs in~\cref{lemma:app-MB-MAG}, and since $T *\!\!\rightarrow X$ is consistent with $\MAG_i$, the vertices in $\mathbf{Z}$ are contained in $\MBplus(T,\Data_i)$.
Hence,
\[
\mathbf{Z}\subseteq \MBplus(T,\Data_i).
\]

We claim that $\mathbf{Z}$ m-separates $X$ and $Y$ in $\MAG_i$.
Let
\[
\pi=\langle X=A_0,A_1,\ldots,A_n=Y\rangle
\]
be an arbitrary path between $X$ and $Y$ in $\MAG_i$.
We consider the following cases according to the first edge on $\pi$.

First, suppose that $\pi$ starts with an edge of the form
$X \leftarrow A_1$.
Then $A_1\in\mathbf{Z}$ and hence $\pi$ is blocked by $\mathbf{Z}$.

Second, suppose that $\pi$ starts with a bidirected edge
$X \leftrightarrow A_1$.
If every non-endpoint vertex on $\pi$ is a collider (in particular, if all edges on $\pi$ are bidirected), then, since $X$ and $Y$ are assumed to be non-adjacent in the maximal ancestral graph $\MAG_i$, not all non-endpoint vertices on $\pi$ can belong to $\An(\{X,Y\},\MAG_i)$; otherwise, $\pi$ would be an inducing path between $X$ and $Y$, contradicting maximality.
Thus, there exists a collider on $\pi$ that is not in $\An(\{X,Y\},\MAG_i)$, and this collider blocks $\pi$ with respect to $\mathbf{Z}$.
Otherwise, let $r$ be the largest index such that the subpath from $X$ to $A_r$ consists only of bidirected edges.
Then the next edge is either $A_r\to A_{r+1}$ or $A_r\leftarrow A_{r+1}$.
If the corresponding endpoint that appears as a non-collider on $\pi$ belongs to $\An(\{X,Y\},\MAG_i)$, then it lies in $\mathbf{Z}$ and blocks $\pi$.
If it does not belong to $\An(\{X,Y\},\MAG_i)$, we obtain a collider that is not in $\An(\{X,Y\},\MAG_i)$ as follows.
If the next edge is $A_r\to A_{r+1}$, the remaining subpath from $A_r$ to $Y$ cannot be directed, since $A_r$ would then be an ancestor of $Y$; hence its first collider is a descendant of $A_r$ and is therefore not in $\An(\{X,Y\},\MAG_i)$.
If the next edge is $A_r\leftarrow A_{r+1}$, then the collider $A_r$ is a child of $A_{r+1}$ and is therefore not in $\An(\{X,Y\},\MAG_i)$.
In either case, this collider has no descendant in $\mathbf{Z}$ and therefore blocks $\pi$.

Finally, suppose that $\pi$ starts with an edge of the form
$X\to A_1$.
Since $X\leftarrow\!\!*Y$ appears in $\g[L]_i(T)$, $X$ is not an ancestor of $Y$ in $\MAG_i$ by the clarification above.
Therefore, a path from $X$ to $Y$ starting with $X\to A_1$ cannot be fully directed from $X$ to $Y$; it must contain a collider.
Let $A_j$ be the collider nearest to $X$ on $\pi$.
By acyclicity, $A_j$ cannot be an ancestor of $X$.
It also cannot be an ancestor of $Y$; otherwise, since the subpath from $X$ to $A_j$ before the first collider is directed from $X$ to $A_j$, $X$ would be an ancestor of $Y$.
Hence,
\[
A_j\notin\An(\{X,Y\},\MAG_i).
\]
Therefore, $A_j$ has no descendant in $\mathbf{Z}$, and the path $\pi$ is blocked by $\mathbf{Z}$.

In all cases, the arbitrary path $\pi$ is blocked by $\mathbf{Z}$.
Therefore, $\mathbf{Z}$ m-separates $X$ and $Y$ in $\MAG_i$.

This contradicts the learned adjacency between $X$ and $Y$ in $\g[L]_i(T)$, since the local learner searches over subsets of $\MBplus(T,\Data_i)$ and would have removed the edge $X$--$Y$ if such a separating set existed.
Therefore, $X$ and $Y$ must be adjacent in $\MAG_i$.

Now $T$ and $Y$ are non-adjacent in $\MAG_i$, while both are adjacent to $X$.
Since $X\notin\Sep_i(T,Y)$, the standard collider-orientation criterion implies that $X$ is a collider on the triple $(T,X,Y)$ in $\MAG_i$, and hence in every MAG in the Markov equivalence class of $\MAG_i$.
Hence the V-structure
\[
T *\!\!\rightarrow X \leftarrow\!\!* Y
\]
appears in $\mathcal{P}_i$, which proves the forward direction.
For the reverse direction, suppose that $\mathcal{P}_i$, and hence $\MAG_i$, contains the V-structure
\[
T *\!\!\rightarrow X \leftarrow\!\!* Y .
\]
For the adjacent pairs $(T,X)$ and $(X,Y)$, there is no separating set over the full observed variable set, and hence no separating set within $\MBplus(T,\Data_i)$.
For the non-adjacent pair $(T,Y)$, there exists a separating set over the full observed variable set.
By Theorem 2, there exists a separating set
\[
\mathbf{S}\subseteq\MB(T,\Data_i)
\]
that m-separates $T$ and $Y$.
Moreover, $X\notin\mathbf{S}$; otherwise, conditioning on the collider $X$ would not separate $T$ and $Y$.
Thus, the same unshielded-collider information is available within the local learning region, and the V-structure
\[
T *\!\!\rightarrow X \leftarrow\!\!* Y
\]
is identified in $\g[L]_i(T)$.
This proves the reverse direction.
\end{proof}

\subsection{Proof of Lemma 1}

\begin{lemma}\label{lemma:non-intervened}
For any variable $X\in \vars[O]$, if there is an arrowhead at $X$ in $\g[L]_i$, 
then $X$ is not intervened upon in $\Data_i$.
\end{lemma}

\begin{proof}[Proof of~\cref{lemma:non-intervened}]
We prove the claim by contraposition.
Suppose that $X$ is intervened upon in $\Data_i$, i.e., $X\in\Iset_i$.
Under a hard intervention, all incoming edges into $X$ are removed in the post-intervention DAG $\DAG_i$.
Hence, after marginalizing out latent variables, no edge incident to $X$ in the corresponding MAG $\MAG_i$ can have an arrowhead at $X$.

Since $\g[L]_i$ contains only the information that is the same as $\MAG_i$, any arrowhead appearing in $\g[L]_i$ must be consistent with $\MAG_i$.
Therefore, if $X$ were intervened upon in $\Data_i$, $\g[L]_i$ could not contain an arrowhead at $X$.
By contraposition, the existence of an arrowhead at $X$ in $\g[L]_i$ implies that $X$ is not intervened upon in $\Data_i$.
\end{proof}

\begin{proof}
Since both $X$ and $Y$ have incident arrowheads in $\g[L]_j$, by~\cref{lemma:non-intervened}, neither $X$ nor $Y$ is intervened upon in $\Data_j$.
Thus, the separating set for $X$ and $Y$ identified from $\Data_j$ cannot be caused by a hard intervention removing incoming edges into $X$ or $Y$.

Assume, for contradiction, that $X$ and $Y$ are adjacent in the underlying true ADMG $\ADMG$.
Because $X$ and $Y$ are not intervened upon in $\Data_j$, any directed or bi-directed adjacency between them in $\ADMG$ is preserved in the post-intervention ADMG associated with $\Data_j$.
Consequently, $X$ and $Y$ must also be adjacent in the corresponding MAG $\MAG_j$, and hence no subset of $\mathbf{O}\setminus\{X,Y\}$ m-separates them in $\MAG_j$.
Under oracle CI tests, local learning from $\Data_j$ therefore cannot identify a separating set for $X$ and $Y$, which contradicts the assumption.

Therefore, $X$ and $Y$ are not adjacent in the true underlying ADMG $\ADMG$.
\end{proof}


\subsection{Proof of Theorem 4}

\begin{lemma}[Proposition~12 in~\cite{triantafillou2015constraint}]
\label{lemma:ADMG-MAG-inducing-path}
Let $\DAG=(\mathbf{O}\cup\mathbf{L},\mathbf{E})$ be a DAG over observed variables $\mathbf{O}$ and latent variables $\mathbf{L}$.
Let $\ADMG$ denote the ADMG obtained by the latent projection of $\DAG$ onto $\mathbf{O}$, and let $\MAG$ denote the corresponding MAG over $\mathbf{O}$.
Then, for any two distinct vertices $X,Y\in\mathbf{O}$, there is an inducing path between $X$ and $Y$ in $\ADMG$ if and only if $X$ and $Y$ are adjacent in $\MAG$.
\end{lemma}

\begin{proof}
Recall that the post-intervention ADMG $\ADMG_i$ is the latent projection of the post-intervention DAG $\DAG_i$, which is obtained from $\DAG$ by deleting all edges into variables in $\Iset_i$.
Since every directed path and every latent common cause in $\DAG_i$ is also present in $\DAG$, every edge of $\ADMG_i$ is also an edge of $\ADMG$ with the same endpoint marks.
Consequently, a collider on a path in $\ADMG_i$ is also a collider on that path in $\ADMG$, and an ancestor of a vertex in $\ADMG_i$ is also its ancestor in $\ADMG$.
In particular, every inducing path in $\ADMG_i$ is also an inducing path in $\ADMG$.
The converse need not hold: a vertex that is not an ancestor of another vertex in $\ADMG_i$ may be its ancestor in $\ADMG$, because the deleted edges may break directed paths.

We first consider the edges in $\g$.
By the integrating procedure, every edge $X-Y$ in $\g$ is inherited from some local structure $\g[L]_i$ in which $X$ and $Y$ are adjacent.
By Theorems~2 and~3, $\g[L]_i$ is locally consistent with $\PAGi$, so $X$ and $Y$ are adjacent in $\PAGi$, and hence in $\MAG_i$, since all MAGs in the Markov equivalence class share the same adjacencies.
By~\cref{lemma:ADMG-MAG-inducing-path}, there is an inducing path between $X$ and $Y$ in $\ADMG_i$, which is also an inducing path in $\ADMG$.
Hence, either $X$ and $Y$ are adjacent in $\ADMG$, or they are non-adjacent in $\ADMG$ and connected by an inducing path in $\ADMG$.

We next consider the definite marks in $\g$.
By the integrating procedure, every definite mark in $\g$ is inherited from some local structure $\g[L]_i$, and an edge whose endpoint receives a tail from one local structure and an arrowhead from another is removed.
By local consistency, a definite mark at $X$ on $X-Y$ inherited from $\g[L]_i$ is a definite mark in $\PAGi$, and hence coincides with the mark at $X$ on the edge between $X$ and $Y$ in $\MAG_i$, since the definite marks of $\PAGi$ are shared by all MAGs in the Markov equivalence class.
It therefore suffices to show that such a mark agrees with $\ADMG$.

Suppose first that the edge between $X$ and $Y$ in $\MAG_i$ has an arrowhead at $X$, i.e., $X$ is not an ancestor of $Y$ in $\ADMG_i$.
Let $\pi$ be an inducing path between $X$ and $Y$ in $\ADMG_i$.
If the edge of $\pi$ at $X$ had a tail at $X$, i.e., $X\to W$, then either $W=Y$, so that $X$ is an ancestor of $Y$, or $W$ is a collider on $\pi$ that is an ancestor of $X$ or $Y$, so that a directed cycle arises or $X$ is an ancestor of $Y$.
Both cases are impossible; hence, $\pi$ has an arrowhead at $X$, and $\pi$ is an inducing path in $\ADMG$ with an arrowhead at $X$.
Now suppose that $X$ and $Y$ are adjacent in $\ADMG$ but no edge between them has an arrowhead at $X$, i.e., $X\to Y$ is the only edge between them in $\ADMG$.
If $Y\notin\Iset_i$, this edge is preserved in $\ADMG_i$, so $X$ is an ancestor of $Y$ in $\ADMG_i$, a contradiction.
If $Y\in\Iset_i$, then $Y$ has no incoming edges in $\DAG_i$, so every edge at $Y$ in $\MAG_i$ has a tail at $Y$; in particular, $Y$ is an ancestor of $X$ in $\ADMG_i$, and hence in $\ADMG$, which together with $X\to Y$ forms a directed cycle.
Hence, some edge between $X$ and $Y$ in $\ADMG$ has an arrowhead at $X$.

Suppose next that the mark at $X$ is a tail.
In Phase~I, R0, R2, and R3 introduce only arrowheads, so every tail in $\g[L]_i$ is introduced by R1.
By the argument in Appendix~F, the corresponding endpoint in $\ADMG$ is a tail.

Therefore, for every edge $X-Y$ in $\g$, if $X$ and $Y$ are adjacent in $\ADMG$, the definite endpoint marks agree with the corresponding marks of an edge between $X$ and $Y$ in $\ADMG$; otherwise, $X$ and $Y$ are connected by an inducing path in $\ADMG$, and the definite endpoint marks agree with the endpoint marks of that inducing path.
\end{proof}

\subsection{Proof of Theorem 5}

\begin{proof}
With oracle conditional independence tests, the Markov blankets and the local structures learned from each dataset are correct relative to $\PAGi$.
Thus, for each dataset $\Data_i$, the local structure $\g[L]_i$ obtained by the single-dataset local learning step is locally consistent with the corresponding PAG $\PAGi$.

In each integration step, \method applies the integrating procedure in Definition 1 to the collection of locally consistent structures.
By Theorem 4, the resulting integrated graph is consistent with the underlying true ADMG $\ADMG$:  the definite endpoint marks of every remaining edge agree with $\ADMG$ in the sense of Theorem~4, and every remaining edge is either a true adjacency in $\ADMG$ or arises from an inducing path in $\ADMG$.
Moreover, by \cref{prop:global-orientation-rule}, every orientation subsequently made by \textsc{Orient}$\g$ is sound with respect to $\ADMG$.

The recursive step of \method only repeats the same operations---local learning, structure integration, and orientation---on additional variables selected during the search.
Since each newly learned local structure is sound under oracle conditional independence tests, each subsequent integration step preserves consistency by Theorem 4, and each orientation step preserves consistency by \cref{prop:global-orientation-rule}, consistency is maintained throughout the recursion.
Because the variable set $\mathbf{O}$ is finite, the recursive procedure terminates after finitely many steps.

Therefore, the final local structure output by \method around $T$ is consistent with the underlying true ADMG $\ADMG$ in the sense of Theorem 4.
\end{proof}

\section{Discussion of Orientation Rules on Local Structure $\g[L]_i(T)$ in Phase I}
\label{app:orientation}

In the absence of selection bias, FCI first orients unshielded
colliders using R0 and then propagates orientations in the PAG
using R1--R4 and R8--R10~\cite{zhang2008completeness}.
Rules R5--R7 are needed only when selection bias is present.
In Phase~I of \method{}, however, we restrict orientation
propagation in each local graph $\g[L]_i(T)$ to R1--R3.
We later integrate these local graphs across interventional datasets
and interpret the resulting endpoint marks with respect to the
underlying ADMG $\ADMG$.
As the following remark illustrates, a tail in a dataset-specific
PAG can correctly encode an ancestral relation and still disagree
with the corresponding endpoint mark in $\ADMG$.


\begin{remark}
\textbf{Compatibility of endpoint marks with the underlying ADMG.}
Consider an edge between $X$ and $Y$ in the post-intervention PAG
$\PAGi$. An arrowhead at $X$ means that $X$ is not an ancestor of
$Y$ in the $i$-th interventional regime. Any inducing path that
represents this adjacency in $\ADMG_i$ must therefore enter $X$,
because an inducing path leaving $X$ would make $X$ an ancestor
of $Y$~\cite{zhang2008causal}. Restoring the edges removed by the
intervention preserves this path and its arrowhead at $X$ in $\ADMG$.
A tail at $X$ means that $X$ is an ancestor of $Y$, but ancestry
alone does not determine the mark on the edge between them in $\ADMG$.
For example, suppose that $\ADMG$ contains both the directed path
$X\to W\to Y$ and the bidirected edge $X\leftrightarrow Y$.
The path through $W$ makes $X$ an ancestor of $Y$, yet the edge
$X\leftrightarrow Y$ has an arrowhead at $X$.
Thus, when a Phase~I rule introduces a tail, we must show that the
rule justifies that tail on the corresponding edge or inducing path
in $\ADMG$.
\end{remark}

With this interpretation of endpoint marks in mind, we first explain
why R1--R3 are suitable for Phase~I and then discuss why we omit R4
and R8--R10.

\textbf{Rules R1--R3.}
For R2 and R3, compatibility with $\ADMG$ follows from the preceding
remark because both rules introduce only arrowheads. It remains to
show that the tail introduced by R1 agrees with the corresponding
endpoint mark on an edge or inducing path in $\ADMG$.

Suppose that the local graph $\g[L]_i(T)$ contains
$X *\!\!\rightarrow Y \circ\!\!-\!\!* Z$, where $X$ and $Z$ are
nonadjacent and $Y\in\mathrm{Sep}_i(X,Z)$. R1 then orients $Y\to Z$.
Let $S=\MBplus(T,\Data_i)$ be the set of variables used to learn
this local graph. In the MAG over $S$ corresponding to $\DAG_i$,
the edge $Y\to Z$ is \emph{visible} because $X$ is nonadjacent to
$Z$ and the edge between $X$ and $Y$ has an arrowhead at $Y$.
By~\cite[Definition~8 and Lemma~9]{zhang2008causal}, no inducing
path between $Y$ and $Z$ in $\DAG_i$ can enter $Y$ when the
variables outside $S$ are treated as latent. In particular, this
rules out an inducing path entering $Y$ relative to the original
latent set $\mathbf{L}$, since $\mathbf{L}\subseteq\mathbf{V}\setminus S$.

Now consider an adjacency between $Y$ and $Z$ retained from Phase~I.
If $Y$ and $Z$ are adjacent in $\ADMG$, their edge persists in
$\ADMG_i$: the arrowhead at $Y$ on the $X$--$Y$ edge implies that
$Y$ was not intervened upon, and the fact that $Y$ is an ancestor
of $Z$ in this regime implies that $Z$ was not intervened upon
either. By visibility, this edge must have a tail at $Y$.
If $Y$ and $Z$ are nonadjacent in $\ADMG$, their adjacency in
$\MAGi$ corresponds to an inducing path in $\ADMG_i$. By the same
visibility argument, this path leaves $Y$ and retains its tail at
$Y$ in $\ADMG$. Thus, in both cases, the tail assigned by R1 agrees
with the corresponding endpoint mark in $\ADMG$.

\textbf{Rules R4 and R8--R10.}
R4 uses a discriminating path to determine whether a shielded
triple is a collider and can introduce a tail in the noncollider
case. R8--R10 use directed or potentially directed paths to orient
an edge $A\circ\!\to B$ as $A\to B$. In the corresponding MAG,
such a tail indicates that $A$ is an ancestor of $B$. As discussed
above, this ancestry can coexist with a bidirected edge in $\ADMG$.

The following example illustrates how this leads to a conflicting
endpoint mark under R4.

\textbf{A counterexample for R4.}
Consider an observational dataset $\Data_i$ generated from the
four-variable ADMG with edges $X\to W$, $V\to W$, $W\to Y$, and
$V\leftrightarrow Y$. Take $V$ as the target, so that
$\MBplus(V,\Data_i)=\{X,W,V,Y\}$.
Since $X$ and $V$ are marginally independent, R0 identifies the
unshielded collider $X *\!\to W \leftarrow\!* V$.
Moreover, $X$ and $Y$ are separated by $\{W,V\}$. R1 therefore
orients $W\to Y$, and R2 places an arrowhead at $Y$ on the
$V$--$Y$ edge, leaving $V\circ\!\to Y$.
At this point, $\langle X,W,V,Y\rangle$ is a discriminating path
for $V$: $X$ and $Y$ are nonadjacent, and $W$ is both a collider
on the path and a parent of $Y$. Since $V\in\mathrm{Sep}_i(X,Y)$,
R4 orients $V\circ\!\to Y$ as $V\to Y$.
The resulting tail correctly indicates that $V$ is an ancestor of
$Y$ through $V\to W\to Y$, yet the edge $V\leftrightarrow Y$ in
$\ADMG$ has an arrowhead at $V$.

In summary, R1--R3 preserve endpoint compatibility with $\ADMG$
on the edges retained in Phase~I. For R4 and R8--R10, the ancestral
relation encoded by a tail in the PAG does not by itself guarantee
that the corresponding endpoint in $\ADMG$ is also a tail, as the
R4 counterexample illustrates. We therefore use R0 to orient
unshielded colliders and restrict subsequent orientation propagation
to R1--R3.

\section{Discussion of Orientation Rules on Integrated Graph $\g$ in Phase II}
\label{app:orientation-integrated}

After multi-local-structure integration, the integrated graph $\g$ may still contain unresolved circle marks.
In Phase II, \textsc{Orient$\g$} orients these marks using only a restricted version of R1 and excludes R2--R4 and R8--R10.
This choice is due to the fact that the marks in $\g$ are learned from different datasets, and not every rule remains compatible with the underlying ADMG $\ADMG$ when its premises come from different datasets.
As the following remark illustrates, marks learned from different datasets can each be compatible with $\ADMG$ and still imply ancestral relations that do not hold simultaneously.

\begin{remark}
\textbf{Compatibility of marks learned from different datasets.}
Each mark in $\g$ is learned from some dataset $\Data_i$ and describes the ancestral relations in the $i$-th interventional regime, that is, in $\ADMG_i$.
An arrowhead at $X$ on the edge between $X$ and $Y$ means that $X$ is not an ancestor of $Y$ in $\ADMG_i$, and a tail at $X$ means that $X$ is an ancestor of $Y$ in $\ADMG_i$.
Since interventions remove edges, these ancestral relations may differ across regimes.
For example, suppose that $\ADMG$ contains the directed path $D\to B\to E$ and the bidirected edge $D\leftrightarrow E$.
In an observational dataset, $D$ is an ancestor of $E$ through $B$, whereas after an intervention on $B$, $D$ is no longer an ancestor of $E$, and the PAG of that dataset contains $D\leftrightarrow E$.
Each of these marks is compatible with $\ADMG$ on its own, but the ancestral relations they imply belong to different regimes and do not hold simultaneously.
Thus, when a Phase~II rule combines several marks, or a mark with a separating set, we must ensure that they are learned from the same dataset, so that they refer to the same post-intervention ADMG.
\end{remark}
\begin{figure*}[h]
\centering
\resizebox{0.98\textwidth}{!}{
\begin{tikzpicture}[
    scale=0.8,
    every node/.style={font=\small},
    obs/.style={
        circle, draw=black, fill=white,
        line width=0.8pt,
        minimum size=4.5mm,
        inner sep=0pt
    },
    target/.style={
        circle, draw=black, fill=red!20,
        line width=0.9pt,
        minimum size=4.5mm,
        inner sep=0pt
    },
    edge/.style={black, line width=0.75pt},
    edgehighlight/.style={red!75!black, line width=1.2pt},
    sep/.style={dashed, gray!70, line width=0.8pt},
    subtitle/.style={font=\small}
]

\begin{scope}[shift={(0,0)}]
\node[obs]    (AA) at (0,1.2)   {$A$};
\node[obs]    (AC) at (1.4,2.0) {$C$};
\node[obs]    (AD) at (1.4,0.4) {$D$};
\node[target] (AB) at (2.8,1.2) {$B$};
\node[obs]    (AE) at (4.2,1.2) {$E$};
\draw[edge,-arcsq] (AA)--(AC);
\draw[edge,-arcsq] (AA)--(AD);
\draw[edge,-arcsq] (AC)--(AB);
\draw[edge,-arcsq] (AD)--(AB);
\draw[edge,-arcsq] (AB)--(AE);
\draw[edge,arcsq-arcsq] (AD)--(AE);
\node[subtitle] at (2.1,-0.5)
{\textbf{(a)} The underlying ADMG $\ADMG$};
\end{scope}

\draw[sep] (5.2,-1.0)--(5.2,3.3);

\begin{scope}[shift={(6.1,0)}]
\node[obs]    (BA) at (0,1.2)   {$A$};
\node[obs]    (BC) at (1.4,2.0) {$C$};
\node[obs]    (BD) at (1.4,0.4) {$D$};
\node[target] (BB) at (2.8,1.2) {$B$};
\node[obs]    (BE) at (4.2,1.2) {$E$};
\draw[edge,circle-arcsq] (BC)--(BB);
\draw[edge,circle-arcsq] (BD)--(BB);
\draw[edge,-arcsq] (BB)--(BE);
\draw[edge,circle-arcsq] (BA) to[out=60,in=120] (BE);
\node[subtitle] at (2.1,-0.5)
{\textbf{(b)} $\g[L]_1(B)$};
\end{scope}

\draw[sep] (11.3,-1.0)--(11.3,3.3);

\begin{scope}[shift={(12.2,0)}]
\node[obs]    (CA) at (0,1.2)   {$A$};
\node[obs]    (CC) at (1.4,2.0) {$C$};
\node[obs]    (CD) at (1.4,0.4) {$D$};
\node[target] (CB) at (2.8,1.2) {$B$};
\node[obs]    (CE) at (4.2,1.2) {$E$};
\draw[edge,circle-arcsq] (CA)--(CD);
\draw[edge,arcsq-arcsq] (CD)--(CE);
\draw[edge,circle-arcsq] (CB)--(CE);
\node[subtitle] at (2.1,-0.5)
{\textbf{(c)} $\g[L]_2(B)$};
\end{scope}

\draw[sep] (17.4,-1.0)--(17.4,3.3);

\begin{scope}[shift={(18.3,0)}]
\node[obs]    (DA) at (0,1.2)   {$A$};
\node[obs]    (DC) at (1.4,2.0) {$C$};
\node[obs]    (DD) at (1.4,0.4) {$D$};
\node[target] (DB) at (2.8,1.2) {$B$};
\node[obs]    (DE) at (4.2,1.2) {$E$};
\draw[edge,circle-arcsq] (DC)--(DB);
\draw[edgehighlight,arcsq-arcsq] (DD)--(DB);
\draw[edge,-arcsq] (DB)--(DE);
\draw[edge,arcsq-arcsq] (DD)--(DE);
\draw[edge,circle-arcsq] (DA) to[out=60,in=120] (DE);
\node[subtitle] at (2.1,-0.5)
{\textbf{(d)} Integrated $\g$};
\end{scope}

\end{tikzpicture}
}
\caption{
Illustration of the limitation of applying R2 to an integrated graph.
\textbf{(a)} The underlying ADMG $\ADMG$.
\textbf{(b)--(c)} Local structures learned for $B$ from two datasets with intervention targets $\Iset_1=\emptyset$ and $\Iset_2=\{B\}$, respectively.
\textbf{(d)} Applying R2 to the integrated graph $\g$ adds an arrowhead at $D$ on the edge between $D$ and $B$, yielding $D\leftrightarrow B$, which is inconsistent with $D\rightarrow B$ in the underlying ADMG $\ADMG$.
The critical edge is highlighted in red.}
\label{fig:global-r2-counterexample}
\end{figure*}
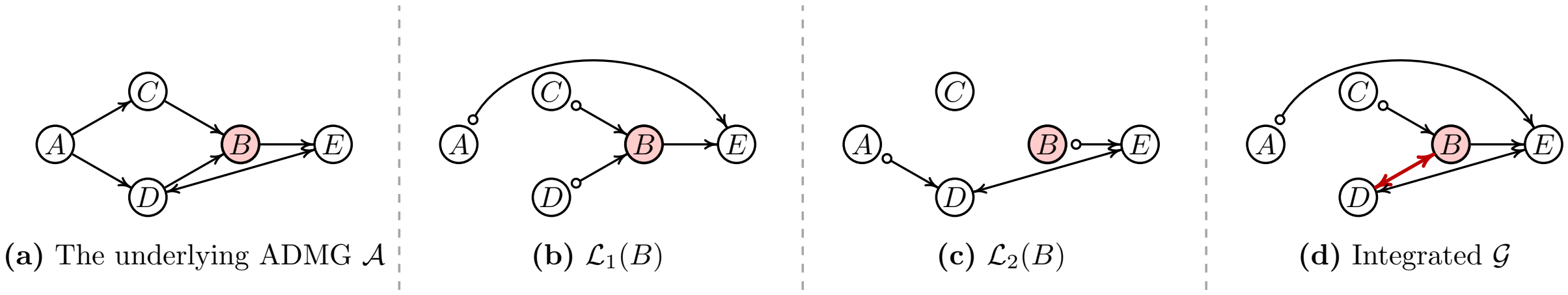

With this requirement in mind, we first explain how R1 is restricted to make it suitable for Phase~II and then discuss why we exclude R2--R4 and R8--R10.

\textbf{Rule R1 on $\g$.}
The original R1 does not meet this requirement, since the arrowhead and the separating set it uses may be learned from different datasets.
We therefore restrict R1 as follows.
For each dataset $\Data_i$, let $\mathbf{SepSets}_i$ denote the separating sets recorded during local learning, and let $\Sep_i(X,Y)$ denote the recorded separating set for $X$ and $Y$, if it exists; since conditioning sets are searched in increasing size, $\Sep_i(X,Y)$ is minimal.
Given an unshielded triple $\alpha *\!\!\rightarrow \beta \circ\!\!-\!\!\ast \gamma$ in $\g$, if there exists a dataset $\Data_i$ such that $\beta\in\Sep_i(\alpha,\gamma)$ and $\alpha *\!\!\rightarrow \beta$ is learned from $\Data_i$, R1 orients the triple as $\alpha *\!\!\rightarrow \beta \rightarrow \gamma$.
\textsc{Orient$\g$} repeatedly applies this rule until no further orientation can be made, as summarized in Algorithm~\ref{alg:orientg}.
Under this restriction, every tail introduced by R1 is compatible with $\ADMG$, as the following proposition shows.

\begin{algorithm}[h]
\caption{\textsc{Orient$\g$}: Orientation of $\g$}
\label{alg:orientg}
\begin{algorithmic}[1]
\REQUIRE Integrated graph $\g$;
local structures learned from $\Data_1,\dots,\Data_m$;
separating sets $\mathbf{SepSets}$

\REPEAT
    \STATE $\mathrm{updated}\leftarrow\mathrm{false}$

    \FOR{each unshielded triple $\alpha *\!\!\rightarrow\beta\circ\!\!-\!\!\ast\gamma$ in $\g$}

        \IF{$\exists i$ such that $\beta\in\Sep_i(\alpha,\gamma)$
        and $\alpha *\!\!\rightarrow\beta$ is learned from $\Data_i$}
            \STATE Orient as
            $\alpha *\!\!\rightarrow\beta\rightarrow\gamma$

            \STATE $\mathrm{updated}\leftarrow\mathrm{true}$

        \ENDIF
    \ENDFOR

\UNTIL{$\mathrm{updated}=\mathrm{false}$}

\STATE \textbf{return} $\g$
\end{algorithmic}
\end{algorithm}

\begin{proposition}
\label{prop:global-orientation-rule}
Under oracle conditional independence tests, every orientation made by \textsc{Orient$\g$} is sound with respect to $\ADMG$.
\end{proposition}

\begin{proof}
Consider an orientation made on an unshielded triple $\alpha *\!\!\rightarrow \beta \circ\!\!-\!\!\ast \gamma$, and let $\Data_i$ be a dataset such that $\beta\in\Sep_i(\alpha,\gamma)$ and $\alpha *\!\!\rightarrow \beta$ is learned from $\Data_i$.
Then $\beta$ is not an ancestor of $\alpha$ in $\ADMG_i$, so any inducing path $\pi$ between $\alpha$ and $\beta$ in $\ADMG_i$ has an arrowhead at $\beta$~\cite{zhang2008causal}, and $\beta\notin\Iset_i$ by~\cref{lemma:non-intervened}.
Since $\Sep_i(\alpha,\gamma)$ is minimal, each of its vertices is an ancestor of $\alpha$ or $\gamma$ in $\ADMG_i$; hence $\beta$ is an ancestor of $\gamma$ in $\ADMG_i$, and $\gamma\notin\Iset_i$.

Suppose that $\ADMG$ contained an edge between $\beta$ and $\gamma$ with an arrowhead at $\beta$.
Since $\beta,\gamma\notin\Iset_i$, this edge is also in $\ADMG_i$.
Concatenating $\pi$ with this edge yields a path between $\alpha$ and $\gamma$ on which every non-endpoint vertex is a collider; $\beta$ belongs to $\Sep_i(\alpha,\gamma)$, and every other collider is an ancestor of $\alpha$ or $\beta$, and hence of $\alpha$ or $\gamma$.
Thus $\alpha$ and $\gamma$ are m-connected given $\Sep_i(\alpha,\gamma)$ in $\ADMG_i$~\cite{richardson2002ancestral}, contradicting the separation.
Hence no edge between $\beta$ and $\gamma$ in $\ADMG$ has an arrowhead at $\beta$, and since $\beta$ is an ancestor of $\gamma$, the orientation $\beta\rightarrow\gamma$ is consistent with $\ADMG$.
\end{proof}
Having established that the restricted R1 is applicable in Phase~II, we next discuss why the remaining rules are excluded. R4 and R8--R10 remain excluded in Phase~II, since, as discussed in~\cref{app:orientation}, they may introduce tails that conflict with $\ADMG$ even within a single dataset. In contrast, R2 and R3 require separate discussion, as shown below.

\textbf{Rules R2 and R3.}
Unlike R4 and R8--R10, R2 and R3 introduce only arrowheads and are therefore safe within a single dataset.
In $\g$, however, the marks they combine may be learned from different datasets, in which the ancestral relations among the variables differ.
Applying R2 or R3 to $\g$ thus treats ancestral relations from different datasets as if they held jointly, and may introduce arrowheads that conflict with $\ADMG$, as the following counterexamples show for R2 and R3.

\textbf{A counterexample for R2.}
Consider the underlying ADMG in~\cref{fig:global-r2-counterexample}(a), target $B$, and two datasets with $\Iset_1=\emptyset$ and $\Iset_2=\{B\}$.
In $\Data_1$, which is observational, the directed path $D\rightarrow B\rightarrow E$ is preserved, and the local structure $\g[L]_1(B)$ contains $B\rightarrow E$.
In $\Data_2$, the intervention on $B$ removes $D\rightarrow B$ and breaks the directed path $D\rightarrow B\rightarrow E$, so $D$ is no longer an ancestor of $E$, and $\g[L]_2(B)$ contains $D\leftrightarrow E$.
After integration, $\g$ contains $B\rightarrow E\leftrightarrow D$ with a circle at $D$ on the edge between $D$ and $B$, which satisfies the premise of R2.
R2 would then add an arrowhead at $D$ on this edge, yielding $D\leftrightarrow B$ and contradicting $D\rightarrow B$ in $\ADMG$.
The conflict arises because the non-ancestral relation between $D$ and $E$ obtained after intervening on $B$ is combined with the directed relation $B\rightarrow E$ from the observational environment, although the two do not hold jointly.

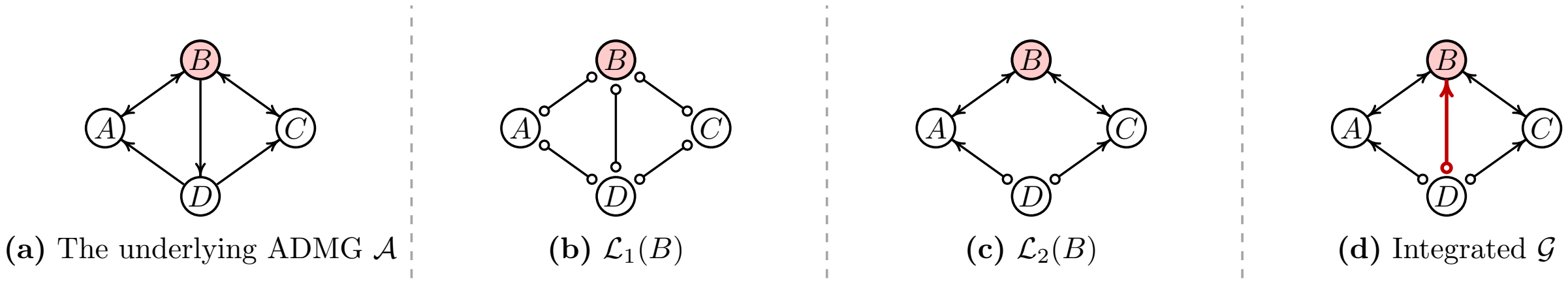
\begin{figure*}[h]
\centering
\resizebox{0.98\textwidth}{!}{
\begin{tikzpicture}[
    scale=0.8,
    every node/.style={font=\small},
    obs/.style={
        circle, draw=black, fill=white,
        line width=0.8pt,
        minimum size=4.5mm,
        inner sep=0pt
    },
    target/.style={
        circle, draw=black, fill=red!20,
        line width=0.9pt,
        minimum size=4.5mm,
        inner sep=0pt
    },
    edge/.style={black, line width=0.75pt},
    edgehighlight/.style={red!75!black, line width=1.2pt},
    sep/.style={dashed, gray!70, line width=0.8pt},
    subtitle/.style={font=\small}
]

\begin{scope}[shift={(0,0)}]
\node[obs]    (AA) at (0.7,1.2) {$A$};
\node[target] (AB) at (2.1,2.2) {$B$};
\node[obs]    (AC) at (3.5,1.2) {$C$};
\node[obs]    (AD) at (2.1,0.2) {$D$};
\draw[edge,arcsq-arcsq] (AA)--(AB);
\draw[edge,arcsq-arcsq] (AB)--(AC);
\draw[edge,-arcsq] (AB)--(AD);
\draw[edge,-arcsq] (AD)--(AA);
\draw[edge,-arcsq] (AD)--(AC);
\node[subtitle] at (2.1,-0.6)
{\textbf{(a)} The underlying ADMG $\ADMG$};
\end{scope}

\draw[sep] (5.2,-1.0)--(5.2,3.0);

\begin{scope}[shift={(6.1,0)}]
\node[obs]    (BA) at (0.7,1.2) {$A$};
\node[target] (BB) at (2.1,2.2) {$B$};
\node[obs]    (BC) at (3.5,1.2) {$C$};
\node[obs]    (BD) at (2.1,0.2) {$D$};
\draw[edge,circle-circle] (BA)--(BB);
\draw[edge,circle-circle] (BB)--(BC);
\draw[edge,circle-circle] (BB)--(BD);
\draw[edge,circle-circle] (BD)--(BA);
\draw[edge,circle-circle] (BD)--(BC);
\node[subtitle] at (2.1,-0.6)
{\textbf{(b)} $\g[L]_1(B)$};
\end{scope}

\draw[sep] (11.3,-1.0)--(11.3,3.0);

\begin{scope}[shift={(12.2,0)}]
\node[obs]    (CA) at (0.7,1.2) {$A$};
\node[target] (CB) at (2.1,2.2) {$B$};
\node[obs]    (CC) at (3.5,1.2) {$C$};
\node[obs]    (CD) at (2.1,0.2) {$D$};
\draw[edge,arcsq-arcsq] (CA)--(CB);
\draw[edge,arcsq-arcsq] (CB)--(CC);
\draw[edge,circle-arcsq] (CD)--(CA);
\draw[edge,circle-arcsq] (CD)--(CC);
\node[subtitle] at (2.1,-0.6)
{\textbf{(c)} $\g[L]_2(B)$};
\end{scope}

\draw[sep] (17.4,-1.0)--(17.4,3.0);

\begin{scope}[shift={(18.3,0)}]
\node[obs]    (DA) at (0.7,1.2) {$A$};
\node[target] (DB) at (2.1,2.2) {$B$};
\node[obs]    (DC) at (3.5,1.2) {$C$};
\node[obs]    (DD) at (2.1,0.2) {$D$};
\draw[edge,arcsq-arcsq] (DA)--(DB);
\draw[edge,arcsq-arcsq] (DB)--(DC);
\draw[edge,circle-arcsq] (DD)--(DA);
\draw[edge,circle-arcsq] (DD)--(DC);
\draw[edgehighlight, circle-arcsq, shorten <=-3pt] (DD)--(DB);
\node[subtitle] at (2.1,-0.6)
{\textbf{(d)} Integrated $\g$};
\end{scope}

\end{tikzpicture}
}
\caption{
Illustration of the limitation of applying R3 to an integrated graph.
\textbf{(a)} The underlying ADMG $\ADMG$.
\textbf{(b)--(c)} Local structures learned for $B$ from two datasets with intervention targets $\Iset_1=\emptyset$ and $\Iset_2=\{D\}$, respectively.
\textbf{(d)} Applying R3 to the integrated graph $\g$ adds an arrowhead at $B$ on the edge between $D$ and $B$, yielding $D\circ\!\rightarrow B$, which is inconsistent with $B\rightarrow D$ in the underlying ADMG $\ADMG$.
The critical edge is highlighted in red.}
\label{fig:global-r3-counterexample}
\end{figure*}

\textbf{A counterexample for R3.}
Consider the underlying ADMG in~\cref{fig:global-r3-counterexample}(a), target $B$, and two datasets with $\Iset_1=\emptyset$ and $\Iset_2=\{D\}$.
In $\Data_1$, which is observational, $B$ is an ancestor of $A$ and $C$ through $D$, so no arrowhead at $B$ is identified, and the local structure $\g[L]_1(B)$ contains $B\circ\!-\!\circ D$.
In $\Data_2$, the intervention on $D$ removes $B\rightarrow D$, so $B$ is no longer an ancestor of $A$ or $C$, and $\g[L]_2(B)$ contains the collider $A\leftrightarrow B\leftrightarrow C$ together with $D\circ\!\rightarrow A$ and $D\circ\!\rightarrow C$.
Since $D$ has no arrowhead in $\g[L]_2(B)$, Lemma~1 does not remove the edge between $B$ and $D$.
After integration, $\g$ contains $A\leftrightarrow B\leftrightarrow C$ with $A$ and $C$ nonadjacent, $D\circ\!\rightarrow A$, $D\circ\!\rightarrow C$, and $B\circ\!-\!\circ D$, which satisfies the premise of R3.
R3 would then add an arrowhead at $B$ on the edge between $D$ and $B$, contradicting $B\rightarrow D$ in $\ADMG$.
The conflict arises because the collider at $B$ obtained after intervening on $D$ is combined with the edge $B\circ\!-\!\circ D$ from the observational environment, in which $B$ is an ancestor of $D$, although the two do not hold jointly.

In summary, the restricted R1 produces only marks that are compatible with the underlying ADMG, whereas R2--R4 and R8--R10 may introduce conflicting marks on $\g$. We therefore restrict \textsc{Orient$\g$} to the restricted R1.

\section{Effect of Early Stopping with Rule $\mathcal{R}3$}

Some methods for learning local causal structure from a single
observational dataset use graphical criteria to decide when to stop
the search. For example, the $\mathcal{R}3$ rule of MMB-by-MMB
allows the search to stop before all candidate variables have been
explored~\cite[Theorem~3]{xie2024local}.
In our setting with multiple interventional datasets, further
exploration can still reveal endpoint marks around the target,
either directly in newly learned local structures or by providing
the separating sets and endpoint marks needed by \textsc{Orient$\g$}.
For this reason, \method{} does not use this early stopping rule.
The following two examples illustrate what can be missed when the
rule is applied by each dataset to its own local graph $\g[L]_i(T)$ or to the
integrated graph $\g$.

\begin{itemize}
\item \noindent\textbf{Early stopping based on a single local graph $\g[L]_i(T)$.}
Consider the counterexample in~\cref{fig:r3-single-dataset-counterexample}(a), where the underlying ADMG contains the directed edges $A\rightarrow C$, $B\rightarrow C$, $C\rightarrow D$, $D\rightarrow T$, $T\rightarrow E$, and $A\rightarrow E$, with target variable $T$. Two datasets $\Data_1$ and $\Data_2$ are generated under intervention-target sets $\Iset_1=\emptyset$ and $\Iset_2=\{T\}$, respectively. Suppose that each dataset stops its own search once its local graph satisfies the $\mathcal{R}3$ stopping condition. In $\Data_2$, the intervention on $T$ removes $D\rightarrow T$, so $\g[L]_2(T)$ contains only $A\circ\!\rightarrow E$ and $T\circ\!\rightarrow E$, and the $\mathcal{R}3$ stopping condition is satisfied after learning $\g[L]_2(T)$. $\Data_1$ continues and processes $D$ and $C$, after which its $\mathcal{R}3$ stopping condition is also satisfied. This results in the integrated graph $\g$ shown in~\cref{fig:r3-single-dataset-counterexample}(b), where the edge $T\circ\!\rightarrow E$ retains a circle mark at $T$. Although $\g$ contains $D\rightarrow T\circ\!\rightarrow E$, the edge $D\rightarrow T$ is obtained by \textsc{Orient$\g$} rather than learned from $\Data_1$, so \textsc{Orient$\g$} cannot orient $T\circ\!\rightarrow E$. Without the $\mathcal{R}3$ stopping rule, $\Data_1$ also processes $A$, with $\mathrm{MB}^{+}(A,\Data_1)=\{A,B,C,E,T\}$. Since $D$ lies outside this set, the local structure $\g[L]_1(A)$ in~\cref{fig:r3-single-dataset-counterexample}(c) contains $C\rightarrow T$, oriented by R1 from $B\circ\!\rightarrow C$, and then $T\rightarrow E$, oriented by R1 from $C\rightarrow T$ with $T\in\Sep_1(C,E)$. This yields the integrated graph shown in~\cref{fig:r3-single-dataset-counterexample}(d).

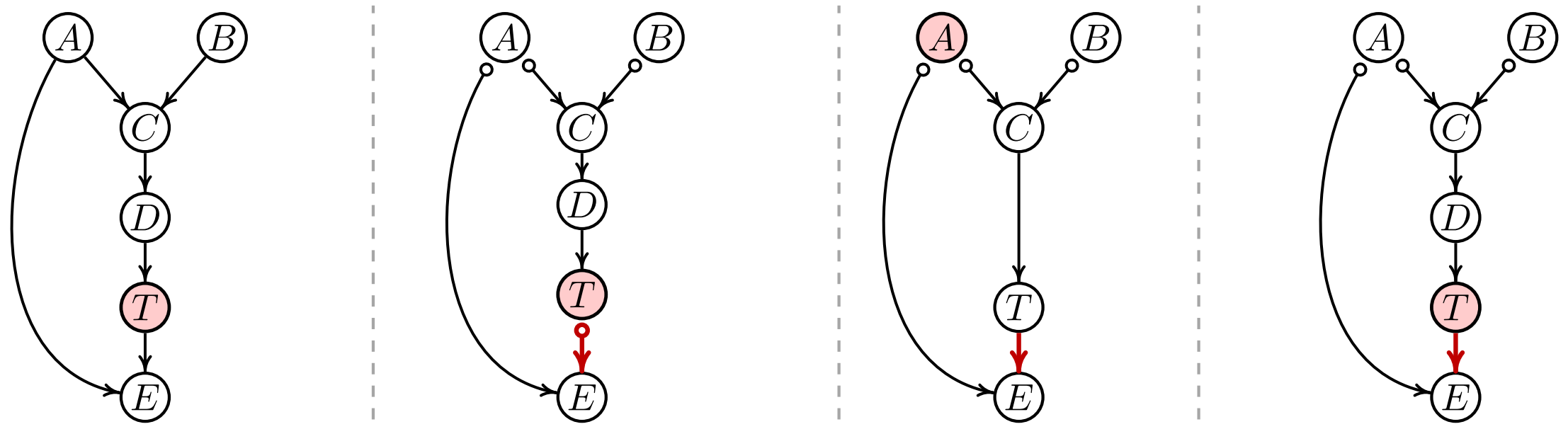
\begin{figure}[H]
\centering
\begin{tikzpicture}[
    scale=0.6,
    every node/.style={font=\small},
    obs/.style={circle, draw=black, fill=white, line width=0.8pt, minimum size=4.5mm, inner sep=0pt},
    target/.style={circle, draw=black, fill=red!20, line width=0.9pt, minimum size=4.5mm, inner sep=0pt},
    edge/.style={black, line width=0.75pt},
    edgehighlight/.style={red!75!black, line width=1.2pt},
    sep/.style={dashed, gray!70, line width=0.8pt},
    subtitle/.style={font=\footnotesize}
]

\begin{scope}[shift={(0,0)}]
    \node[obs   ] (A) at (0,5.6)   {$A$};
    \node[obs   ] (B) at (2.4,5.6) {$B$};
    \node[obs   ] (C) at (1.2,4.2) {$C$};
    \node[obs   ] (D) at (1.2,2.8) {$D$};
    \node[target] (T) at (1.2,1.4) {$T$};
    \node[obs   ] (E) at (1.2,0)   {$E$};

    \draw[edge, -arcsq] (A)--(C);
    \draw[edge, -arcsq] (B)--(C);
    \draw[edge, -arcsq] (C)--(D);
    \draw[edge, -arcsq] (D)--(T);
    \draw[edge, -arcsq] (T)--(E);
    \draw[edge, -arcsq] (A) to[out=-120,in=170] (E);

    \node[subtitle] at (1.2,-0.9) {\textbf{(a)} The underlying ADMG $\ADMG$};
\end{scope}

\draw[sep] (4.75,-1.4) -- (4.75,6.1);

\begin{scope}[shift={(6.8,0)}]
    \node[obs   ] (A1) at (0,5.6)   {$A$};
    \node[obs   ] (B1) at (2.4,5.6) {$B$};
    \node[obs   ] (C1) at (1.2,4.2) {$C$};
    \node[obs   ] (D1) at (1.2,3) {$D$};
    \node[target] (T1) at (1.2,1.6) {$T$};
    \node[obs   ] (E1) at (1.2,0)   {$E$};

    \draw[edge, circle-arcsq] (A1)--(C1);
    \draw[edge, circle-arcsq] (B1)--(C1);
    \draw[edge, -arcsq] (C1)--(D1);
    \draw[edge, -arcsq] (D1)--(T1);
\draw[edgehighlight, circle-arcsq, shorten <=-3pt] (T1)--(E1);
    \draw[edge, circle-arcsq] (A1) to[out=-120,in=170] (E1);

    \node[subtitle] at (1.2,-0.9) {\textbf{(b)} $\g$ with $\mathcal{R}3$ stopping};
\end{scope}

\draw[sep] (12.0,-1.4) -- (12.0,6.1);

\begin{scope}[shift={(13.6,0)}]
    \node[target] (A2) at (0,5.6)   {$A$};
    \node[obs   ] (B2) at (2.4,5.6) {$B$};
    \node[obs   ] (C2) at (1.2,4.2) {$C$};
    \node[obs   ] (T2) at (1.2,1.4) {$T$};
    \node[obs   ] (E2) at (1.2,0)   {$E$};

    \draw[edge, circle-arcsq] (A2)--(C2);
    \draw[edge, circle-arcsq] (B2)--(C2);
    \draw[edge, -arcsq] (C2)--(T2);
    \draw[edgehighlight, -arcsq] (T2)--(E2);
    \draw[edge, circle-arcsq] (A2) to[out=-120,in=170] (E2);

    \node[subtitle] at (1.2,-0.9) {\textbf{(c)} $\g[L]_1(A)$};
\end{scope}

\draw[sep] (17.6,-1.4) -- (17.6,6.1);

\begin{scope}[shift={(20.4,0)}]
    \node[obs   ] (A3) at (0,5.6)   {$A$};
    \node[obs   ] (B3) at (2.4,5.6) {$B$};
    \node[obs   ] (C3) at (1.2,4.2) {$C$};
    \node[obs   ] (D3) at (1.2,2.8) {$D$};
    \node[target] (T3) at (1.2,1.4) {$T$};
    \node[obs   ] (E3) at (1.2,0)   {$E$};

    \draw[edge, circle-arcsq] (A3)--(C3);
    \draw[edge, circle-arcsq] (B3)--(C3);
    \draw[edge, -arcsq] (C3)--(D3);
    \draw[edge, -arcsq] (D3)--(T3);
    \draw[edgehighlight, -arcsq] (T3)--(E3);
    \draw[edge, circle-arcsq] (A3) to[out=-120,in=170] (E3);

    \node[subtitle] at (1.2,-0.9) {\textbf{(d)} $\g$ without $\mathcal{R}3$ stopping};
\end{scope}
\end{tikzpicture}
\caption{
Effect of the $\mathcal{R}3$ stopping rule on a single local graph $\g[L]_i(T)$.
\textbf{(a)} The underlying ADMG $\ADMG$.
\textbf{(b)} The integrated graph $\g$ when each dataset stops once its own local graph satisfies $\mathcal{R}3$, where the edge $T\circ\!\rightarrow E$ retains a circle mark at $T$.
\textbf{(c)} The local structure $\g[L]_1(A)$ learned for $A$ from $\Data_1$.
\textbf{(d)} The integrated graph $\g$ without $\mathcal{R}3$ stopping, which provides the additional orientation $T\rightarrow E$.
The critical edges are highlighted in red.
}
\label{fig:r3-single-dataset-counterexample}
\end{figure}

\item \noindent\textbf{Early stopping based on the integrated graph $\g$.}
Consider two datasets $\Data_1$ and $\Data_2$ with intervention targets $\Iset_1=\{T\}$ and $\Iset_2=\emptyset$, respectively. The underlying ADMG $\ADMG$ is shown in~\cref{fig:r3-counterexample-four-panels}(a). Starting from target $T$, the algorithm sequentially processes $T$, $A$, and $C$. At this point, the $\mathcal{R}3$ stopping condition is satisfied, and the algorithm terminates with the edge $T\circ\!\rightarrow E$ retaining a circle mark at $T$, as shown in~\cref{fig:r3-counterexample-four-panels}(b). However, without the $\mathcal{R}3$ stopping rule, the learning process continues and eventually orients this edge as $T\rightarrow E$, as shown in~\cref{fig:r3-counterexample-four-panels}(d).
The underlying reason is that further exploration can provide the endpoint marks required by \textsc{Orient$\g$}.
Specifically, $\g$ contains the unshielded triple $D\rightarrow T\circ\!\rightarrow E$ with $T\in\Sep_2(D,E)=\{A,C,T\}$.
However, before the $\mathcal{R}3$ stopping condition is satisfied, $D$ is never processed, and the edge $D\rightarrow T$ in $\g$ is obtained by \textsc{Orient$\g$} from $B\circ\!\rightarrow D\circ\!-\!\circ T$ with $D\in\Sep_2(B,T)=\{A,C,D\}$, rather than learned from $\Data_2$.
Consequently, \textsc{Orient$\g$} cannot orient $T\circ\!\rightarrow E$.
By continuing the learning process and processing $D$, the algorithm obtains the local structure $\g[L]_2(D)$ in~\cref{fig:r3-counterexample-four-panels}(c), in which $D\rightarrow T$ is learned from $\Data_2$.
Therefore, \textsc{Orient$\g$} becomes applicable and orients the triple as $D\rightarrow T\rightarrow E$.

\begin{figure}[H]
\centering
\begin{tikzpicture}[
    scale=0.6,
    every node/.style={font=\small},
    obs/.style={
        circle, draw=black, fill=white,
        line width=0.8pt,
        minimum size=4.5mm,
        inner sep=0pt
    },
    target/.style={
        circle, draw=black, fill=red!20,
        line width=0.9pt,
        minimum size=4.5mm,
        inner sep=0pt
    },
    edge/.style={black, line width=0.75pt},
    edgehighlight/.style={red!75!black, line width=1.2pt},
    sep/.style={dashed, gray!70, line width=0.8pt},
    subtitle/.style={font=\footnotesize}
]

\begin{scope}[shift={(-2,0)}]
    \node[obs   ] (A) at (0,1.8)   {$A$};
    \node[obs   ] (B) at (1.6,5.4) {$B$};
    \node[obs   ] (C) at (3.2,1.8) {$C$};
    \node[obs   ] (D) at (1.6,3.6) {$D$};
    \node[target] (T) at (1.6,1.8) {$T$};
    \node[obs   ] (E) at (1.6,0)   {$E$};
    \node[obs   ] (F) at (4.4,5.4) {$F$};
    \node[obs   ] (G) at (4.4,0)   {$G$};

    \draw[edge, -arcsq] (A)--(D);
    \draw[edge, -arcsq] (A)--(T);
    \draw[edge, -arcsq] (A)--(E);
    \draw[edge, -arcsq] (B)--(D);
    \draw[edge, -arcsq] (B)--(F);
    \draw[edge, -arcsq] (C)--(D);
    \draw[edge, -arcsq] (C)--(T);
    \draw[edge, -arcsq] (C)--(E);
    \draw[edge, -arcsq] (D)--(T);
    \draw[edge, -arcsq] (T)--(E);
    \draw[edge, -arcsq] (E)--(G);
    \draw[edge, -arcsq] (F)--(G);

    \node[subtitle] at (2.2,-0.9)
    {\textbf{(a)} The underlying ADMG $\ADMG$};
\end{scope}

\draw[sep] (4.8,-1.4) -- (4.8,5.9);

\begin{scope}[shift={(6.5,0)}]
    \node[obs   ] (A1) at (0,1.8)   {$A$};
    \node[obs   ] (B1) at (1.6,5.4) {$B$};
    \node[obs   ] (C1) at (3.2,1.8) {$C$};
    \node[obs   ] (D1) at (1.6,3.6) {$D$};
    \node[target] (T1) at (1.6,1.8) {$T$};
    \node[obs   ] (E1) at (1.6,0)   {$E$};

    \draw[edge, circle-arcsq] (A1)--(D1);
    \draw[edge, circle-arcsq] (A1)--(T1);
    \draw[edge, circle-arcsq] (A1)--(E1);
    \draw[edge, circle-arcsq] (B1)--(D1);
    \draw[edge, circle-arcsq] (C1)--(D1);
    \draw[edge, circle-arcsq] (C1)--(T1);
    \draw[edge, circle-arcsq] (C1)--(E1);
    \draw[edge, -arcsq] (D1)--(T1);
\draw[edgehighlight, circle-arcsq, shorten <=-3pt] (T1)--(E1);

    \node[subtitle] at (1.7,-0.9)
    {\textbf{(b)} $\g$ with $\mathcal{R}3$ stopping};
\end{scope}

\draw[sep] (12.2,-1.4) -- (12.2,5.9);

\begin{scope}[shift={(13.2,0)}]
    \node[obs   ] (A2) at (0,1.8)   {$A$};
    \node[obs   ] (B2) at (1.6,5.4) {$B$};
    \node[obs   ] (C2) at (3.2,1.8) {$C$};
    \node[target] (D2) at (1.6,3.6) {$D$};
    \node[obs   ] (T2) at (1.6,1.8) {$T$};

    \draw[edge, circle-arcsq] (A2)--(D2);
    \draw[edge, circle-arcsq] (B2)--(D2);
    \draw[edge, circle-arcsq] (C2)--(D2);
    \draw[edge, circle-arcsq] (A2)--(T2);
    \draw[edge, circle-arcsq] (C2)--(T2);
    \draw[edgehighlight, -arcsq] (D2)--(T2);

    \node[subtitle] at (1.6,-0.9)
    {\textbf{(c)} $\g[L]_2(D)$};
\end{scope}
\draw[sep] (17.6,-1.4) -- (17.6,5.9);

\begin{scope}[shift={(19.0,0)}]
    \node[obs   ] (A3) at (0,1.8)   {$A$};
    \node[obs   ] (B3) at (1.6,5.4) {$B$};
    \node[obs   ] (C3) at (3.2,1.8) {$C$};
    \node[obs   ] (D3) at (1.6,3.6) {$D$};
    \node[target] (T3) at (1.6,1.8) {$T$};
    \node[obs   ] (E3) at (1.6,0)   {$E$};
    \node[obs   ] (F3) at (4.4,5.4) {$F$};
    \node[obs   ] (G3) at (4.4,0)   {$G$};

    \draw[edge, circle-arcsq] (A3)--(D3);
    \draw[edge, circle-arcsq] (A3)--(T3);
    \draw[edge, circle-arcsq] (A3)--(E3);
    \draw[edge, circle-arcsq] (B3)--(D3);
    \draw[edge, circle-circle] (B3)--(F3);
    \draw[edge, circle-arcsq] (C3)--(D3);
    \draw[edge, circle-arcsq] (C3)--(T3);
    \draw[edge, circle-arcsq] (C3)--(E3);
    \draw[edge, -arcsq] (D3)--(T3);
    \draw[edgehighlight, -arcsq] (T3)--(E3);
    \draw[edge, -arcsq] (E3)--(G3);
    \draw[edge, circle-arcsq] (F3)--(G3);

    \node[subtitle] at (2.2,-0.9)
    {\textbf{(d)} $\g$ without $\mathcal{R}3$ stopping};
\end{scope}

\end{tikzpicture}
\caption{
Effect of the $\mathcal{R}3$ stopping rule on the integrated graph $\g$.
\textbf{(a)} The underlying ADMG $\ADMG$.
\textbf{(b)} The graph $\g$ learned with the $\mathcal{R}3$ stopping rule
for target $T$, where the edge
$T \circ\!\rightarrow E$ retains a circle mark at $T$.
\textbf{(c)} The local structure $\g[L]_2(D)$ learned for $D$ from $\Data_2$.
\textbf{(d)} The graph $\g$ learned without the $\mathcal{R}3$ stopping rule,
which provides the additional orientation
$T \rightarrow E$.
The critical edges are highlighted in red.
}
\label{fig:r3-counterexample-four-panels}
\end{figure}
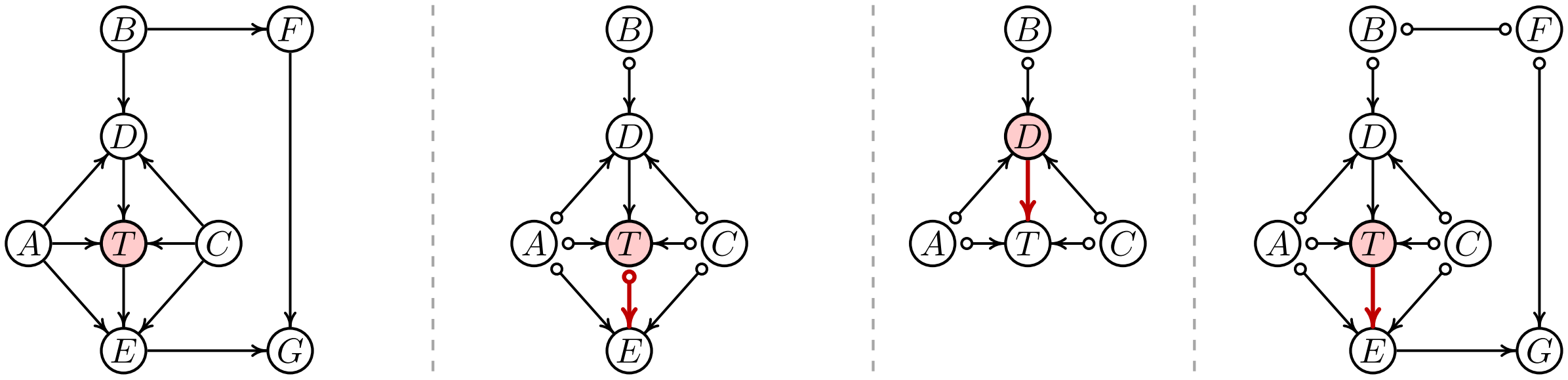
\end{itemize}

\end{document}